\pdfoutput=1
\documentclass[journal]{IEEEtran}

\usepackage{cite}
\usepackage{amsmath,amssymb}
\usepackage{graphicx}
\usepackage{booktabs}
\usepackage{array}
\usepackage{xcolor}
\usepackage{url}
\usepackage{multirow}
\usepackage{pifont}
\usepackage{algorithm}
\usepackage{algpseudocode}
\usepackage[hidelinks]{hyperref}

\newcommand{\cmark}{\ding{51}}
\newcommand{\xmark}{\ding{55}}
\newcommand{\pmark}{$\circ$}

\newcommand{\Z}{\mathbb{Z}}

\DeclareMathOperator{\asinh}{asinh}

\begin{document}
\bstctlcite{IEEEexample:BSTcontrol}

\hypersetup{pdftitle={PhysSelf: Robots Recursively Refine Their Physical Self-Knowledge Through Self\textendash World Reasoning}}
\title{\fontsize{20}{24}\selectfont PhysSelf: Robots Recursively Refine Their\\
Physical Self-Knowledge Through Self--World Reasoning}

\author{Qibin~Gu and Yunfeng~Yan%
\thanks{Preprint.}%
\thanks{Q.~Gu is with Nanjing Tech University, Nanjing, China (e-mail: guqibin123@njtech.edu.cn).}%
\thanks{Y.~Yan is with Zhejiang University, Hangzhou, China (e-mail: yyff@zju.edu.cn).}}

\markboth{PhysSelf --- Preprint}{Physical Self-Knowledge Through Self--World Reasoning}

\maketitle

\begin{abstract}
Physical self-cognition is foundational to general-purpose embodied intelligence. Robots have achieved major breakthroughs in self-object distinction, 3D geometry and topology reconstruction, and kinematic learning. Yet understanding motion dynamics, attributing effort between body changes and external forces, and recursively refining that knowledge through interaction remain open frontiers.
We introduce PhysSelf, a recursive self-model paradigm uniting universal physical knowledge priors, real-time computation, and generative learning. In contrast to purely neural or reinforcement-learning architectures and static priors, PhysSelf decouples variable bodies from invariant physical laws, compiling an executable self--world model from robot descriptions and controller settings without target retraining or large data, and interfacing natively with foundation models. Agents generalize across morphologies via shared laws, refine this understanding through interaction, and feed it back to improve planning and control.
In experiments, compared with static morphology encoders and black-box adapters, PhysSelf achieves strong zero-shot generalization, causal attribution, and sub-millisecond efficiency. Without weight updates, it adapts across six frontier VLA and WAM models on unseen arms, cutting tracking error by 71.9\%--84.4\% with zero wrong-body writes and severe nonlinear mismatch error by 17.3\%. It exposes loads hidden by stiff control on a physical arm, transfers zero-shot across quadruped, aerial, dexterous, and wheeled-biped tasks to consistently improve success, and lifts frozen VLM completion from 8.9\% to 78.9\% by uniting planning and control. These results show that building physical self-cognition via PhysSelf enhances embodied foundation models in cross-embodiment adaptation and interactive execution, opening a path toward general, self-improving embodied intelligence.

\end{abstract}


\section{Introduction}
\label{sec:intro}

\IEEEPARstart{E}{mbodied} intelligence has emerged as a central frontier in robotics and artificial intelligence, propelled by generalist foundation policies that map visual observations and language instructions directly into robot actions. Recent vision-language-action models (VLAs) such as $\pi_{0.5}$~\cite{pi05}, GR00T~N1.6~\cite{gr00t,gr00tn16}, X-VLA~\cite{xvla}, and RDT-1B~\cite{rdt1b}, alongside world-action models (WAMs) such as Cosmos Policy~\cite{cosmospolicy} and OpenWAM~\cite{openwam}, have demonstrated impressive semantic generalization across manipulation tasks. Yet translating high-level intent into reliable physical behavior requires more than visual recognition: an embodied agent must possess \emph{physical self-cognition}, the ability to predict what its body can physically accomplish, distinguish changes in its own dynamics from external world forces, and continually refine that understanding through interaction. Even in visually unchanged scenes, hardware variations and hidden payloads can sharply degrade closed-loop execution and alter which plan is physically feasible~\cite{liberorig,robostress}.

\begin{figure*}[t]
\centering
\includegraphics[width=\textwidth]{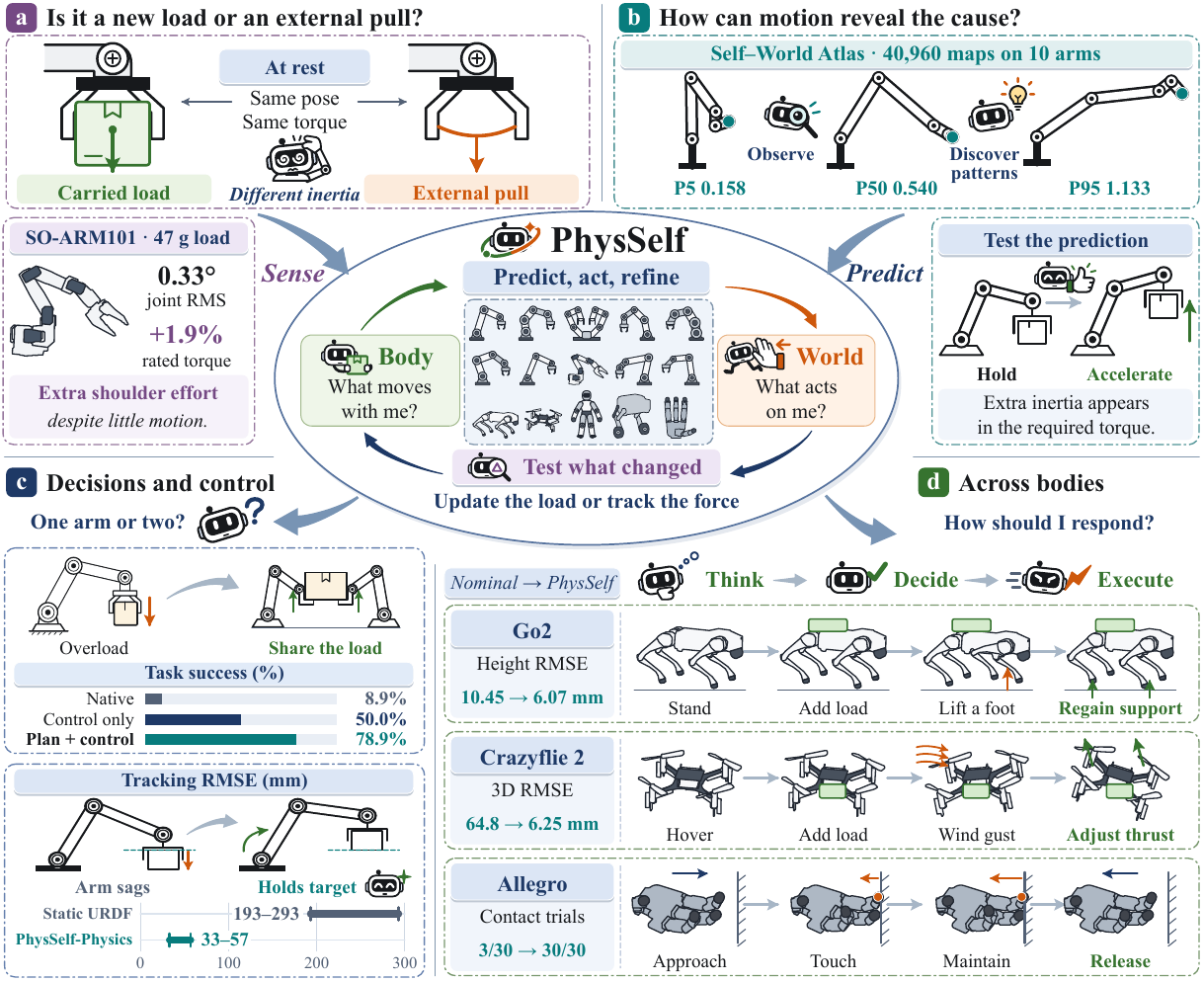}
\caption{How PhysSelf uses one action to refine the next prediction. The center shows the ten Atlas arms and five other platforms studied across experiments.
\textbf{a}~A carried mass and a steady pull can produce identical holding torques. On a physical SO-ARM101, a 47~g load changes shoulder effort by 1.9\% of rated torque with just $0.33^\circ$ RMS joint deviation.
\textbf{b}~Accelerating the same load reveals its inertia. The UR5e poses illustrate the 5th, 50th, and 95th percentiles of response gain (m$^2$) in the Self--World Atlas (Section~\ref{sec:atlas}).
\textbf{c}~The simulated task success rates correspond to the native interface, action compensation, and compensation plus physical state input. Tracking RMSE spans policy--arm groups across six frozen policies.
\textbf{d}~Four schematic frames per platform illustrate support changes, loaded flight in a gust, and fingertip contact. Results compare nominal control with PhysSelf over the full simulated trials.}
\label{fig:teaser}
\end{figure*}

Over the past decade, robotic body awareness has achieved substantial breakthroughs across four foundational levels. Early and recent studies on sensorimotor contingency have enabled robots to distinguish themselves from external objects~\cite{stoytchev2011,prescott2026}. Visual and neural self-modeling frameworks have reconstructed 3D body geometry and whole-body schemas directly from observations~\cite{bongard2006,kwiatkowski2019,chen2022,hu2025}. Neurosymbolic grounding methods have begun translating raw robot descriptions into structured semantic ontologies of links, joints, and functional limbs~\cite{dussard2026ontology}. At the kinematic and control level, analytic screw-axis self-models~\cite{chen2026analytic} and cross-embodiment morphology encoders, including MetaMorph~\cite{metamorph}, Body Transformer~\cite{bot}, URMA~\cite{urma}, GET-Zero~\cite{getzero}, PolyMorph~\cite{polymorph}, EmbodiX~\cite{embodix}, CrossWAM~\cite{crosswam}, and SkelWAM~\cite{skelwam}, have significantly advanced kinematic response prediction and action transfer across bodies. In parallel, runtime adaptation methods have leveraged interaction histories to compensate for unmodeled disturbances online~\cite{rma,xadapt,splitadapter,mie2026,fwbcvla,feelingload}.

However, moving from geometric and kinematic awareness to genuine physical self-cognition remains an open frontier, held back by three fundamental limitations. First, \emph{understanding motion dynamics under closed-loop control}: static morphology encodings, kinematic self-models, and description-level ontologies either memorize large collections of robot configurations or stop at nominal structural parameters, missing runtime inertial couplings, actuator limits, and unmodeled friction; moreover, stiff low-level position controllers suppress kinematic tracking errors, hiding load dynamics in joint motion while shifting physical evidence into the motor effort channel (Fig.~\ref{fig:teaser}a). Second, \emph{attributing observed effort between body changes and external forces}: detecting excess effort does not identify its physical source. At a fixed pose, holding a heavier parcel and experiencing a steady downward pull on an empty gripper produce identical joint positions and torques (Fig.~\ref{fig:teaser}a); only acceleration exposes added inertia (Fig.~\ref{fig:teaser}b). Conflating transient external forces with persistent body mass causes hazardous recoil once a pull ends, whereas failing to update true body loads compromises both tracking and capability judgment. Third, \emph{recursively refining self-knowledge through interaction}: existing adapters treat disturbance rejection as a one-way black-box correction detached from high-level planning and structured model revision, lacking a principled way to accumulate evidence across motions, reset temporary couplings at contact or release, revise persistent joint mechanics only when warranted, and share the updated physical belief across both decision-making (such as recruiting a second arm, Fig.~\ref{fig:teaser}c) and execution. Addressing these three frontiers requires answering four coupled questions:
\begin{enumerate}
\item \emph{What is my body?} Which links, actuators, controllers, and active attachments currently determine how I move?
\item \emph{What can I do?} Given a proposed motion, what actuator effort will it require and will my body remain within its physical limits?
\item \emph{What moves with me?} Which observed effort changes belong to the moving assembly, and which originate from external world forces?
\item \emph{How can I improve my model?} Which observations justify revising persistent body parameters, and what should be retained when competing explanations still fit?
\end{enumerate}

To address these challenges, we introduce \textbf{PhysSelf}, a recursive self-model paradigm that unites universal physical knowledge priors, real-time physical computation, and generative learning. In contrast to purely neural or reinforcement-learning architectures and isolated static priors, PhysSelf decouples variable robot bodies from invariant physical laws. Compiled directly from a robot's URDF description, a library of physical laws~\cite{featherstone2008,pinocchio,vanderschaft2014}, and its controller configuration without target-robot retraining or large demonstration datasets, PhysSelf constructs an executable, dimensionally normalized self--world model and a queryable \emph{Self--World Atlas} that natively interfaces with generalist foundation policies. Following the principle of computing what physical laws determine and learning what prior descriptions leave open, PhysSelf integrates analytical rigid-body regression with joint generative inference over continuous physical parameters and dynamic body--world ownership. During interaction, it observes motor effort through the controller, compensates immediately while abstaining from false body updates under static ambiguity, resets couplings upon contact or release, and revises persistent joint mechanics when severe nonlinear mismatch arises. Crucially, the same updated physical state feeds both high-level policy decision-making and low-level closed-loop control, establishing a recursive loop in which better-executed actions generate cleaner physical evidence for subsequent decisions.

The main contributions of this paper are summarized as follows:
\begin{enumerate}
\item \emph{A compiled physical self-modeling paradigm and Self--World Atlas.} By decoupling variable robot morphologies from invariant physical laws, PhysSelf resolves physical variables across 35 unseen URDFs at 99.88\% F1 and compiles 40,960 queryable configuration response maps across ten arm models, with the same multiport formulation extending directly to fingertips, feet, and wheels.
\item \emph{Causal body--world attribution and recursive self-refinement.} We formalize when motion separates carried inertia from matched external forces, exploit controller effort under stiff tracking (verified on physical SO-ARM101 hardware), and combine analytical regression with confidence-gated generative inference. Both PhysSelf variants achieve zero wrong-body writes across all 30 matched load--pull pairs, while learned joint calibration reduces tracking error by 17.3\% under severe nonlinear plant mismatch.
\item \emph{Zero-shot cross-embodiment and foundation-model integration.} Without modifying policy weights, PhysSelf plugs into six distinct frontier VLA and WAM architectures (0.9B--7.7B) on unseen arms, reducing tracking RMSE by 71.9\%--84.4\% at 0.17--0.21~ms per control step. Zero-shot transfer extends across quadruped, aerial, dexterous-hand, and wheeled-biped tasks (raising upright pit-jump success from 64.6\% to 90.6\% with zero wrong-body writes), while sharing the same physical self-knowledge across planning and control lifts frozen VLM task completion from 8.9\% to 78.9\% (Table~\ref{tab:res-bilateral}).
\end{enumerate}

The remainder of this paper is organized as follows. Section~\ref{sec:related} reviews related work on robot descriptions, cross-embodiment encodings, runtime adaptation, and self-models. Section~\ref{sec:formulation} formulates the four questions of physical self-cognition, the matched load--pull criterion, and the recursive refinement loop. Sections~\ref{sec:representation} and~\ref{sec:compilation} present the typed self--world representation, nondimensional scaling, and compilation of the Self--World Atlas. Sections~\ref{sec:physics} and~\ref{sec:inference-core} detail real-time port-Hamiltonian computation, analytical regression, joint generative inference, and structural event updates. Section~\ref{sec:interface} describes the bilateral interface connecting PhysSelf to generalist policies. Section~\ref{sec:experiments} presents comprehensive evaluations across simulated arms, physical SO-ARM101 hardware, non-arm platforms, wheeled-biped jumping, six frontier foundation policies, and frozen VLM decision-making. Finally, Section~\ref{sec:discussion} discusses implications and open directions, and Section~\ref{sec:conclusion} concludes the paper.

\section{Physical Self-Knowledge Across Bodies and Over Time}
\label{sec:related}

Consider two transfers. In the first, a policy moves from one arm to another before a task begins. In the second, the same arm picks up a parcel halfway through the task. A description helps with the first transfer. The second requires observations that reveal a change and a rule for deciding which properties to retain. We compare prior work along these two dimensions.

\subsection{Robot Descriptions and Generalist Embodiment Interfaces}

URDF, SDF, MJCF~\cite{mujoco}, and USD describe rigid bodies, joints, and coordinate frames. In practice, even a detailed description leaves open questions about effort. Among 108 public URDFs~\cite{robotdescriptions}, 86\% omit joint friction, 17\% contain placeholder inertias, and 10\% have physically inconsistent links. Platform-specific extensions add information such as rotor and drag parameters~\cite{gympybulletdrones}.

What can a robot infer about its body from these sources? URDF2Ontology~\cite{dussard2026ontology} maps kinematic subgraphs to an OWL ontology, grounding concepts such as limbs and grasping structures in a particular robot. Chen and Tan's Analytic Robot Self-Model~\cite{chen2026analytic} recovers metric screw axes from sparse end-effector poses and associates visual observations with rigid links. Its analytic Jacobian describes how joints move the hand. PhysSelf asks what effort that motion will require and which part of an unexpected effort will persist when the hand accelerates.

Generalist foundation policies further compress this description by
treating the embodiment interface as an index paired with a raw state
vector. Specifically, $\pi_{0.5}$~\cite{pi05} discretizes
proprioception into 256 text tokens with per-robot action
normalization; GR00T~N1.6~\cite{gr00t,gr00tn16} routes states and
actions through embodiment-indexed encoders and heads;
X-VLA~\cite{xvla} learns per-source soft prompts; RDT-1B~\cite{rdt1b}
projects joint-space action chunks through a diffusion transformer; and
world-action models such as Cosmos Policy~\cite{cosmospolicy} and
OpenWAM~\cite{openwam} condition video-action prediction on raw state
trajectories. Consequently, onboarding a new robot requires target-body
demonstrations and interface retraining, while non-visual hardware
perturbations and heavy payloads markedly degrade closed-loop
execution~\cite{liberorig,robostress}. PhysSelf replaces both sides of this
per-robot interface with an executable, physically grounded self-model
compiled directly from the URDF and controller configuration.

\subsection{Static Cross-Embodiment Morphology Encodings}

Cross-embodiment representation learning targets zero-shot structural
transfer by encoding robot morphology directly into policy networks.
MetaMorph~\cite{metamorph}, Body Transformer (BoT)~\cite{bot},
URMA~\cite{urma}, GET-Zero~\cite{getzero}, PolyMorph~\cite{polymorph},
DexGrasp-Zero~\cite{dexgraspzero}, and
RoboMorpher~\cite{robomorpher} convert URDF kinematic graphs and joint
attributes into tokens or graph-masked attention biases, while scaling
studies~\cite{esl,locoformer} and modular architectures
\cite{hpt,crossformer,morphwm} pretrain across large morphology sets.
EmbodiX~\cite{embodix} maps shared task intent to robot-specific actions through learned kinematic chains. CrossWAM~\cite{crosswam} and SkelWAM~\cite{skelwam} transfer actions across bodies using video arm-inpainting and canonical 25-D skeletons.

A robot can keep the same kinematic chain throughout a task while the effort required to move it changes. Picking up a parcel changes the inertia the arm must accelerate. An external pull can produce the same holding torque. The robot must decide what to retain in its body model as it moves.

\subsection{Runtime Adaptation, Physics-Structured Control, and Self-Models}

Runtime adaptation infers unmodeled dynamics from recent interaction
history. Single-latent adapters compress proprioception into one
unnamed vector~\cite{rma,xadapt,sadynamics,t2z}, inherently conflating
persistent body or payload changes with transient external forces.
Recent adaptive methods introduce factorized or force-aware mechanisms:
SplitAdapter~\cite{splitadapter} attaches dual load and dynamics
encoders trained with gradient-reversal adversarial regularization and
hierarchical FiLM modulation onto a frozen policy; Multimodal
Interaction Estimation (MIE)~\cite{mie2026} combines force history and
3D point clouds in a Transformer classifier to gate selective
identification and variable impedance; FWBC-VLA~\cite{fwbcvla} injects
sensorless residual-torque tokens into a fine-tuned VLA action expert;
Feeling Through the Load~\cite{feelingload} learns a causal force
estimator for compliant payload locomotion; and
PolyMorphWBC~\cite{polymorphwbc} pairs URDF conditioning with
single-channel residual-wrench feedback.

Physics provides a way to interpret the resulting feedback. System identification~\cite{gautier1990,wensing2018,rucker2022,swevers1997} estimates inertial properties, while generalized-momentum observers~\cite{haddadin2017} detect disturbances. Graph networks learn object interactions for prediction, identification, and control~\cite{sanchezgonzalez2018graph}. SPEL~\cite{wang2025spel} uses Lie group symmetries and Hamiltonian structure to constrain learned manipulator dynamics. These approaches complement neural simulators~\cite{nerd} and structured dynamics models~\cite{lutter2019,desai2021,neary2023,sebastian2025}.

Robot self-modeling~\cite{bongard2006,kwiatkowski2019,chen2022,hu2025}, tool use~\cite{iriki1996,nabeshima2006} and sensorimotor contingency~\cite{stoytchev2011,prescott2026} raise a further question. Which parts of experience should change the robot's account of its own body? PhysSelf keeps competing explanations for a measured effort, tests their predictions as the robot moves, and carries the revised estimate into both planning and control.

\section{How a Robot Can Know Its Body}
\label{sec:formulation}

A robot has learned something useful about its body if an observation from one action changes a prediction it can test on another. Consider a short probe lift followed by a faster lift. The probe reveals extra effort. Predicting the second lift requires knowing which part of that effort will change with acceleration.

\subsection{What Is My Body?}
\label{sec:setting}
Let $\mathcal{S}_t$ describe the robot, its active couplings and the external interactions at time $t$. A coupling specifies how two entities move together and when that relation ends. Closing the gripper can make the parcel part of the moving assembly. Opening it removes the parcel's contribution while preserving the arm's own parameters. This gives the physical self a boundary that can change during a task.

\subsection{What Can I Do?}
For a candidate motion $q(t)$, the model predicts the required effort $\hat{\tau}_i(t)$ at each actuator $i$. For symmetric effort limits $\bar{\tau}_i$, a necessary feasibility check is
\[
 \min_{i,t}\{\bar{\tau}_i-|\hat{\tau}_i(t)|\}\geq 0 .
\]
A planner can use this margin to reconsider a single-arm lift. A controller needs the full time course of the very same prediction. Both uses depend on what the model assumes about the parcel.

\subsection{What Moves with Me? A Matched Load and Pull}
\label{sec:matched}
The parcel example gives a criterion for deciding when observations can justify a change. Consider a point mass $m$ rigidly attached at a known point with translational Jacobian $J_p$ and world-frame acceleration $a_p$. Let $g$ denote the gravity vector, and subtract the nominal unloaded torque at the same motion. In an ideal rigid model, the additional actuator torques for an attached mass and for an applied force $f$ at that point are respectively
\[
 r_m=J_p^\top m(a_p-g),\qquad r_f=-J_p^\top f .
\]
At rest, setting $f=mg$ makes the entire residual identical. Increasing measurement precision cannot separate these explanations. Under the same constant pull, the difference during motion is $mJ_p^\top a_p$. Thus motion helps only when the projected acceleration is observable above noise. If the external force may vary freely, $f(t)=m(g-a_p(t))$ can reproduce the mass residual even during motion.

Effort can reveal a change that the position servo hides. Determining the cause additionally requires constraints on the admissible forces and informative excitation. We therefore evaluate a false mass update on the pull branch separately from successful discrimination of the pair (Section~\ref{sec:res-change}).

\subsection{How Does the Robot Refine Its Knowledge?}
Let $\mathcal{S}_n$ denote the physical model at the start of observation window $n$. For a task $\ell$, let $u_n$ denote the commands chosen using that model, and let $\mathcal{D}_n$ record the resulting motion and effort. The recursion is
\begin{equation}
u_n=\mathcal{C}(\mathcal{S}_n,\ell,o_n),\quad
\mathcal{S}_{n+1}=\mathcal{U}(\mathcal{S}_n,u_n,\mathcal{D}_n).
\label{eq:refinement}
\end{equation}
Here $\mathcal{C}$ selects and executes an action. Its commands influence the very observations $\mathcal{D}_n$ that $\mathcal{U}$ uses to revise the model. Two effects follow. First, the same parcel can yield different evidence under different lift trajectories. Second, the interpretation of that evidence determines what carries over. While a pull and a payload remain equally plausible, the controller can compensate and preserve the mass estimate. Once motion supports a payload estimate, it informs subsequent accelerations for the duration of the grasp (Section~\ref{sec:inference-core}).

\begin{figure*}[t]
\centering
\includegraphics[width=\textwidth]{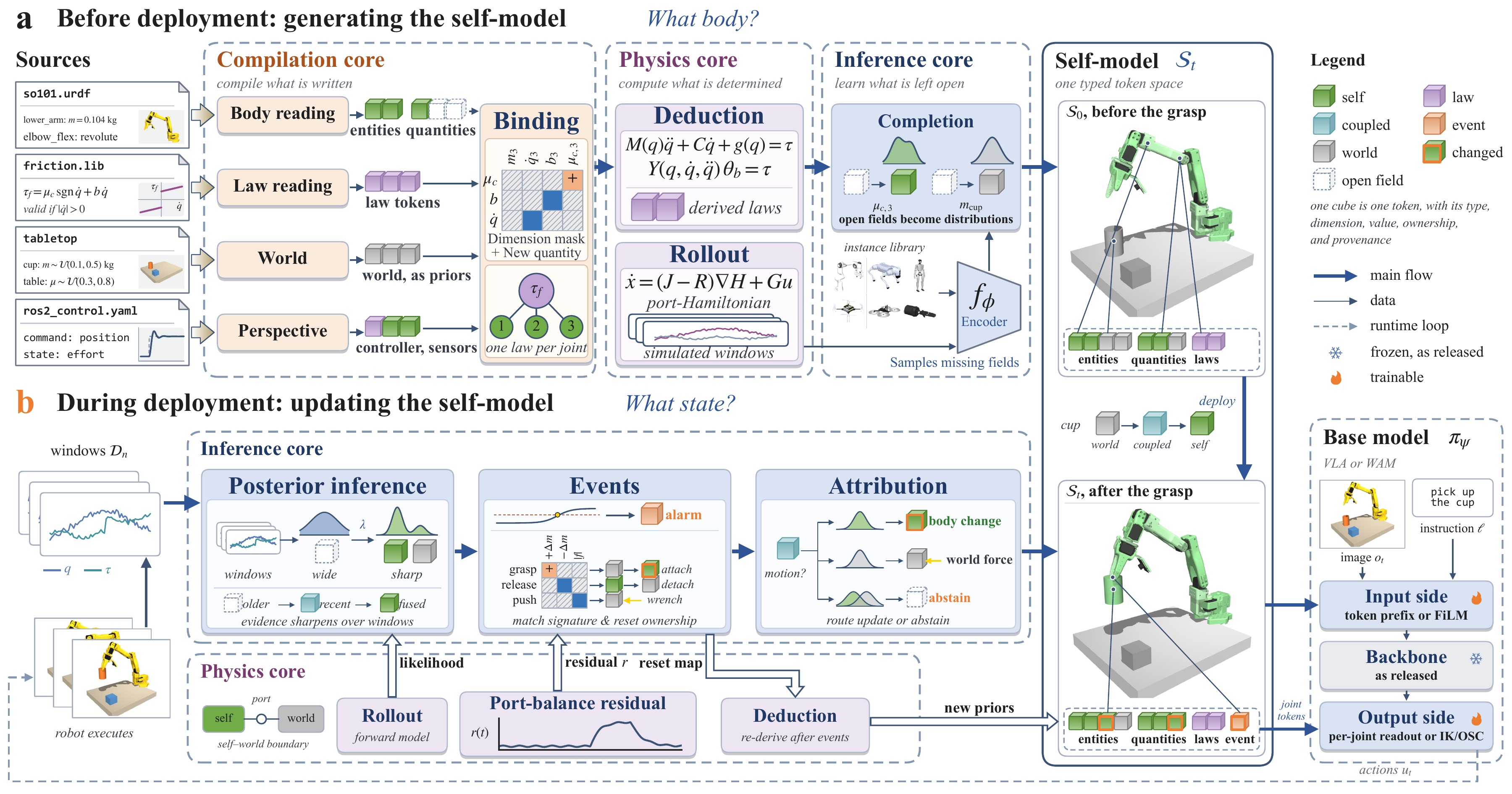}
\caption{How PhysSelf predicts and revises the effort of a lift. (a)~The compiler connects the robot's geometry, actuation, and contacts to physical laws. (b)~The physics core predicts the consequences of an action. Observed effort constrains which body or world properties to revise. The learned inference path shown here represents competing explanations jointly. The planner and controller read the same updated model. In the running example, the token of the cup passes from
world to coupled to self as the arm grasps and lifts it. Robot images
are renders of MuJoCo Menagerie models~\cite{menagerie}.}
\label{fig:overview}
\end{figure*}

\subsection{Building, Testing, and Revising the Model}
\label{sec:overview}

For a parcel of known mass, the robot can calculate how much extra torque a lift requires. For an unknown parcel, the same equations run in the opposite direction: measured torques constrain the mass. A third possibility is that the robot misjudges its own friction. That error can persist after release. Each case calls for a different use of experience.

PhysSelf represents these possibilities in one physical model (Fig.~\ref{fig:overview}). Its graph records which links, contacts, and actuators enter a prediction (Section~\ref{sec:representation}). Compilation supplies their initial properties (Section~\ref{sec:compilation}). Mechanics then gives a prediction that both estimators can test (Section~\ref{sec:physics}).

\emph{PhysSelf-Physics} uses rigid-body regression to estimate changes from effort at the control rate. \emph{PhysSelf-Learned} uses a distribution over physical parameters and their ownership to retain competing explanations across observations (Section~\ref{sec:inference-core}). Both can update the body online. The distinction is how they interpret the evidence. We ask when the extra information from learned inference justifies waiting for an observation window (Section~\ref{sec:res-mismatch}).

To make each mechanism concrete, Sections~\ref{sec:representation}--%
\ref{sec:inference-core} trace a single running manipulation scenario on
a compact desktop arm ($M_0 = 0.49$~kg, reach $L_0 = 0.39$~m;
Section~\ref{sec:real}) grasping, lifting, and releasing a payload under
external disturbance. 
\subsection{Connecting Physical Knowledge to a Policy}
We consider a learned policy, the base model, that serves a set of
robots with shared weights $\psi$. At time $t$ it receives observations $o_t$, consisting
of images and proprioception, and an instruction $\ell$, and it
produces an action
\begin{equation}
a_t \sim \pi_\psi\!\left(\cdot \mid o_t, \ell, B_t\right),
\qquad u_t = A_B(a_t),
\label{eq:policy}
\end{equation}
where $B_t$ is the input side of the embodiment interface and $A_B$ its
output side, which turns the policy's action into a command $u_t$ for
the robot's low-level controller. For joint-space actions, $A_B$ is an
action head with per-robot normalization; for end-effector actions, it
is an inverse-kinematics (IK) or operational-space
controller~\cite{khatib1987} with per-robot ranges. In current
generalist policies, $B_t = (o^{\mathrm{prop}}_t, \xi)$, where
$o^{\mathrm{prop}}_t$ is the proprioceptive part of $o_t$ and $\xi$ an
embodiment index or learned prompt, and both $\xi$ and $A_B$ are
trained or configured for each robot. The embodiment interface is the
pair $(B_t, A_B)$. PhysSelf replaces both parts with a self-model
$\mathcal{S}_t$ that it generates from the robot's description file and
updates during deployment: $B_t$ is read from $\mathcal{S}_t$, and
$A_B$ is generated from it. Table~\ref{tab:notation} in Appendix~\ref{sec:requirements} lists the main
notation.

We collect the implementation criteria and comparison with prior interfaces in Appendix~\ref{sec:requirements}. They specify how to expose the model to different policies and batch its execution across robots.

\section{Representing the Body, Its Attachments, and the World}
\label{sec:representation}

A grasp changes how the parcel moves with the hand. Release ends that constraint. To represent both events, the model must preserve the identity of the parcel while allowing its coupling to change. We therefore attach ownership to physical relations and ports and track the origin and uncertainty of the quantities used in each prediction.

We record the parcel's mass separately from the relation that makes the arm support it. This lets the robot end the relation at release without erasing what it learned about the parcel.

\subsection{Tokens and Relations}
\label{sec:tokens}

The self-model holds information of very different kinds, such as link
masses, friction laws, a cup on the table, and the grasp of that cup, in
one format that a single network reads. It also keeps what description
files discard: units, uncertainty, ownership, and provenance. We
therefore define a self-model as a pair
$\mathcal{S} = (\mathcal{T}, \mathcal{R})$ of a set $\mathcal{T}$ of
tokens and a set $\mathcal{R}$ of typed relations, and we give every
token the fields of Table~\ref{tab:fields}.

\begin{table}[t]
\centering
\caption{Fields of token $i$.}
\label{tab:fields}
\renewcommand{\arraystretch}{1.1}
\footnotesize
\begin{tabular}{@{}p{1.45cm} c p{5.2cm}@{}}
\toprule
Field & Symbol & Content \\
\midrule
Element type & $k_i$ & entity, quantity, law, variable, or event, with
subtypes. Laws are classed by trust: first-principles (FP), known
algorithm (KA, e.g., a low-level controller), empirical (EMP), and
constrained residual (RES). Quantities also carry a quantity
kind~\cite{qudt}, e.g., torque vs.\ energy. \\
Dimension & $d_i \in \Z^7$ & exponents of the seven SI base dimensions
(mass, length, time, current, temperature, amount, luminous
intensity); zero for non-quantities. \\
Value & $v_i$ & marginal $\{(w_{ik}, \mu_{ik}, \log
\sigma_{ik})\}_{k=1}^{K}$ in a transformed space
(Appendix~\ref{sec:values}). \\
Ownership & $\rho_i \in \Delta^2$ & distribution over self, coupled,
and world (defined below). \\
Dynamic type & $\delta_i$ & constant, slowly drifting, piecewise
constant between events, or dynamic state. \\
Provenance & $e_i$ & source (design, observed, inferred, hypothesized)
and evidence level (formally proven, derived from seed laws,
authoritative library, supported by data). \\
Content & $c_i$ & by type: role, geometry, and body-frame pose of an
entity; expression embedding and validity range of a law; role (input,
output, parameter) of a variable; guard and reset map of an event. \\
Version & $t_i$ & time of the last rewrite. \\
\bottomrule
\end{tabular}
\end{table}

The fields make the physical meaning of each token explicit. The torque
of a joint, for example, has $d = [1, 2, -2, 0, 0, 0, 0]$
(kg\,m$^2$\,s$^{-2}$). Since plane angle is dimensionless in SI, energy
and rotational stiffness share this vector, and the quantity kind in
$k_i$ tells them apart. The value field stores the marginal of each
quantity as a mixture, which keeps $K > 1$ components while the value
cannot yet be pinned down. Joint distributions over several quantities
and their ownerships are kept as samples of the generative model of
Appendix~\ref{sec:encoder}.

Ownership states how an entity is connected to the actuated chain, and
it is defined at the level of dynamics. An entity is \emph{self} if
internal bilateral ports connect it to the chain with no unactuated
degree of freedom in between, so that it moves as the controller
commands, as the links and a firmly held object do. It is
\emph{coupled} if its internal ports carry degrees of freedom or
compliance of its own, as for a load hanging from a cable or a
deformable payload. It is \emph{world} if it interacts with the robot
only through world ports, which carry unilateral contact forces,
gravity, and forces exerted by other agents. The ownership field
$\rho_i$ is therefore a distribution over these three kinds of
connection. Events rewrite it, so the same entity can move between
classes: a cup is world on the table, coupled while it slips in the
gripper, and self once it is held firmly.

\begin{figure}[t]
\centering
\includegraphics[width=\columnwidth]{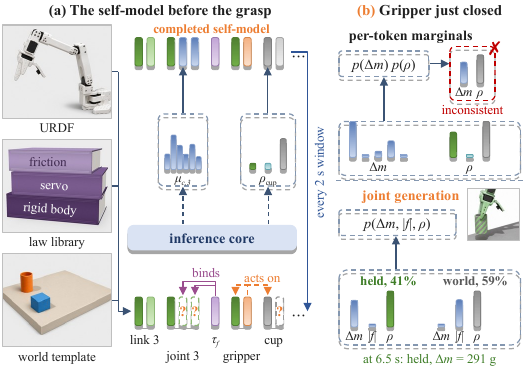}
\caption{Running example. (a)~The self-model before the grasp. Compilation
reads the URDF, the law library, and a world template into tokens
(bottom), grouped by entity: link~3, joint~3, the friction law $\tau_f$,
the gripper with the grasp event, and the cup. Colors give ownership
(green: self, gray: world) or the element type (violet: law, orange:
event); dashed tokens are open fields. The compiler links $\tau_f$ to the
friction quantities $\mu_{c,3}$ and $b_3$ of joint~3, and the grasp event
acts on the gripper and the cup. The inference core generates the open
fields, such as the two-component value of $\mu_{c,3}$ and the ownership
$\rho$ of the cup, and completes the self-model (top), which it updates
from every 2~s window. (b)~Right after the gripper closes on the 300~g
cup, in the window ending at 5.0~s in Fig.~\ref{fig:runtime} (inset:
the cup striped for ``cannot tell''). Sampled from per-token marginals,
the change $\Delta m$ of the end-body mass and the ownership of the cup
combine into pairs such as a heavier end body with the cup on the world
side, which neither explanation supports. Joint generation keeps two
consistent hypotheses: the cup is held (41\% of the samples;
$\Delta m$ about 110~g, no world force) or the world pushes (59\%;
$\Delta m \approx 0$, $|f|$ about 0.3~N). At 6.5~s, all samples read a
held cup with $\Delta m = 291$~g.}
\label{fig:example}
\end{figure}

Relations in $\mathcal{R}$ have seven types in three groups. Structural
relations attach quantities to entities (\emph{belongs to}) and connect
entities through joint, grasp, or contact ports (\emph{connects}). Law
relations link variables to the laws they appear in (\emph{appears in})
and to the robot's quantities (\emph{refers to}, with a probability,
Appendix~\ref{sec:law-compile}), and they record how laws derive from one
another (\emph{derives}, labeled with the assumptions introduced).
Finally, an event acts on entities, quantities, or laws (\emph{acts on}),
and a sensor observes quantities (\emph{observes}). A port that connects
to a world-side entity is where the world does work on the robot
(Section~\ref{sec:rollout}). Fig.~\ref{fig:example}(a) shows the tokens
and relations of the running example before the grasp.

Together, the relations form three graphs: the connection graph of the
entities, the instantiated law graph, and the derivation graph of the
laws. A completeness report accompanies them and states where each
quantity came from and which quantities are not yet identifiable. The
same self-model is presented in three views. The \emph{document view}
is typed and verifiable and is a superset of URDF. The \emph{tensor
view} is the token set with its structural masks, which a base model
reads directly (Section~\ref{sec:interface}). The \emph{executable view}
consists of the differentiable laws, the inference loop, the
attribution readout, and capability queries.

\subsection{Comparing Bodies of Different Sizes}
The same parcel can exhaust the torque margin of a desktop arm and barely affect an industrial arm. We compare them by expressing a quantity $\theta$ with dimension vector $d$ in units set by the robot~\cite{buckingham1914}:
\begin{equation}
\begin{aligned}
\tilde\theta &= \theta \Big/ \prod_{j} \chi_j^{\,d_j},\\
\chi &= (M_0, L_0, T_0, I_0, \Theta_0, 1, 1),\qquad T_0 = \sqrt{L_0/g},
\end{aligned}
\label{eq:nondim}
\end{equation}
Here $M_0$ is movable mass, $L_0$ a characteristic length, $I_0$ rated motor current, and $\Theta_0$ a reference temperature. For example, a payload enters as $\Delta m/M_0$ and a torque as $\tau/(M_0gL_0)$. We fix the scales at compilation so a grasp changes the inferred load while the reference mass stays constant. The controller converts predictions back to physical units (Appendix~\ref{sec:values}). Section~\ref{sec:compilation} shows how the robot obtains its initial values before it moves.

\section{Building a Physical Prior for an Unseen Body}
\label{sec:compilation}

Before the first lift, the arm description already constrains how joint angles determine the position of the hand. The controller settings specify how it reacts to position error. Neither source tells us the mass of the next parcel. Compilation separates the quantities we can compute immediately from the ones that require observations.

\subsection{Self--World Atlas}
\label{sec:atlas}
Which motion would make a carried mass distinguishable from a pull? Self--World Atlas stores the physical response needed to answer this question. PhysSelf supplies the body's dynamics and its physical ports. The Atlas evaluates the same model at selected configurations, so that a policy can compare hypotheses before committing to a change.

\emph{A common interface across bodies.}
Let $q$ denote configuration, $v$ generalized velocity, and $u=\dot v$ a proposed acceleration. The velocity dimension $n_v$ can differ from the number of configuration coordinates, as for a floating base with a quaternion orientation. For each material point $p$ on a link, let $J_p$ and $J_{\omega,p}$ map $v$ to its linear and angular velocities in world axes. With $\gamma_p=\dot J_p v$, define
\[
 G_p(q)=J_p^\top J_p,\qquad b_p(q,v)=J_p^\top(\gamma_p-g).
\]
The generalized effort required by a motion with attached point masses $m_p$ and external forces and moments $(f_p,\ell_p)$ is
\[
\begin{aligned}
 \tau_{\rm req} &= M(q)u+\tau_{\rm bias}(q,v)\\
 &\quad+\sum_p\left[m_p(G_pu+b_p)-J_p^\top f_p
                 -J_{\omega,p}^\top\ell_p\right].
\end{aligned}
\]
Here $\tau_{\rm bias}$ contains the nominal bias after passive contributions. Each port may represent a tool, a fingertip, or a support point. The robot supplies its kinematic tree, inertia, and joint properties. The same response equation applies as the number of limbs or ports changes. For a constrained or underactuated robot, actuators and constraint reactions must together supply $\tau_{\rm req}$. Feasibility also depends on the robot's transmission, contact state, and limits.

\emph{One map, many physical questions.}
At zero velocity, compare a mass $m$ with a constant force $mg$ at the same point. Subtracting these predictions gives $\Delta\tau=mG_pu$. Holding still makes this difference vanish. For a fixed-base arm with revolute joints and a unit Euclidean joint-acceleration budget, the largest achievable difference in torque norm is $m\lambda_{\max}(G_p)$ before actuator limits. Its eigenvector identifies a high-contrast probing direction for pre-action planning or active excitation (Section~\ref{sec:limitations}). A single stored map therefore quantifies both how much effort a lift requires and how strongly a motion could separate the two hypotheses.

\subsection{From a Description to a Prediction}
\label{sec:compiler-principle}
Consider the two proposed lifts in Section~\ref{sec:formulation}. The robot description fixes the link geometry. Mechanics specifies how a candidate load contributes to joint effort. The platform settings determine how a tracking error becomes a command. The remaining unknown is what the gripper actually holds. Keeping this quantity open lets the robot ask how much effort each possible load would require before committing to an estimate.

The compiler records which quantities came from the description, which follow from the laws, and which require observations. Appendix~\ref{sec:compiler-details} describes the four input sources and the procedure for resolving each variable. The next test is whether a real controller leaves enough observable evidence to distinguish the predictions.

\section{Predicting Effort When Motion Reveals Little}
\label{sec:physics}

Suppose the hand barely moves when the parcel arrives. A predictor of joint position alone can match this observation even if it ignores the payload. By including the servo in the prediction, we can ask a sharper question. How much effort should the unloaded arm need to maintain this pose? The difference from measured effort is evidence of a mismatch, with its origin still open.

The physics core computes what the compiled sources determine, in two
parts. Deduction derives the consequences of the bound laws
(Section~\ref{sec:deduction}), and a port-Hamiltonian rollout runs the
laws forward in time (Section~\ref{sec:rollout}). Before deployment, the
physics core adds derived laws to the self-model. During deployment, it
gives the inference core its forward model and the port-balance
residual.

\subsection{Deduction}
\label{sec:deduction}

Deduction turns the general laws of the library into statements about
this robot, and each of its results serves a later step. Dynamic
inference uses the identifiable parameter combinations and the power
and impulse balances at the world ports. Events use the reset maps
derived from these balances (Section~\ref{sec:events}), and the
ownership test uses the characteristic frequencies
(Section~\ref{sec:ownership}). The rollout executes specialized laws
such as $M(q)\ddot q + C(q,\dot q)\dot q + g(q) = \tau$, and capability
queries return bounds such as the maximum payload.

Deduction is deterministic. For the multibody part, a rigid-body library
such as Pinocchio~\cite{pinocchio} computes the dynamics with RNEA and
CRBA~\cite{featherstone2008}, the gravity torque $g(q)$, and the
dynamics regressor directly from the URDF, and a numerical
decomposition of the stacked regressor yields the identifiable base
parameters~\cite{gautier1990}. For the symbolic laws, such as friction,
contact, and actuator models, computer algebra substitutes, sums,
linearizes, and takes limits. Each step records the assumptions it
introduces, so a rollout that violates an assumption can back off along
the derivation graph. A result passes a symbolic check that includes
dimensions and a comparison with numerical simulation before it enters
the self-model as a law token with the evidence level ``derived from
seed laws''. Symbolic derivation runs once in parametric form and the
rigid-body computation once per robot, both outside the control loop.

Two structural consequences in the running manipulation scenario
illustrate the value of analytical deduction. First, regarding
post-grasp identifiability: at a static pose, joint torques depend
linearly on the held object's mass $m$ and first moment $m c$ through
the static payload regressor. Whenever this regressor maintains full
rank three (away from kinematic singularities such as a vertical
wrist-roll axis), a single static pose identifies $m$ and the
components of $c$ orthogonal to gravity; the gravity-aligned offset
requires a second orientation, and full rotational inertia requires
accelerated motion. Measurements therefore constrain the aggregate
end-body parameters, while the grasp event assigns the discontinuous
increment across contact closure to the object.

Second, regarding closed-loop controller coupling: for a payload
suspended from the gripper on a cable of length $l$, stiff position
control renders the gripper an effective fixed pivot, so the load
swings at $\sqrt{g/l}$ independent of mass and mass observability
migrates entirely into controller effort (verified in
Section~\ref{sec:res-effort}). Under compliant impedance control, by
contrast, the oscillation frequency couples mass and impedance gains.
Observability and modal frequencies are thus joint properties of the
robot and its low-level controller, explaining why the self-model must
compile the controller alongside rigid-body mechanics.

\subsection{Port-Hamiltonian Rollout}
\label{sec:rollout}

To run the laws forward in time, we assemble the instantiated law graph
into a port-Hamiltonian system~\cite{vanderschaft2014}. Each entity
becomes a subsystem with its own energy and ports, and each
\emph{connects} relation becomes a power-conserving interconnection:
\begin{equation}
\begin{aligned}
\dot x &= \big(J(x) - R(x)\big)\nabla H(x) + G(x)\,u,\\
y &= G(x)^\top \nabla H(x),\\
\dot H &= -\nabla H^\top R\,\nabla H + y^\top u.
\end{aligned}
\label{eq:ph}
\end{equation}
The first-principles laws of rigid bodies and joints define the energy
$H$ and the interconnection $J$, and friction and damping enter the
dissipation $R \succeq 0$. Everything that exchanges power with the rest
of the system is a port: actuators provide control ports, the low-level
controller attaches as a subsystem through ports, and gravity, contact,
and external forces enter through world ports. Residual (RES) laws enter
only as dissipation or as passive port elements, so they cannot create
energy. Every rollout therefore satisfies the power balance by
construction, as in structured models of robot
dynamics~\cite{lutter2019,desai2021} and compositional
port-Hamiltonian learning~\cite{neary2023}.

\emph{Ports as the self--world boundary.} Ports among self and coupled
entities are internal and redistribute power, whereas ports to
world-side entities admit the world's power and impulse. The balance at
the world ports is therefore computable. For an arm with generalized
momentum $p = M(q)\dot q$ and a Coriolis matrix that satisfies
$\dot M = C + C^\top$, the port-balance residual
\begin{equation}
r(t) = K_O\Big[\,p(t) - p(0) - \int_0^t \big(\tau + C^\top\dot q -
g(q) + \tau_{w} + r\big)\,\mathrm{d}t'\Big]
\label{eq:residual}
\end{equation}
follows $\dot r = K_O(\tau_{\mathrm{ext}} - r)$ and estimates the
generalized force that enters through ports the model does not account
for. Here $\tau$ is the net modeled joint torque, $\tau_w$ the modeled
world-port forces, such as known contact wrenches, and $K_O$ a gain; a
held object that has become self enters $M$, $C$, and $g$ instead. This is the generalized momentum observer of
manipulators~\cite{haddadin2017}, generated here for any URDF.

\emph{Integration.} Structure-preserving integrators roll out many
robots and posterior samples in parallel on GPUs, differentiably. The
same rollouts produce the simulated data on which dynamic inference and
event identification are trained. When data violate an assumption of a
law, the rollout backs off along the derivation graph, and at an event
it stops, applies the reset map, and continues. In contact-rich scenes,
a learned contact solver such as NeRD~\cite{nerd} can take over the
contact part of the world ports.

\emph{A prediction the robot can test.} Suppose the hand reaches the commanded pose in both lifts. The position trace alone gives the controller little reason to prefer either hypothesis. Comparing predicted and observed effort reveals the extra demand. The remaining question is whether that demand will grow with acceleration or disappear when a person lets go.

\section{Deciding What to Revise During Interaction}
\label{sec:inference-core}

For the same effort residual, the model can increase its estimate of carried mass or infer a force at the hand. The two hypotheses make different predictions under acceleration if the external force stays fixed. We keep both possibilities available when evidence is weak. The update rule must balance two errors, accepting an external pull as mass and failing to incorporate a real load.

\begin{figure}[t]
\centering
\includegraphics[width=\columnwidth]{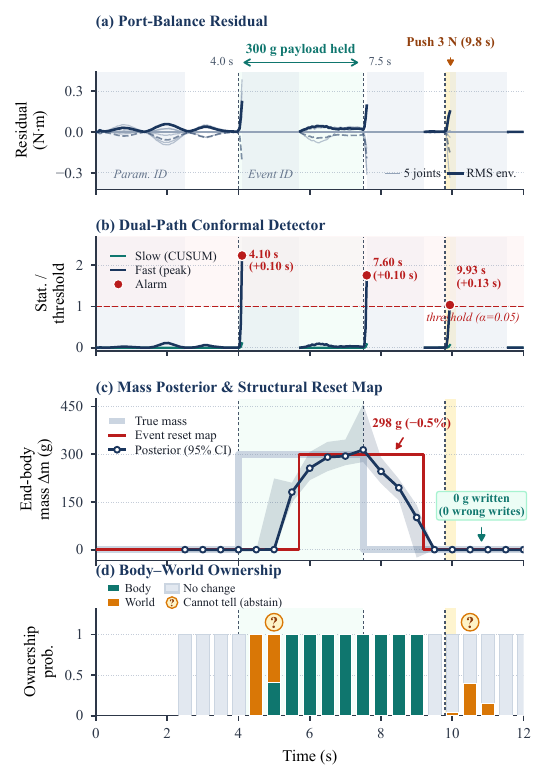}
\caption{Runtime update in the running example on the simulated
SO-ARM101: a 300~g cup is grasped at 4.0~s, lifted, and released at
7.5~s, and a lateral push of 3~N acts at 9.8~s for 0.3~s (dotted lines).
From top: port-balance residual of the five arm joints, with the
identification of the parameters and of each event shaded; the
statistics of the fast and the slow path divided by their conformal
thresholds; end-body mass, written by the reset map of each identified
event and inferred by the inference core (median and calibrated 95\%
interval of each 2~s window); ownership of the change in each window,
where ``?'' marks a ``cannot tell'' readout. The fast path raises all
three alarms, at 4.1, 7.6, and 9.93~s, and the grasp is identified as
298~g. Right after the gripper closes, the readout passes through
``world'' and ``cannot tell'' before the posterior settles on ``body''
at 291--314~g; after the release, the posterior decays as the held phase
leaves the window. The push is identified as a push, while the inference
core reads at most ``cannot tell''.}
\label{fig:runtime}
\end{figure}

Figure~\ref{fig:runtime} follows this process through a grasp, release, and push. When the simulated SO-ARM101 grasps a 300~g cup, PhysSelf estimates its mass at 298~g. The inferred mass settles between 291 and 314~g while the gripper carries the object and decays after release. This sequence illustrates what the model retains across actions and when that information expires.

\subsection{What Can Effort Alone Determine?}
A cup can remain on the table while the gripper presses against it, or it can move with the arm. These explanations make different predictions as the arm accelerates. For a point mass at the tool, the translational contribution to the effort residual is
\begin{equation}
\delta\tau_t = \underbrace{J_p(q_t)^\top(a_{p,t}-g)}_{Y_{p,t}}\Delta m
               - J_p(q_t)^\top f_t + e_t ,
\label{eq:load-reg}
\end{equation}
Here $a_{p,t}$ is tool acceleration, $f_t$ the applied world force, and $e_t$ the remaining model and measurement error. The payload regressor $Y_{p,t}$ gives the change in torque per unit mass. It equals $G_pu_t+b_p$ from Section~\ref{sec:atlas}, evaluated at $(q_t,v_t)$. With known $f_t$ and $\sum_t\|Y_{p,t}\|^2>0$, least squares gives
\[
\widehat{\Delta m}=
\frac{\sum_t Y_{p,t}^{\top}\bigl(\delta\tau_t+J_p(q_t)^\top f_t\bigr)}
{\sum_t\|Y_{p,t}\|^2}.
\] PhysSelf-Physics exploits this linearity. At rest an unknown downward force can account for the entire load term. A joint hypothesis must therefore specify both what moves with the arm and what acts on it.

\subsection{Learning Joint Explanations}
\label{sec:inference}
PhysSelf-Learned conditions on observed tokens $\mathcal T_{\rm obs}$ describing the mechanism, commands, and measured motion and effort in a window. Graph attention links each measurement to the bodies and contacts that can produce it (Appendix~\ref{sec:encoder}). A sample pairs continuous parameters $z$ with discrete ownership and event labels. Pairing them preserves the distinction between a held cup and a contact force even when both fit the initial pose.

We learn a velocity field by flow matching~\cite{lipman2023,wildberger2023}. Along the path from Gaussian noise to a physical sample, the velocity predicts the conditional mean displacement. Both $u_\phi$ and its score $s_\phi$ depend on $(z_\kappa,\kappa,\mathcal T_{\rm obs})$. For $\kappa<1$,
\begin{equation}
\begin{aligned}
z_\kappa &= (1-\kappa)\,\epsilon + \kappa\, z, \quad \epsilon \sim
\mathcal{N}(0, I),\ \kappa \in [0, 1],\\
u_\phi &\approx
\mathbb E[z-\epsilon\mid z_\kappa,\mathcal T_{\rm obs}],\\
s_\phi &=
-\frac{z_\kappa - \kappa\, u_\phi}{1-\kappa} \approx \nabla \log
p_\kappa(z_\kappa\mid\mathcal T_{\rm obs}).
\end{aligned}
\label{eq:fm}
\end{equation}
The velocity generates candidate values for one window. The score lets subsequent windows revise their relative support. A masked discrete flow~\cite{gat2024} predicts the accompanying labels. We train on randomized masks and simulated observations with
\begin{equation}
\mathcal{L} = \mathcal{L}_{\mathrm{FM}} + \beta_{D}\mathcal{L}_{\mathrm{DFM}}
+ \beta_{\mathrm{law}}\mathcal{L}_{\mathrm{law}} +
\beta_{\mathrm{rel}}\mathcal{L}_{\mathrm{rel}}.
\label{eq:loss}
\end{equation}
The first two terms teach continuous displacements and discrete labels. The law term penalizes physical residuals and short rollout errors. The relation term reconstructs missing connections, such as which quantity enters a law. Appendices~\ref{sec:pretraining} and~\ref{sec:impl} specify targets and weights. Section~\ref{sec:res-mismatch} separates these training effects from the benefit of calibration during deployment.

\subsection{Revising an Estimate Across Motions}
\emph{What carries from one motion to the next?}
A second lift tests the same link inertias from a different trajectory. To combine the two lifts without counting the prior twice, we subtract the prior score from each window's posterior score. Let $E_0(\theta)=0$. Between events, the unpruned update for the learned model is
\begin{equation}
\begin{aligned}
\Delta_n(\theta) &= \nabla_\theta\log p(\theta\mid\mathcal D_n)
                    -\nabla_\theta\log p(\theta),\\
E_n(\theta) &= \lambda E_{n-1}(\theta)+\Delta_n(\theta),\\
\nabla_\theta\log p_\lambda(\theta\mid\mathcal D_{1:n})
 &\approx \nabla_\theta\log p(\theta)+E_n(\theta).
\end{aligned}
\label{eq:compose}
\end{equation}
Here $p_\lambda$ denotes the posterior formed by weighting each window's likelihood by an exponent $\lambda^{n-k}$ for window $k\leq n$. The first lift contributes $\lambda\Delta_1$ to the second estimate. For stationary parameters and windows conditionally independent given $\theta$, their initial states, and inputs, exact scores at $\lambda=1$ recover the posterior score for all windows at the clean end of the flow. We use intermediate corrector steps as in~\cite{geffner2023}. With $0<\lambda<1$, recent motions weigh more heavily as friction drifts. We omit terms with $\lambda^{N-n}<w_{\min}$ at window $N$. Section~\ref{sec:res-mismatch} tests how much history helps.
Ownership combines
analogously in log-probability space,
\begin{equation}
\begin{aligned}
\log p_\lambda(\rho_i \mid \mathcal{D}_{1:N}) ={}& \log p(\rho_i) +
\sum_{n=1}^{N} \lambda^{N-n} \big[\log p(\rho_i \mid \mathcal{D}_n)\\
&- \log p(\rho_i)\big] + \mathrm{const},
\end{aligned}
\label{eq:compose-disc}
\end{equation}
normalized over the three classes. An amortized posterior can be
overconfident, so the widths of its credible intervals and the
probabilities of its ownership classes are calibrated once by split
conformal prediction~\cite{vovk2005} on held-out simulated windows.

\emph{Guidance and excitation.} Identifiable combinations from deduction
and the port balances of~\eqref{eq:residual} enter the score as residual
gradients during sampling. When identifiability is insufficient and the
situation is safe, a probing signal designed for information
gain~\cite{swevers1997} is added to the setpoints. A parameter-augmented
unscented Kalman filter~\cite{wan2000} runs alongside as a reference and
takes over when the posterior network fails its predictive check.
Table~\ref{tab:auxiliary} in Appendix~\ref{sec:auxiliary} reports how often this check flags a window.

\subsection{Events}
\label{sec:events}

A sudden release changes which equations apply. We test for such a switch~\cite{goebel2009} using the peak standardized residual in~\eqref{eq:residual} and a cumulative sum~\cite{page1954} sensitive to sustained deviations. The latter also uses the surprise of the observed motion under the previous estimate:

\begin{equation}
\eta_n=-\log\!\left[\frac{1}{S}\sum_{j=1}^{S}
p(\mathcal D_n\mid\theta^{(j)})\right],
\quad\theta^{(j)}\sim p(\theta\mid\mathcal D_{1:n-1}).
\label{eq:surprise}
\end{equation}
Crossing a threshold prompts a test of which change restores consistency. A grasp changes which body supports the object. A release reverses that relation. A transient push can leave the relation intact. The event model therefore resets only the affected quantities and recomputes the predictions that depend on them. Appendix~\ref{sec:event-details} specifies the event library and the tests for detecting a switch.

\subsection{Ownership Evidence and Attribution}
\label{sec:ownership}

Dynamic inference estimates ownership, defined in
Section~\ref{sec:tokens}, from two kinds of evidence. The first is
ordinary runtime data, combined across windows by~\eqref{eq:compose-disc}.
The second is a small task-independent dither added to the setpoints,
which excites each entity over a band chosen from the characteristic
frequencies derived by deduction. A self entity follows the setpoints
with a flat response, a coupled entity shows a resonance at its own
frequency, and a world entity responds through a contact port or not at
all. These responses enter dynamic inference as windows like any other
data, and Appendix~\ref{sec:auxiliary} reports the effect on abstention and attribution accuracy.

\emph{Attribution readout.} Aggregating posterior shifts by ownership,
the inference core classifies whether an observed residual stems from a
persistent body change or an external world wrench. Whenever posterior
mass remains split across hypotheses below a calibrated confidence
threshold, or the window's Fisher information is rank-deficient along
the directions separating body mass from external force, the readout
outputs \emph{safe abstention} (``cannot tell'') and locks persistent
body parameters against erroneous updates. Fig.~\ref{fig:runtime}
traces these quantities through the running manipulation scenario.

\begin{algorithm}[t]
\caption{Updating the learned posterior over one window}
\label{alg:runtime}
\begin{algorithmic}[1]
\Require self-model $\mathcal{S}$, posterior samples
$\{\theta^{(j)}\}_{j=1}^{S}$, window $\mathcal{D}_n$ with initial state
and inputs
\State test the peak of $r$ and update the CUSUM with $r$ (every cycle,
\eqref{eq:residual}) and $\eta_n$ (\eqref{eq:surprise})
\If{either statistic exceeds its conformal threshold}
  \State sample (event type, $\theta$, $\rho$) jointly, guided by $r$
  \If{a library type restores consistency}
    \State apply its reset map to $\mathcal{S}$; re-derive affected laws
    \State reset priors of affected quantities; keep the rest
  \Else
    \State write an unknown-event token
  \EndIf
\EndIf
\State encode $\mathcal{D}_n$; obtain its score $\Delta_n$ and ownership
posterior
\State sample the composed posterior~\eqref{eq:compose} with guidance;
combine ownership by~\eqref{eq:compose-disc}
\State compute attribution from the posterior
\State update world quantities and supported body estimates
\State preserve the previous body estimate on abstention
\State \Return updated $\mathcal{S}$, $\{\theta^{(j)}\}$, attribution
\end{algorithmic}
\end{algorithm}

\section{Using Physical Knowledge to Choose and Execute Actions}
\label{sec:interface}

The first moments of a lift give the robot evidence about what it is carrying. A planner can compare the inferred load with single-arm capacity and call for a second arm. Meanwhile, the controller can use the load estimate to compensate for gravity at each joint. These decisions occur at different rates and draw on the same physical state. We expose the state at both points so that we can measure the contribution of each independently.

\begin{figure}[t]
\centering
\includegraphics[width=\columnwidth]{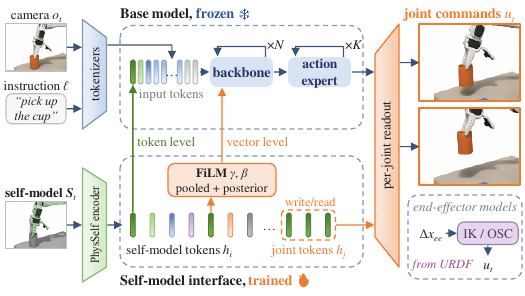}
\caption{Connecting the self-model to a base model. The base model keeps
its tokenizers, backbone ($N$ layers), and action expert ($K$
denoising steps) frozen. For unmodified off-the-shelf checkpoints evaluated
zero-shot, PhysSelf wraps the action-output pathway through the compiled
joint readout or IK-OSC controller driven by online dynamics
compensation; when internal input-side conditioning is co-trained or
adapted, only those prefix/FiLM and projection weights are updated. Input
side: the self-model tokens $h_i$ from the PhysSelf encoder enter the token
sequence as a prefix (token level; cross-attention is the alternative),
or their pooled summary and the posterior stream modulate the backbone
through FiLM (vector level). Output side: the joint tokens $h_j$
generate the write and read vectors of a per-joint readout, which turns
the action expert's output into one command per joint; end-effector
base models instead use the IK or operational-space controller and the
action ranges that the URDF yields. Pictures: the running example at the
grasp (inputs) and during the lift (commanded motion).}
\label{fig:interface}
\end{figure}

A base model connects to the self-model through its tensor view
(Section~\ref{sec:tokens}) and through the posterior stream of dynamic
inference. The self-model then replaces both parts $(B_t, A_B)$ of the
native interface in~\eqref{eq:policy}: the input side, which tells the
base model about the body and the world, and the output side, which
turns its actions into commands for the robot
(Fig.~\ref{fig:interface}).

\subsection{Input Side}
\label{sec:input}

At the token level, the embeddings $h_i$ enter the base model as a prefix or
through cross-attention, which suits VLAs and WAMs built on transformer,
diffusion, or flow-matching backbones. At the vector level, the pooled
summary $\bar h$ and the posterior stream of dynamic inference modulate
the frozen base model through FiLM~\cite{perez2018}. For base models that
contain a world model, the self-model tokens enter as a conditioning
prefix, and the internals of the world model stay as released.

\subsection{Output Side}
\label{sec:output}

The replacement follows the base model's action space. For joint-space
actions, a shared readout queried by the joint tokens replaces the
per-embodiment action head or the padded action vector: each joint token
reads out the action of its joint, with the number of joints, their
limits, and the normalization taken from the self-model. For base models whose
action expert is a flow-matching or diffusion model, we keep the
expert's tokens per time step and replace its input and output
projections. Each joint token $h_j$ generates a write vector, which
embeds the noisy action of joint $j$ into the expert's width, and a read
vector, which reads the prediction for joint $j$ from the expert's
output. The expert's transformer layers and sequence length stay as
released, and the same expert serves robots with any number of joints.

For end-effector actions, such as poses or increments, the action is
shared across embodiments. What is specific to each robot is the map
from the end effector to the joints, an IK or operational-space
controller, and the range and normalization of the action, namely the
reachable workspace, bounds on end-effector velocity and acceleration,
and the opening range of the gripper. The self-model computes all of
these from the URDF: perspective writes the controller as a
known-algorithm law, and body reading and deduction supply the ranges.

In both cases, a new robot connects directly through its description
file and platform configuration. Specifically, PhysSelf supports two complementary interface regimes while
keeping all base-model weights frozen: (i)~a \emph{zero-shot runtime
pathway} for unmodified checkpoints (evaluated across six VLAs/WAMs in
Section~\ref{sec:res-onboard} and paired with structured self-model
state tokens $B_t$ for a frozen multimodal VLM in
Section~\ref{sec:res-bilateral}), in which compiled URDF IK-OSC or
joint-space translation maps base-policy actions while the online self-model
belief drives both semantic skill selection and 100~Hz dynamic
compensation; and (ii)~a \emph{learned lightweight input-adapter
pathway} (Section~\ref{sec:res-bilateral}), in which compact FiLM or
token-prefix adapters are trained solely on source embodiments to
inject $B_t$ into a frozen policy backbone and transfer zero-shot to
unseen robots.

The two uses of the estimate can be tested separately. If the planner alone knows the load, it may select the correct grasp yet fail to hold the parcel. If only the controller compensates, it may faithfully execute a poor choice. We test both possibilities by controlling access to the estimate during a probe lift and the action that follows (Section~\ref{sec:res-bilateral}).

\section{How Physical Knowledge Changes Action}
\label{sec:experiments}

We test the two directions of~\eqref{eq:refinement}. What can the robot learn from motion and effort across successive observations? How does using that knowledge during one action affect the next decision?

In the arm studies we compare analytical regression with learned inference. We train the shared 6.4M-parameter estimator on seven source arms and hold out FR3, FR3-Duo, and UR5e (Table~\ref{tab:scope} in Appendix~\ref{sec:protocols}). We evaluate per-joint calibration separately to isolate the effect of inaccurate mechanics.

\subsection{Building and Testing a Prediction}
\label{sec:res-correct}
Before lifting anything, the robot needs to predict how a candidate load changes the effort required at each joint. Across 4,865 queries on 35 held-out robot descriptions, PhysSelf identifies the variables required by physical laws with 99.88\% F1 (Table~\ref{tab:res-resolution} in Appendix~\ref{sec:measurements}). We test the resulting predictions across poses.

\emph{Self--World Atlas.} We sample 4,096 distinct poses per arm using a scrambled Sobol sequence in the joint ranges within $\pm\pi/2$ of the home pose. At each pose we evaluate the response in Section~\ref{sec:atlas} at zero velocity for the designated tool. The resulting \textbf{40,960 response maps} include the nominal inertia and bias, the spatial Jacobian, and the response to added mass. Each model--pose pair counts once, regardless of how many loads or accelerations we later query. The sampling range describes joint coordinates without collision filtering.

\begin{table}[t]
\centering
\caption{Self--World Atlas. Percentiles of $\lambda_{\max}(G_p)$ in m$^2$ over 4,096 poses per model. Larger values predict a greater torque difference for the same mass and joint-acceleration budget. FR3-Duo uses the left tool.}
\label{tab:kb-scale}
\footnotesize
\begin{tabular*}{\columnwidth}{@{\extracolsep{\fill}}lrrrr@{}}
\toprule
Arm & DoF & P5 & Median & P95\\
\midrule
Dobot CR5 & 6 & 0.248 & 0.671 & 1.101 \\
FR3 & 7 & 0.208 & 0.583 & 0.942 \\
FR3-Duo & 14 & 0.207 & 0.579 & 0.941 \\
Kinova Gen3 & 7 & 0.259 & 0.642 & 0.990 \\
KUKA iiwa 14 & 7 & 0.343 & 0.790 & 1.116 \\
Niryo Ned2 & 6 & 0.095 & 0.230 & 0.332 \\
OpenMANIPULATOR-X & 4 & 0.039 & 0.110 & 0.199 \\
SO-ARM101 & 5 & 0.076 & 0.159 & 0.258 \\
UR5e & 6 & 0.158 & 0.540 & 1.133 \\
WidowX 250s & 6 & 0.086 & 0.212 & 0.438 \\
\bottomrule
\end{tabular*}
\end{table}

\emph{What does pose change?} On UR5e the 95th percentile of the response gain is $7.15\times$ the 5th percentile (Table~\ref{tab:kb-scale}). Thus even for one robot and the same added mass, the best torque contrast available under a fixed acceleration budget varies substantially with pose. This suggests choosing a probing posture as well as a direction.

\emph{Execution checks.} At every pose we add a 1~kg point mass at the tool in MuJoCo and recompute the bias and mass matrix. The changes agree with $-J_p^\top g$ and $G_p$ to within $10^{-8}$ in their respective SI units. A separate recursive inverse-dynamics implementation reproduces the reference joint efforts within $10^{-7}$~N$\cdot$m at 120 moving states with a payload and external wrench. We also test the multiport interface at two fingertips of an Allegro Hand and two wheel frames of a floating-base closed-chain biped. These interface checks use generalized forces before contact reactions.

\subsubsection{What the SO-ARM101 Feels While Holding Still}
\label{sec:real}

Can a robot sense a change in the load while the controller keeps the arm on target? We measure joint motion and motor effort together on a six-axis SO-ARM101 (five arm joints plus a gripper). Its serial-bus servos report position through 12-bit magnetic encoders and effort through signed duty-cycle load telemetry at 30~Hz.

\label{sec:real-effort}

We analyze three hardware batches recorded on the physical SO-ARM101
under eight identical 6~s position-command programs per batch: unloaded,
carrying a 6~g block, and carrying a 47~g wrench in the gripper.

\emph{Where the payload appears.} Under tight low-level position servo
tracking, the 47~g wrench alters joint angles by only 0.33$^\circ$ RMS
across the program, making the payload nearly invisible to kinematic
state alone. By contrast, it shifts the mean shoulder and wrist load
readings by 1.9\% and 0.8\% of rated torque, with 95\% confidence
intervals strictly excluding zero, while the 6~g block establishes the
repeatability floor of both channels. This directly confirms the
port-Hamiltonian effort-redistribution mechanism derived in
Section~\ref{sec:deduction}: under stiff tracking, body changes migrate
from joint motion into controller effort.

A static load estimate recovered 19.8~g of the 47~g wrench. The shoulder thus provides a sensitive indication of a load, while gearbox friction affects the conversion from effort to mass. The slow motion also explains why the robot can detect a change yet still need a more informative movement to learn its cause, while predictive gating flags uncalibrated hardware windows before any body parameter rewrite (Appendix~\ref{sec:hardware-calibration}).

\subsubsection{Using Effort During Motion}
\label{sec:res-effort}

In the simulated arm benchmark with six frozen policies, adding effort feedback reduces tracking RMSE by a factor of $2.2$--$2.6$ across the representative arm configurations in Table~\ref{tab:res-effort} in Appendix~\ref{sec:measurements} (up to $2.8\times$ across all ten policy--arm groups in Table~\ref{tab:res-onboard}). On Cosmos Policy, for example, error falls from 227.21 to 101.28~mm. On RDT-1B it falls from 293.00 to 122.93~mm.

What should the robot do with that information when two causes demand the same effort?

\subsection{Which Changes Should Follow the Robot?}
\label{sec:res-change}

A controller can respond to an unexpected pull immediately. Updating its estimate of carried mass requires evidence that the load will move with the arm. To test these capabilities separately, we compare ten controllers across all three held-out arms
(FR3, FR3-Duo, UR5e), both action pathways
(EEF and Joint), and 5 trial realizations, comprising \emph{900 standard mid-episode
perturbation episodes} and \emph{300 matched-pair evaluations (30 per controller)} (Table~\ref{tab:res-change}). Figures~\ref{fig:res-severity} and~\ref{fig:res-distributions} in Appendix~\ref{sec:perturbations} show how errors vary with perturbation strength and across individual episodes.

\begin{table*}[t]
\centering
\caption{Ten controllers under mid-episode perturbations (900 episodes, 30 per arm and controller) and matched loads and pulls (300 pairs, 10 per arm and controller). In this controlled baseline suite, Native executes the nominal Static URDF controller; each controller scores 0.500 during the static phase.}
\label{tab:res-change}
\renewcommand{\arraystretch}{1.1}
\footnotesize
\setlength{\tabcolsep}{3.5pt}
\begin{tabular}{@{}l ccc ccc ccc ccc@{}}
\toprule
& \multicolumn{3}{c}{Standard RMSE (mm) $\downarrow$} & \multicolumn{3}{c}{Standard Post-Peak (mm) $\downarrow$} & \multicolumn{3}{c}{Counterfactual RMSE (mm) $\downarrow$} & \multicolumn{3}{c}{CF Wrong-Body Rate $\downarrow$} \\
\cmidrule(lr){2-4}\cmidrule(lr){5-7}\cmidrule(lr){8-10}\cmidrule(lr){11-13}
Controller & FR3 & FR3-Duo & UR5e & FR3 & FR3-Duo & UR5e & FR3 & FR3-Duo & UR5e & FR3 & FR3-Duo & UR5e \\
\midrule
Native & 229.94 & 283.39 & 195.23 & 295.42 & 318.06 & 249.62 & 166.77 & 192.55 & 148.84 & 0.000 & 0.000 & 0.000 \\
Static URDF & 229.94 & 283.39 & 195.23 & 295.42 & 318.06 & 249.62 & 166.77 & 192.55 & 148.84 & 0.000 & 0.000 & 0.000 \\
Causal-TCN~\cite{feelingload} & 229.94 & 283.39 & 195.23 & 295.42 & 318.06 & 249.62 & 166.77 & 192.55 & 148.84 & 0.000 & 0.000 & 0.000 \\
RMA~\cite{rma} & 689.95 & 359.89 & 603.81 & 895.17 & 730.90 & 955.06 & 415.98 & 180.45 & 507.84 & 0.000 & 0.000 & 0.000 \\
MIE~\cite{mie2026} & 225.43 & 275.29 & 192.95 & 271.13 & 293.24 & 244.06 & 166.77 & 192.53 & 148.84 & 0.000 & 0.001 & 0.000 \\
SplitAdapter~\cite{splitadapter} & 130.05 & 223.09 & 261.58 & 316.91 & 533.22 & 561.52 & 154.91 & 156.63 & 279.40 & 0.075 & 0.302 & 0.988 \\
Switching-UKF & 94.35 & 165.58 & 118.91 & 132.02 & 170.25 & 158.32 & 35.40 & 40.90 & 64.71 & 0.739 & 0.693 & 0.703 \\
Adaptive Momentum & 87.11 & 123.25 & 78.37 & 221.01 & 341.55 & 163.74 & 33.36 & 43.63 & 56.89 & 0.000 & 0.000 & 0.000 \\
\midrule
PhysSelf-Physics (Ours) & \textbf{37.75} & \textbf{61.38} & \textbf{52.39} & \textbf{109.09} & \textbf{140.90} & \textbf{142.29} & 28.06 & \textbf{34.76} & 50.38 & \textbf{0.000} & \textbf{0.000} & \textbf{0.000} \\
PhysSelf-Learned (Ours) & 39.88 & 67.32 & 62.72 & 111.88 & 162.52 & 168.99 & \textbf{25.75} & 39.36 & \textbf{48.40} & \textbf{0.000} & \textbf{0.000} & \textbf{0.000} \\
\bottomrule
\end{tabular}
\end{table*}

\emph{Adapting to loads while protecting the mass estimate.}
Table~\ref{tab:res-change} measures both how closely the tool follows its target and what the robot retains after a disturbance. Across the three arms in the standard perturbation suite, Static URDF yields 195.23--283.39~mm tracking RMSE. The two PhysSelf variants reduce this range to \textbf{37.75--67.32~mm} and limit post-removal overshoot to 109.09--168.99~mm. In the matched test, a false write occurs when the estimated mass on the external-pull branch exceeds 5\% of the reference mass scale. Both variants record \textbf{zero false writes} across 30 pulls each.

The two measures reveal different properties of an update rule. On FR3, for example, Switching-UKF reduces tracking error from 229.94 to 94.35~mm, yet its wrong-body rate under matched pulls is 73.9\%. Adaptive Momentum keeps that rate at zero and achieves 87.11~mm. PhysSelf-Physics reaches \textbf{37.75~mm} while preserving the mass estimate on every matched pull.

\emph{Discrimination under matched loading.}
During the 500~ms window beginning 100~ms after motion onset, PhysSelf-Physics scores 0.500 and PhysSelf-Learned scores 0.542. Correct labels on both branches earn 1, reversed labels earn 0, and either abstention or identical labels earn 0.5. The score measures how well motion separates the two causes. The false-write count measures what the robot retains after a pull.

\emph{Recovery after removal.}
We average the available branch decay times within each pair. Mean recovery takes \textbf{66.8~ms} for PhysSelf-Physics (25 pairs with measurable decay) and \textbf{60.7~ms} for PhysSelf-Learned (30 pairs).

\subsubsection{Holding On, Letting Go, and Changing Support}
\label{sec:res-floating}
\begin{figure*}[t]
\centering
\includegraphics[width=\textwidth]{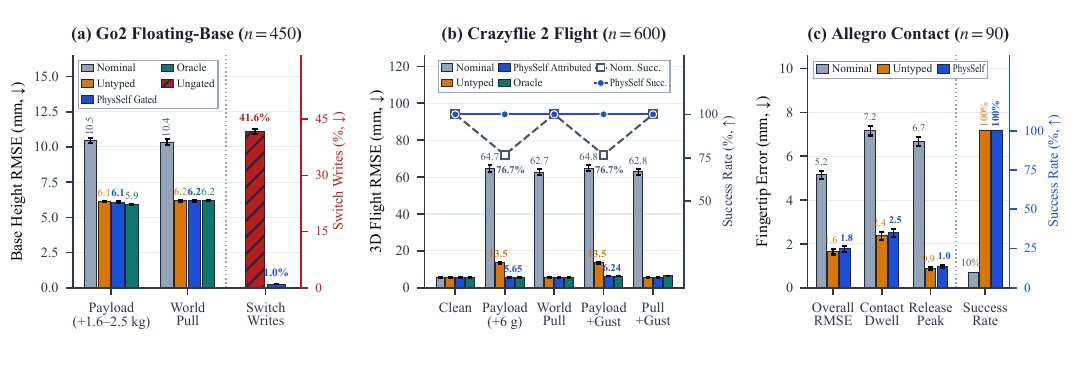}
\caption{Closed-loop verification across non-arm embodiments ($n=1,140$).
(a)~Floating-base Unitree Go2 across four support transfers per episode
($n=450$): PhysSelf cuts height RMSE from 10.45/10.35 to 6.07/6.19~mm
(0 falls, 30/30 success, matching Oracle) and cuts post-switch writes
from 41.6\% to 1.00\% (0 wrong-body writes).
(b)~Crazyflie~2 aerial flight with wind gusts ($n=600$): Nominal fails
23.3\% under payload and Untyped degrades to 13.5~mm from tilt
coupling, whereas PhysSelf reaches 5.65/6.25~mm (100\% success, 10--28~mg
MAE). (c)~16-DOF Allegro Hand contact switching ($n=90$): PhysSelf raises
success from 3/30 to \textbf{30/30} and cuts errors 2.9$\times$ with 0
wrong-body writes.}
\label{fig:res-floating}
\end{figure*}

A foot leaving the ground, a gust in flight, and a fingertip breaking contact all change the forces on a robot. The useful prediction differs in each case (Fig.~\ref{fig:res-floating}). On Go2, a support switch invalidates the preceding contact estimate. Resetting that evidence reduces the fraction of updates to physical parameters in the 280~ms following a switch from 41.60\% to 1.00\% under load. On Crazyflie~2, a payload follows the aircraft as it tilts while a gust can change independently. PhysSelf reaches 6.25~mm tracking RMSE with both present. On the Allegro Hand, the controller must respond to contact and then release. Successful trials rise from 3/30 to 30/30 (Table~\ref{tab:res-floating} in Appendix~\ref{sec:perturbations}).

\subsection{What Should the Robot Carry Forward?}
\label{sec:res-mismatch}

\emph{How much history helps?} For each simulated SO-ARM101 sequence we estimate the final physical parameters from the last $N$ motions, given the ownership class (Table~\ref{tab:sensitivity} in Appendix~\ref{sec:sensitivity}). With fixed mechanics and $\lambda=1$ in~\eqref{eq:compose}, mean absolute error in the scale of link masses and inertias falls from 0.011 for one motion to \textbf{0.007} for four, then rises to 0.060 for sixteen. A short history improves the estimate, but errors can accumulate over longer histories.

In separate sequences, dry friction triples over 16 motions. Discounting earlier evidence reduces friction torque error from 15.5 to \textbf{9.1}~mN$\cdot$m as $\lambda$ decreases from 1 to 0.8. At 0.6 the error rises to 12.4~mN$\cdot$m. Even as the joints change, earlier motions still inform the current estimate.

\emph{Which information improves estimation?} A small arm and a large one can experience comparable relative loads at very different torques. Removing the scaling in~\eqref{eq:nondim} lowers accuracy from 95\% to 72\% on the small arm and from 83\% to 69\% on the large one. Removing graph attention has a smaller effect, raising mass error from 5.3 to 6.0~g. Replacing distributional inference with point regression raises it to 7.2~g (Table~\ref{tab:ablations-sm} in Appendix~\ref{sec:ablations}). These comparisons distinguish the benefit of expressing quantities relative to the body from that of learning relations among them.

In a separate training study, adding relation reconstruction to the two flow losses in~\eqref{eq:loss} raises ownership accuracy from 71.55\% to 83.30\%. Adding both auxiliary terms gives 83.20\% and the lowest torque residual (0.0326~N$\cdot$m). The two objectives emphasize which body a quantity belongs to and how well it explains the measured effort, respectively (Table~\ref{tab:res-eq8-scaling} in Appendix~\ref{sec:calibration}).

\emph{When is a direct estimate preferable?} With accurate arm descriptions, PhysSelf-Physics achieves lower tracking RMSE on all three arms in Table~\ref{tab:res-change}. To isolate the cost of waiting for evidence, we apply the same 10~Hz validation schedule to analytical estimates on FR3 and FR3-Duo. Payload RMSE rises from 31.48 to 39.00~mm, close to the learned estimator's 37.87~mm. Thus validation delay alone can account for much of the gap in this test (Appendix~\ref{sec:calibration}).

\begin{table}[t]
\centering
\caption{When does learning joint mechanics improve tracking? Continuous tracking RMSE (mm) over 2,304 simulated episodes on three held-out arms. The last column gives the fraction of episodes accepting a correction under the stricter gate.}
\label{tab:prior-test}
\footnotesize
\setlength{\tabcolsep}{3pt}
\begin{tabular}{@{}lrrrr@{}}
\toprule
Mismatch & Physics & Learned & Gated & Accepted\\
\midrule
Nominal & 17.28 & 17.28 & 17.28 & 0.0\%\\
Strong & \textbf{20.74} & 23.60 & 22.20 & 97.9\%\\
Severe nonlinear & 31.06 & \textbf{25.70} & 26.18 & 100\%\\
\bottomrule
\end{tabular}
\end{table}

\emph{When should the robot revise its own mechanics?} A payload changes the effort of one grasp. An error in joint friction can bias every grasp. To isolate the second effect we vary inertia and friction during continuous tracking, with no abrupt payload changes. A compact per-joint flow model built on the same nondimensional conditional flow formulation and trained on the seven source arms proposes joint-level inertia and friction corrections. The learned variant checks the reduction in torque residual. The stricter gate also requires evidence of mismatch and a reduction of at least 25\% (Appendix~\ref{sec:calibration}).

Table~\ref{tab:prior-test} shows where the advantage changes hands. Under strong mismatch the stricter test improves tracking over the more permissive one, yet direct physics remains most accurate. Under severe nonlinear mismatch, learned corrections reduce error by 17.3\%, or 15.7\% with the stricter gate. The physical distinction is clearest at a reversal. Dry friction changes sign with velocity, so rescaling inertia alone cannot capture its torque across motions. From strong to severe mismatch, added dry friction rises from 2--5\% to 6--10\% of rated joint torque. With higher damping and larger possible inertia errors as well, joint calibration becomes more valuable in the severe regime.

\subsection{Can One Estimate Improve Both Choice and Execution?}
\label{sec:res-bilateral}

\begin{figure*}[t]
\centering
\includegraphics[width=\textwidth]{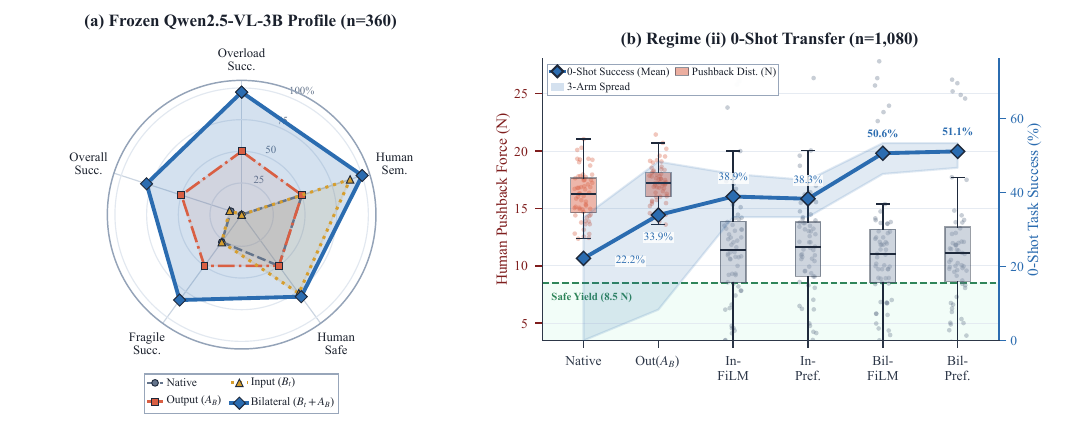}
\caption{How physical knowledge affects decisions and execution.
(a)~Across three simulated tasks with frozen Qwen2.5-VL-3B (360 episodes), the state estimate improves action selection and compensation helps the controller execute the chosen action. Using both yields 93.3\% semantic accuracy and 78.9\% task success.
(b)~Transfer to FR3, FR3-Duo, and UR5e (1,080 episodes). Boxes and points show pushback force, with the 8.5~N yield threshold marked in green. Blue diamonds and bands show task success and its spread across arms. Combining compensation with FiLM or token-prefix inputs lowers mean pushback from 17.1~N to 11.7 or 12.9~N, respectively.}
\label{fig:res-bilateral-vlm}
\end{figure*}

Should the robot recruit a second arm, yield to a person, or slow down before setting a parcel down? Each choice depends on physical information that may be absent from the image. We vary access to the state estimate ($B_t$) independently of action compensation ($A_B$). This separates a policy's ability to choose the appropriate action from the controller's ability to carry it out (Fig.~\ref{fig:res-bilateral-vlm}, Table~\ref{tab:res-bilateral}).

\begin{table}[t]
\centering
\caption{Bilateral interface 2$\times$2 ablation on held-out FR3, FR3-Duo, and UR5e: frozen Qwen2.5-VL-3B semantic tasks ($n=360$) and Regime~(ii) zero-shot FiLM/Prefix transfer ($n=1,080$). Best per column in \textbf{bold}.}
\label{tab:res-bilateral}
\renewcommand{\arraystretch}{1.08}
\scriptsize
\setlength{\tabcolsep}{1.6pt}
\begin{tabular}{@{}l cccc@{}}
\toprule
\multicolumn{5}{@{}l}{\emph{Bilateral Semantic Manipulation: Frozen Qwen2.5-VL-3B ($n=90$ per interface)}} \\
Interface & Succ.\ $\uparrow$ & Sem.\ $\uparrow$ & Overl./Frag. & Push.\ $\downarrow$ \\
\midrule
Native & 8.9\% & 50.0\% & 0.0\% / 26.7\% & 19.3~N \\
Output-Only ($A_B$) & 50.0\% & 50.0\% & 50.0\% / 50.0\% & 19.2~N \\
Input-Only ($B_t$) & 10.0\% & 81.1\% & 0.0\% / 26.7\% & 9.9~N \\
\textbf{Bilateral ($B_t{+}A_B$)} & \textbf{78.9\%} & \textbf{93.3\%} & \textbf{96.7\% / 83.3\%} & \textbf{8.2~N} \\
\midrule
\multicolumn{5}{@{}l}{\emph{Regime~(ii) Learned Input Conditioning: 0-Shot Transfer ($n=180$ per interface)}} \\
Interface & Overall $\uparrow$ & Nom./Payl. & Hum.\ $\uparrow$ & Push.\ $\downarrow$ \\
\midrule
Native & 22.2\% & 66.7\% / 0.0\% & 0.0\% & 16.2~N \\
Output-Only ($A_B$) & 33.9\% & 68.3\% / 33.3\% & 0.0\% & 17.1~N \\
Input-Only (FiLM) & 38.9\% & 100\% / 0.0\% & \textbf{16.7\%} & 13.1~N \\
Input-Only (Prefix) & 38.3\% & 100\% / 0.0\% & 15.0\% & 11.7~N \\
\textbf{Bilateral (FiLM)} & 50.6\% & \textbf{100\% / 36.7\%} & 15.0\% & \textbf{11.7~N} \\
\textbf{Bilateral (Prefix)} & \textbf{51.1\%} & \textbf{100\% / 36.7\%} & \textbf{16.7\%} & 12.9~N \\
\bottomrule
\end{tabular}
\end{table}

\emph{High-level semantic decision-making with a frozen VLM.} We
connect a frozen multimodal foundation model (Qwen2.5-VL-3B, zero
fine-tuning) to three closed-loop MuJoCo manipulation tasks with
visually identical parcels across 30 balanced trials per task
($n=360$ episodes): (1)~\emph{Overload Replanning} on FR3-Duo, where
parcels lie either within the 3.0~kg continuous single-arm rating
(1.0--1.9~kg) or above it (4.2--5.4~kg), requiring a choice between
single-arm lift and bimanual cooperative load sharing;
(2)~\emph{Human-Push Yield vs.\ Payload Carry} on FR3, where a human
stands adjacent in every camera frame and either applies an external
push (14--22~N) or observes a hidden payload (1.6--2.4~kg), requiring
compliant admittance yield versus stiff payload compensation; and
(3)~\emph{Fragile Velocity Scaling} on UR5e, requiring fast placement
for light objects (0.3--0.7~kg) and gentle deceleration for heavy
objects (2.6--3.6~kg) to cap touchdown impact momentum
($\le 0.45$~N$\cdot$s). PhysSelf estimates $B_t$ from 30~Hz effort telemetry. The policy receives this estimate in the two input-enabled conditions.

\emph{Choosing an action and completing it.} The two single-interface conditions reveal different effects (Table~\ref{tab:res-bilateral}). With the physical state as input, decision accuracy rises from 50.0\% to \textbf{81.1\%}. The arm still sags by 65.5--78.0~mm under gravity, and task success reaches 10.0\%. With compensation alone, task success rises from 8.9\% to \textbf{50.0\%} while decision accuracy stays at 50.0\%.

Combining the two paths yields \textbf{93.3\%} decision accuracy and \textbf{78.9\%} task success. The robot completes 96.7\% of overload trials and 83.3\% of fragile-object trials. In the human interaction task, it selects the correct response in every trial and satisfies the safety criterion in 80.0\%, with mean resistance falling from 19.3 to 8.2~N.

\emph{How does execution shape the next decision?} On UR5e the robot must choose a placement speed after a probe lift. Both input-enabled conditions give the planner an estimate from that lift. Enabling compensation during the lift raises subsequent decision accuracy from 53.3\% to \textbf{83.3\%}. The action thus shapes the evidence used to plan the next one, closing the loop in~\eqref{eq:refinement}.

\subsubsection{From Planning to Tracking}
\label{sec:res-onboard}

We test whether a physical model compiled for a new arm can improve control without changing the policy weights. Across 768 simulated episodes, the six policies span 0.9B--7.7B parameters and a $74\times$ range of inference latency. Relative to Static URDF (\textbf{193.09--293.01~mm}), PhysSelf-Physics reduces mean tracking RMSE to \textbf{32.86--57.33~mm} and PhysSelf-Learned to \textbf{35.93--55.05~mm}. Physics has lower RMSE in seven of the ten policy--arm groups and Learned in three. Here PhysSelf acts through the output-side controller $A_B$ (Regime~(i), Section~\ref{sec:interface}) with the baseline two-loss flow weights $(\beta_D, \beta_{\mathrm{law}}, \beta_{\mathrm{rel}})=(0.5,0,0)$, while Appendix~\ref{sec:calibration} ablates adding the law and relation terms. Across the rows of Table~\ref{tab:res-onboard}, the reduction ranges from \textbf{71.9\% to 84.4\%}. Both PhysSelf variants maintain zero wrong-body writes across the reported policy and arm groups.

\begin{table*}[t]
\centering
\caption{Six frozen policies and eight control interfaces on held-out arms (FR3, FR3-Duo, UR5e) with rendered RGB feedback. Values report mean tracking RMSE (mm, $\downarrow$); best per row in \textbf{bold}. All PhysSelf runs maintain 0.000 wrong-body writes.}
\label{tab:res-onboard}
\renewcommand{\arraystretch}{1.12}
\footnotesize
\setlength{\tabcolsep}{3.3pt}
\begin{tabular}{@{}l l c cccccccc@{}}
\toprule
Base model & Held-out arms & Path & Native & Static URDF & Native+Eff. & Adapt.~Mom. & SplitAdapter & MIE & PhysSelf-Phys. & PhysSelf-Learn. \\
\midrule
X-VLA (0.9B) & FR3 & EEF & 210.29 & 210.29 & 75.08 & 78.30 & 112.35 & 204.68 & \textbf{32.86} & 35.93 \\
X-VLA (0.9B) & FR3-Duo, UR5e & EEF & 221.95 & 221.96 & 86.35 & 90.16 & 255.24 & 211.12 & 51.55 & \textbf{48.54} \\
RDT-1B (1.2B) & FR3, FR3-Duo & Joint & 293.00 & 293.01 & 122.93 & 121.29 & 175.85 & 291.69 & \textbf{54.09} & 55.05 \\
RDT-1B (1.2B) & UR5e & Joint & 203.79 & 203.78 & 83.99 & 82.96 & 219.67 & 202.96 & 57.33 & \textbf{47.15} \\
$\pi_{0.5}$ (3.3B) & FR3 & EEF & 222.51 & 221.06 & 85.72 & 84.14 & 151.32 & 210.95 & 39.40 & \textbf{38.92} \\
$\pi_{0.5}$ (3.3B) & FR3, FR3-Duo & EEF & 221.86 & 219.35 & 81.46 & 81.42 & 167.49 & 209.26 & \textbf{43.62} & 48.72 \\
GR00T N1.6 (3.29B) & FR3, FR3-Duo & EEF & 228.73 & 228.11 & 99.89 & 96.82 & 204.59 & 217.56 & \textbf{46.73} & 48.33 \\
GR00T N1.6 (3.29B) & UR5e & EEF & 193.69 & 193.09 & 72.73 & 71.17 & 273.99 & 186.33 & \textbf{48.19} & 54.17 \\
Cosmos Policy (2B) & FR3, FR3-Duo & EEF & 227.21 & 227.21 & 101.28 & 99.23 & 148.42 & 218.84 & \textbf{43.31} & 45.56 \\
OpenWAM (7.67B) & FR3, FR3-Duo & EEF & 227.03 & 227.38 & 100.35 & 98.71 & 156.47 & 216.66 & \textbf{45.08} & 47.01 \\
\bottomrule
\end{tabular}
\end{table*}

A separate 1,800-rollout study confirms the gain for both end-effector and joint commands (Fig.~\ref{fig:res-curves} in Appendix~\ref{sec:transfer}).

In 90 paired rollouts with a frozen EmbodiX reimplementation~\cite{embodix}, replacing Static URDF with PhysSelf-Physics reduced tracking RMSE against the same task trajectory from 256.36 to 64.95~mm (Appendix~\ref{sec:transfer}).

With asynchronous posterior updates, PhysSelf adds 0.17--0.21~ms per control step on average across the six policies. Compiling a new arm from its URDF takes 4.8~ms after one-time encoder training of 0.8~GPU-h (Table~\ref{tab:res-compute} in Appendix~\ref{sec:runtime-tests}).

\subsubsection{From Arm Tracking to a Wheeled-Biped Jump}
An arm must support a parcel throughout a lift. A jumping robot must carry added mass through flight, even as a headwind subsides at takeoff. We tested whether this distinction improves execution on a custom 3.25~kg wheeled biped (V9-C; four actuated hip/wheel DoFs, closed-chain four-bar legs, and an 18.6~J twin-spring launcher released via a 35~ms clutch) in MuJoCo (Table~\ref{tab:q5-jump}). Starting from rest, the robot rolls toward a 21~cm recessed pit, jumps, and recovers its balance. PhysSelf uses simulated generalized positions, velocities, and contact wrenches to estimate the added mass and external force. A confirmed mass updates the wheel feedback gains through landing, while a headwind estimate increases the approach speed reference.

\begin{table}[t]
\centering
\caption{Wheeled-biped (V9-C) broad jumps in simulation. The first five columns count successful jumps by condition. Cross counts touchdowns at or beyond the far edge without a pit hit. Success also requires tilt below $25^\circ$ at 4.1~s. The second header row gives the number of runs per interface.}
\label{tab:q5-jump}
\footnotesize
\setlength{\tabcolsep}{2pt}
\begin{tabular*}{\columnwidth}{@{\extracolsep{\fill}}lrrrrrrr@{}}
\toprule
Interface & Base & Load & Pull & Wind & Both & Cross & Success \\
Runs & 13 & 27 & 27 & 17 & 12 & 96 & 96 \\
\midrule
Native & 13 & 10 & 27 & 0 & 12 & 79 & 62 \\
Static & 13 & 10 & 27 & 0 & 12 & 79 & 62 \\
Gain +15\% & 13 & 24 & 27 & 0 & 8 & 79 & 72 \\
Adapt. mom. & 13 & 22 & 13 & 0 & 0 & 74 & 48 \\
Split & 13 & 19 & 27 & 0 & 12 & 79 & 71 \\
MIE & 13 & 10 & 27 & 0 & 12 & 79 & 62 \\
PhysSelf-Phys. & 13 & 22 & 27 & 17 & 8 & 96 & \textbf{87} \\
PhysSelf-Learn. & 13 & 22 & 27 & 17 & 8 & 96 & \textbf{87} \\
\bottomrule

\end{tabular*}
\end{table}

All eight interfaces share the same nominal approach speed and takeoff rule across 768 simulated rollouts.

PhysSelf-Learned transferred zero-shot from the seven source arms to V9-C without biped training. Both variants retained the added mass in all 39 loaded trials and kept mass at zero in all 57 unloaded trials, including 27 matched pulls. The mean fraction of steps flagged as wrong-body writes was 0.0000 for both variants versus 0.0581--0.0965 for the adaptive baselines (Appendix~\ref{sec:biped-protocol}).

Mean final tilt fell from $37.5^\circ$ to $11.9^\circ$. Each variant crossed the gap in \textbf{96/96} trials and finished upright in \textbf{87/96} (90.6\%), up from 62/96 (64.6\%) for native control. The largest gain came in headwinds (17/17 versus 0/17). With both wind and load the ordering reversed (8/12 versus 12/12). All nine failures per variant occurred with the same initial condition and a 0.468~kg load. Each jump cleared the far edge but exceeded the final tilt limit, isolating balance recovery after touchdown as the next control challenge. Giving each scenario--condition pair equal weight yields 91.3\% for PhysSelf and 67.5\% for native control.

Both tasks turn on a prediction about the next action. A load still requires support at touchdown or handover. A force that ended at takeoff or release should no longer affect the command.

\section{Discussion}
\label{sec:discussion}

\subsection{What Does the Robot Learn About Itself?}
One lift tests properties with different lifetimes. The parcel's mass matters until release. The arm's inertias remain relevant across grasps. Friction can drift between them. These distinctions explain why PhysSelf resets a coupling at release, combines evidence about link inertias, and discounts older observations of friction (Section~\ref{sec:res-mismatch}).

\subsection{How Does Physical Knowledge Improve with Use?}
A useful criterion for choosing an estimator is whether the current model predicts effort accurately on the time scale of the action. When it does, direct regression responds to a new load without waiting for a validation window. When a persistent discrepancy recurs across movements, a learned correction can improve the next prediction. The crossover in Table~\ref{tab:prior-test} makes this distinction concrete: even a correction that fits recent effort better pays off in tracking only in the most severe of the three regimes tested.

The robot also influences what it can observe. On the SO-ARM101, the motors reveal a load through the effort of holding still. In fragile placement, the way the arm supports the parcel during the probe shapes the evidence the planner uses to choose a safe placement speed (Section~\ref{sec:res-bilateral}).

\subsection{What Transfers Across Bodies?}
\label{sec:generality}

The same principle applies when a foot leaves the ground, a gust subsides, or a fingertip loses contact (Section~\ref{sec:res-floating}). Each event changes which forces matter for the next prediction. On V9-C a headwind changes the approach command, while the load continues to affect balance after touchdown. For brief fingertip contacts, learned contact solvers~\cite{nerd} could improve the prediction at the contact port.

\emph{Two time scales of action.} Across six policies, inference latency varies by a factor of 74. The self-model can update the control signal between policy calls and pass the latest body estimate to the next decision. The interface supports both end-effector and joint commands, which explains how the same compiled model can serve policies with different action representations. In the learned input setting, FiLM and token-prefix conditioning transfer this physical information to held-out arms with task success of 50.6\% and 51.1\%, respectively, compared with 33.9\% for output compensation alone.

\subsection{Choosing the Next Observation}
\label{sec:limitations}

\emph{Choosing a probing motion.} The Atlas predicts which motions amplify the torque difference between a payload and a fixed pull (Section~\ref{sec:matched}). In the matched trials both variants preserved the mass estimate in 30/30 pulls. Pair scores of 0.500 and 0.542 give equal credit to abstention and identical labels on both branches.

In a separate probe study, a $4^\circ$, 3~Hz dither reduces abstention from 10\% to 1\% without physics-core inputs and from 5\% to 2\% with them (Table~\ref{tab:auxiliary} in Appendix~\ref{sec:runtime-tests}). An open question is how to choose a probe that resolves uncertainty while keeping a fragile parcel safe.

\emph{Calibrating the observation.} Gearbox friction attenuates the effort signal on the physical arm. Measuring a reference load at several poses could help separate gravity from transmission effects before the robot attempts to infer a new load.

\section{Conclusion}
\label{sec:conclusion}

This paper presented \textbf{PhysSelf}, a recursive self-model paradigm uniting universal physical knowledge priors, real-time computation, and generative learning for physical self-cognition in embodied intelligence. In contrast to purely neural or reinforcement-learning architectures and static priors, PhysSelf decouples variable bodies from invariant physical laws, compiling an executable self--world model and a queryable Self--World Atlas from a robot description and controller settings without target retraining or large data, while interfacing natively with foundation models.

Across our evaluations, PhysSelf addresses the three frontiers separating kinematic awareness from genuine physical self-cognition. First, compiling the low-level controller into the self-model exposes load dynamics hidden by stiff servos through motor effort, confirmed on physical SO-ARM101 hardware and unseen simulated robots. Second, pairing analytical regression on accurate mechanics with confidence-gated generative calibration under severe nonlinear mismatch (cutting error by 17.3\%) separates carried inertia from external forces with zero wrong-body writes. Third, accumulating evidence across motions while resetting temporary couplings at contact or release enables zero-shot adaptation across six frontier VLA and WAM models and diverse non-arm platforms, while sharing the same physical belief across planning and control turns compensation into capability-aware decision-making.

Looking ahead, integrating task-aware active probing with multi-pose transmission calibration will extend closed-loop recursive refinement further onto physical hardware. Overall, these results show that building physical self-cognition through PhysSelf enhances embodied foundation models in cross-embodiment adaptation and interactive execution, opening a promising path toward general, self-improving embodied intelligence.

\clearpage
\appendices
\setcounter{table}{0}
\setcounter{figure}{0}
\renewcommand{\thetable}{S\arabic{table}}
\renewcommand{\thefigure}{S\arabic{figure}}
\renewcommand{\theHtable}{supp.\arabic{table}}
\renewcommand{\theHfigure}{supp.\arabic{figure}}
\section{Implementation Criteria and Notation}
\label{sec:requirements}

We use five implementation criteria to compare how policies obtain and apply information about a body.
\begin{enumerate}
\item[R1] \emph{Compiled from the description file}: onboarding a new
robot requires only its URDF and platform configuration, with no
per-robot interface training.
\item[R2] \emph{Beyond static descriptions}: quantities carry SI units,
uncertainty, and provenance, alongside an explicit world side and
executable laws that make identifiability and capability computable.
\item[R3] \emph{Online body--world attribution}: the interface updates
continuously during deployment, tracks changes in both body and world,
and separates the two through dynamic ownership rather than conflating
them.
\item[R4] \emph{Controller-inclusive observability}: to preserve
dynamics observability under stiff low-level control, the interface
embeds the low-level controller and reads its effort channel.
\item[R5] \emph{Compute-efficient by construction}: written structure is
compiled, determined laws are derived, learning is reserved strictly for
what prior sources leave open, and execution batches naturally on GPUs.
\end{enumerate}
Table~\ref{tab:comparison} compares the representations of the body
available to a learned policy against these requirements.

\begin{table*}[t]
\centering
\caption{Representations of the body available to a learned policy.
\cmark: yes; \pmark: partly; \xmark: no.}
\label{tab:comparison}
\footnotesize
\setlength{\tabcolsep}{3pt}
\newcolumntype{C}[1]{>{\centering\arraybackslash}p{#1}}
\begin{tabular}{@{}p{3.1cm} C{1.3cm} C{1.6cm} C{1.4cm} C{1.4cm}
C{1.5cm} C{1.5cm} p{3.4cm}@{}}
\toprule
Representation & No per-robot training (R1) & Quantities with units,
uncertainty (R2) & World side, ownership (R2, R3) & Executable laws
(R2, R4) & Runtime update (R3) & Any base model & Compute (R5) \\
\midrule
URDF / MJCF file & n/a & point values & MJCF partly & by the engine &
\xmark & needs an encoding & none \\
Native interfaces~\cite{pi05,gr00t,xvla} & \xmark & \xmark & \xmark &
\xmark & current state only & own model only & demonstrations and
fine-tuning per robot \\
Cross-embodiment encodings~\cite{metamorph,bot,urma} & \cmark & \xmark
& \xmark & \xmark & \xmark & \cmark & joint training on many bodies \\
Adaptation latents~\cite{rma,xadapt,splitadapter} & \xmark & \xmark &
mixed & \xmark & \cmark & \cmark & large-scale training in simulation \\
Learned self-models~\cite{kwiatkowski2019,chen2022,hu2025} & \xmark &
geometry, kinematics & \xmark & \pmark & retraining & \pmark & data
collection and training \\
Explicit identification~\cite{asid,spiactive} & \pmark & one side & one
side & \cmark & \pmark & \xmark & optimization through simulation \\
\midrule
PhysSelf (ours) & \cmark & \cmark & \cmark & \cmark & \cmark & \cmark
& batched on GPU; small marginal cost per robot after one-time
pretraining \\
\bottomrule
\end{tabular}
\end{table*}

\begin{table}[t]
\centering
\caption{Main notation.}
\label{tab:notation}
\renewcommand{\arraystretch}{1.1}
\footnotesize
\begin{tabular}{@{}p{2.3cm} p{5.6cm}@{}}
\toprule
Symbol & Meaning \\
\midrule
$\pi_\psi$, $\psi$ & base model and its weights \\
$B_t$, $A_B$ & input and output sides of the embodiment interface \\
$\mathcal{S} = (\mathcal{T}, \mathcal{R})$ & self-model: tokens and
typed relations \\
$k_i, d_i, v_i, \rho_i, e_i$ & element type, dimension, value,
ownership, and provenance of token $i$ \\
$\chi$ & reference scales of the robot \\
$z$, $z_\kappa$ & transformed value; its noisy version at flow time
$\kappa$ \\
$f_\phi$, $u_\phi$ & shared encoder and its velocity field, with
weights $\phi$ \\
$\tau_{\rm bias}$, $Y_{p,t}$ & nominal bias torque, payload regressor \\
$h_i$, $\bar h$ & token embedding; pooled summary \\
$H$; $J, R, G$ & Hamiltonian; interconnection, dissipation, and input
matrices \\
$M(q)$, $p$ & joint-space inertia matrix; generalized momentum \\
$r$, $K_O$ & port-balance residual; observer gain \\
$\theta$, $\mathcal{D}_n$ & body- and world-side parameters; data window
$n$ \\
$\lambda$, $\eta_n$ & forgetting factor; surprise of window $n$ \\
\bottomrule
\end{tabular}
\end{table}

\section{Scaling, Parsing, and Compilation}
\label{sec:compiler-details}
\subsection{Nondimensional Values}
\label{sec:values}

In~\eqref{eq:nondim}, $M_0$ excludes the stationary base of a fixed-base arm, whose reported mass can be a placeholder. For example, a compact desktop arm
($M_0 = 0.49$~kg, $L_0 = 0.39$~m, $T_0 \approx 0.20$~s), an industrial
manipulator ($M_0 = 5.2$~kg, $L_0 = 0.86$~m, $T_0 \approx 0.30$~s), and
a micro-quadrotor ($M_0 = 0.027$~kg, $L_0 = 0.04$~m,
$T_0 \approx 0.064$~s) span roughly two orders of magnitude in mass yet
occupy the same normalized domain, allowing a single shared encoder to
serve all of them. Across public robot description
corpora~\cite{robotdescriptions}, this scaling markedly compresses
cross-robot spread in link masses while leaving intra-robot size ratios
(such as fingers versus a torso) to the logarithmic transform below.

The normalized value is then transformed according to its kind. Positive
scales, such as masses, lengths, stiffnesses, and friction coefficients,
use $\log\tilde\theta$. Signed quantities, such as offsets and external
forces, use $\asinh\tilde\theta$, which is linear near zero and
logarithmic far from it. Rotations use the 6-D
representation~\cite{zhou2019}, and the inertial parameters of each link
use the log-Cholesky parameters of its pseudo-inertia
matrix~\cite{rucker2022}, which keeps every represented link physically
consistent. Values read from a file are point values. Their spread is an
unknown field that the generative model completes while their
provenance stays ``design'', and zero or placeholder entries are flagged
as ``hypothesized'' and completed in the same way.

\subsection{Reading the Robot, the Laws, the World, and the Platform}
\label{sec:reading}

Each reading branch takes one kind of input, reads out what the input
states and what follows from it, and flags what is missing or
inconsistent. Later branches complete the flagged entries and record
their provenance.

\emph{Body reading} parses a standard kinematic-dynamic description
(URDF, with other formats converted and auxiliary kinematic annotations
preserving non-tree structures such as closed chains). It extracts
declared structural parameters together with actuator metadata, derives
basic structural properties (degrees of freedom, movable mass, reachable
workspace, and passive modal frequencies), and flags missing or
physically inconsistent entries such as placeholder inertias or
non-positive-definite pseudo-inertia matrices~\cite{wensing2018}. It
also fixes the reference scales of~\eqref{eq:nondim}.

\emph{Law reading} takes a library of laws from authoritative sources,
together with the consequences that deduction writes back. For each law
it records the variables with their dimensions and roles, the ownership
of its parameters, and the assumptions that bound its validity. Each law
then exists in two forms: a token form in prefix notation, which the
encoder reads~\cite{lample2020}, and an executable form, which the
rollout runs.

\emph{World} adds the part of the world that the robot acts on. It
selects templates by the platform class inferred from body reading: the
table and the manipulated objects for an arm, the ground for a legged
robot, and the air for an aerial robot. For an arm, the templates
include forces that act on a held object, such as a person or a cable
pulling on it, since such a pull is statically identical to a heavier
object (Section~\ref{sec:res-correct}). Template values, and objects
that a vision-language model proposes from images, enter as hypotheses
until data confirm or reject them (Appendix~\ref{sec:auxiliary}).

\emph{Perspective} incorporates what the robot knows about itself as a
closed-loop controlled system. Reading platform control and sensor
configurations (e.g., middleware control loops, flight-controller
stacks, or simulation interfaces), it instantiates the low-level joint
controller, end-effector controller~\cite{khatib1987}, and state
estimator as known-algorithm (KA) laws within the self-model. It also
declares the observation model of dynamic inference
(Section~\ref{sec:inference}), explicitly recording which effort
channels---joint torques, motor currents, or servo load registers---are
measurable. Because raw effort-to-torque gains are rarely documented in
catalog specifications, they enter as uncertain quantities pinned down
by a brief gravity-calibrated onboarding step
(Section~\ref{sec:real-effort}). When no controller specification is
available, an empirical closed-loop law stands in and is explicitly
recorded in the completeness report.

\subsection{Compiling Physical Laws for a New Body}
\label{sec:law-compile}

Laws are written for generic variables, while quantities belong to a
specific robot, and many quantities that the laws need are missing from
the file. The compiler resolves variable references by attention. Variable tokens query
quantity tokens, pairs whose dimension, quantity kind, or type disagree
are masked in~\eqref{eq:attention}, and learned scores over names,
roles, and geometry rank the remaining candidates. A law can be
instantiated many times: the joint-friction law
$\tau_f = \mu_c \operatorname{sgn}\dot q + b\,\dot q$ once per joint,
and a contact law once per pair of entities that may touch. When no
quantity matches, the compiler creates one with a prior from the library.
This is how the self-model acquires quantities that files rarely state,
such as the Coulomb friction $\mu_c$ of each joint, whose URDF entry
most files leave empty, and the friction and stiffness of contacts.
Ambiguous matches remain as weighted hypotheses for data to resolve, and
the compiler checks that each parameter's owner agrees with its entity. The result is the instantiated law graph.

\section{Joint Inference and Event Updates}
\label{sec:learning-details}
\subsection{Shared Encoder as a Generative Model}
\label{sec:encoder}

\emph{Field encoding.} Each field has a small encoder, and the initial
embedding of token $i$ is the sum of the field embeddings,
\begin{equation}
\begin{aligned}
h^0_i ={}& E_k(k_i) + E_d(d_i) + E_v(v_i) + E_\rho(\rho_i)\\
&+ E_\delta(\delta_i) + E_e(e_i) + E_c(c_i).
\end{aligned}
\end{equation}
$E_v$ applies Fourier features~\cite{tancik2020} to the $z$ of each
mixture component, which lets the network resolve small differences of
a scalar input, appends $\log\sigma$ and the weight, and sums the
components by weight after an MLP. $E_d$ is a linear map of the
dimension vector. For laws, $E_c$ receives the expression embedding from
law reading, and for entities, an MLP encodes the geometry.

\emph{Relation-aware attention.} The shared encoder $f_\phi$ is a
transformer whose attention logits are
\begin{equation}
a_{ij} = \frac{(W_q h_i)^\top (W_k h_j)}{\sqrt{D}} + b_{\mathrm{rel}(i,j)} +
b_{\mathrm{SPD}(i,j)} + \gamma_{ij},
\label{eq:attention}
\end{equation}
where $b_{\mathrm{rel}(i,j)}$ is a learned bias for the relation type
between tokens $i$ and $j$, $b_{\mathrm{SPD}(i,j)}$ a learned bias for
their shortest-path distance in the relation graph, as in
Graphormer~\cite{ying2021}, and $\gamma_{ij}$ a mask that equals
$-\infty$ for pairs excluded by hard constraints, such as a variable and
a quantity of different dimension during compilation. The encoder outputs
token embeddings $h_i$ and, by attention pooling within each element
type, a summary $\bar h = (\bar h_{\mathrm{ent}}, \bar h_{\mathrm{qty}},
\bar h_{\mathrm{law}}, \bar h_{\mathrm{evt}})$. This design handles token
sets of any size, is invariant to the numbering of links, and injects
structure as attention biases, as the dominant cross-embodiment
architectures do~\cite{bot,urma}. Its token-level and vector-level
outputs match the two ways of connecting to a base model
(Section~\ref{sec:interface}).

\emph{Generative head.} We implement~\eqref{eq:fm} on the token graph. Tokens to be generated receive $z_\kappa$ in their value field together
with an embedding of $\kappa$, and the network outputs velocities on
them. The discrete fields, ownership and event type, use masked discrete
flow matching~\cite{gat2024}: they start masked and are unmasked
progressively, with the network giving a categorical distribution at
each step. Continuous and discrete fields are generated together, as in
protein co-design~\cite{campbell2024}.

On a Gaussian path, velocity and score are related by the affine map in
the last line of~\eqref{eq:fm}, so one trained network supports two
readings. The velocity reading samples with a few ODE steps, which
reflow~\cite{liu2023} reduces further, and suits per-window computation
at runtime. The score reading combines posteriors from several pieces of
evidence by Bayes' rule and admits relations derived by deduction as
guidance terms (Section~\ref{sec:inference}). Simformer~\cite{simformer}
is the closest precedent: a transformer with score-based diffusion over
parameter and data tokens, trained with random masks and an attention
mask given by the dependency graph.

\subsection{Pretraining}
\label{sec:pretraining}

We pretrain the encoder once on a compiled instance library generated
in batches from public robot description
corpora~\cite{menagerie,robotdescriptions} and procedurally randomized
kinematic chains. We construct the targets of~\eqref{eq:loss} as follows.
$\mathcal{L}_{\mathrm{FM}}$ masks the values of a random subset of
quantity tokens and regresses $\| u_\phi(z_\kappa, \kappa \mid
\mathcal{T}_{\mathrm{obs}}) - (z - \epsilon) \|^2$. Its targets are
values of trusted provenance: design values in files, values from
authoritative libraries, and calibration results.
$\mathcal{L}_{\mathrm{DFM}}$ masks ownership fields according to
$\kappa$ and predicts the original class, with targets from the
structural rules and events of the library.
$\mathcal{L}_{\mathrm{rel}}$ masks relations, such as variable references, and
predicts them. The masked fields are drawn anew for each sample, so the
model learns to condition on any subset of known tokens. It is further
trained with simulated runtime windows in the condition
(Section~\ref{sec:inference}).

The term $\mathcal{L}_{\mathrm{law}}$ ties the generated values to the
laws. It substitutes the clean estimate
$\hat z = z_\kappa + (1-\kappa)\,u_\phi$ into the executable laws and
penalizes the law residuals and the discrepancy between short rollouts
with $\hat z$ and with the true values, normalized by dimension. Because
$\hat z$ is the conditional mean of $z$, it lies between modes when the
conditional distribution is multimodal. We therefore apply
$\mathcal{L}_{\mathrm{law}}$ only for $\kappa \ge \kappa_{\min}$, where
this distribution is close to a single mode, and weight it by $\kappa$.
Finally, robots used for testing are excluded from the library, and
values completed by the encoder are excluded from the targets, which
keeps the targets independent of the model's own outputs. Values
calibrated on hardware join the targets as they become available.

\subsection{Completing the Self-Model}
\label{sec:completion}

After the compilation and physics cores, the self-model still contains
open fields: the spread of design values, the placeholder entries
flagged by body reading, the quantities that the compiler created with
priors from the library, and the world-side quantities from templates.
The inference core fills them in one pass. All known tokens enter as the
condition, the open fields are generated jointly by~\eqref{eq:fm}, and
the relations derived by the physics core enter as guidance, so the
completed values respect the identifiable combinations and the power
balances. Each completed value carries the provenance ``inferred'', and
its mixture keeps several components while the sources cannot pin it
down. In the running example, the Coulomb friction of joint~3 receives a
broad completion, and the mass of the cup keeps the spread of its
template until the cup is lifted.

\subsection{Detecting and Applying Events}
\label{sec:event-details}
\emph{Event library.} Event types form a hierarchy. For instance,
``object leaves'' has the subtypes ``rigid release'' and ``cable break of
a hanging load''. We derive each reset map from the impulse balance at
the ports, which keeps every reset physically consistent. A
\emph{grasp} connects the object's port to the end effector and moves
its ownership toward self or coupled. If the object moves relative to
the closing gripper, as in catching, the impulse balance
$M(q)(\dot q^+ - \dot q^-) = J_c^\top\Lambda$ with zero relative velocity
after impact gives an inelastic jump. In a quasi-static grasp nothing
jumps, and the weight passes from the table to the gripper through the
contact law as the arm lifts. A \emph{release} disconnects the port. The
object leaves with its own momentum, so the remaining body keeps its
velocity and changes only its mass and inertia. A \emph{push or pull}
keeps the structure and adds an impulse at a world port. Simulating each
reset map in the rollout produces the training data for its type.

\emph{Detection.} We evaluate the likelihood in~\eqref{eq:surprise} by rolling out posterior samples in parallel and applying the observation model. The peak statistic responds to short impulses. Accumulation makes smaller persistent deviations visible.

We calibrate each threshold by split conformal
prediction~\cite{vovk2005} at level $\alpha/2$ on the per-run maximum of
its statistic over event-free runs, as in FAIL-Detect~\cite{faildetect}.
The union of the two alarms then bounds the false-alarm probability of a
run of the same length by $\alpha$. The
calibration runs are event-free rollouts of the same robot, and since
the bound holds for runs exchangeable with them, event-free hardware
runs join the calibration set as they accumulate.

\emph{Identification.} The event type is a discrete field generated
jointly with parameters and ownership (Appendix~\ref{sec:encoder}), so
each type comes as a consistent hypothesis, such as ``release: the cup
returns to the world and the end body is about 0.3~kg lighter'' or
``push: ownership unchanged, an impulse at a world port''. The residual
guides the sampling, because the two hypotheses leave different
signatures. An unmodeled release appears as a step equal to the weight
of the held object, directed against gravity and coinciding with the
gripper opening, whereas a push appears as a wrench of arbitrary
direction and duration. When no library type restores consistency, the
branch writes an unknown-event token that records which posteriors move
and which world ports carry unexplained power. Types that the generative
model cannot separate on simulated data are merged into their parent
type.

\emph{After an event.} Deduction re-derives the parts named by the reset
map, such as the new gravity torque, and the results become new priors,
while the other quantities keep their posteriors. After the cup is
released, for instance, the joint friction of the arm keeps its
posterior. Event detectors such as THICK~\cite{gumbsch2024} and
FAIL-Detect~\cite{faildetect} and learned hybrid
models~\cite{poli2021,dhal} capture when the mode changes, and the
structural reset map additionally records where the structure of the
body and the world changed.

\section{Evaluation Protocols}
\label{sec:protocols}
\begin{table*}[t]
\centering
\caption{Evaluation scope. Shared conditions are repeated across methods. The rows describe separate protocols and their denominators.}
\label{tab:scope}
\small
\begin{tabular*}{\textwidth}{@{\extracolsep{\fill}}lll@{}}
\toprule
Question & Experimental unit & Scope \\
\midrule
Can laws transfer to a new body? & Description and query & 108 descriptions, 9,171 training and 4,865 held-out queries\\
Can the models predict effort? & Compiled arm & 10 arm models, 68 joint degrees of freedom, 40,960 response maps\\
What does effort reveal? & Feedback comparison & 6 frozen policies with and without access to effort\\
Which changes belong to the body? & Matched pair & 3 arms $\times$ 2 paths $\times$ 5 seeds per method, 10 methods\\
When does revision help? & Tracking episode & 2,304 runs across mismatch levels, methods, and held-out arms\\
How does the policy choose? & Task attempt & 3 tasks $\times$ 30 seeds $\times$ 4 interfaces, plus 1,080 transfer runs\\
How well does it execute? & Arm rollout & 768 runs across six policies and a separate 1,800-run path study\\
Can it jump and recover? & Biped rollout & 768 runs across eight interfaces and 21 scenario--seed combinations\\
What transfers beyond arms? & Episode or trajectory & 450 quadruped episodes, 600 flights, 90 hand episodes\\
\bottomrule
\end{tabular*}
\end{table*}

\subsection{Unified Experimental Setup}
\label{sec:setup}

\emph{Strict held-out embodiment split.} All learned observers and
PhysSelf's inference core are trained strictly on seven training
articulated arms (SO-ARM101, Kinova Gen3, KUKA LBR iiwa~14,
OpenMANIPULATOR-X, WidowX~250s, Niryo Ned2, and Dobot CR5). Three
distinct articulated arms are strictly held out from all training data
and model parameters: FR3 (7-DOF Franka Research~3), FR3-Duo (heavier
dual-arm-class variant), and UR5e (6-DOF Universal Robots UR5e). For
separate scaling curves, a 23-arm SO-ARM101-like family spans
0.5--2.2$\times$ length and 0.13--10.6$\times$ mass (85$\times$ mass
ratio), with 16 training arms and 7 held-out arms including extreme
small ($M_0 = 61$~g) and large ($M_0 = 5.2$~kg, $L_0 = 0.86$~m)
embodiments.

\emph{Unified closed-loop protocol and perturbations.} The simulated arm studies use MuJoCo~\cite{mujoco}. In the six-policy study, the models receive rendered RGB observations and produce action chunks asynchronously. The controlled perturbation benchmark uses 100~Hz control, 30~Hz telemetry, and a 10~Hz base policy. We use a 5~ms cycle as a reference for the separate timing analysis. Each standard perturbation episode introduces one of
three dynamics perturbations mid-episode: \emph{payload} (unknown
grasped mass attached and later released), \emph{pull} (transient
external force applied to the end effector), and \emph{mixed}
(simultaneous unknown payload and transient external pull). To isolate
identifiability, we further evaluate a \emph{static-identicality
counterfactual} suite in which paired payload and external-pull
branches produce bit-identical joint angles and torques during an
initial static phase before motion onset.

\emph{Six frozen open-weight base models.} We select six current,
structurally distinct open-weight policies under 10B parameters
spanning flow-matching VLAs, diffusion VLAs, and video-driven WAMs
across both end-effector (EEF) and joint-space action pathways
(Table~\ref{tab:basemodels}). All foundation-model rollouts execute from official released weights
with \emph{frozen parameters} on a single workstation GPU.

\begin{table*}[t]
\centering
\caption{Six frozen open-weight base models evaluated under the unified PhysSelf closed-loop protocol.}
\label{tab:basemodels}
\renewcommand{\arraystretch}{1.12}
\footnotesize
\setlength{\tabcolsep}{3.5pt}
\begin{tabular}{@{}l p{3.6cm} c c p{4.3cm} p{2.9cm}@{}}
\toprule
Base model & Architecture / Paradigm & Size & Pathway (Hz) & Native embodiment interface & Release source \\
\midrule
X-VLA~\cite{xvla} & Flow-matching VLA (standard transformer) & 0.9B & EEF (10~Hz) & Per-source learned soft prompt + state tokens & LeRobot \\
RDT-1B~\cite{rdt1b} & Diffusion-transformer VLA & 1.2B & Joint (10~Hz) & Unified joint-space state/action projection & Hugging Face \\
$\pi_{0.5}$~\cite{pi05} & VLM backbone + flow-matching action expert & 3.3B & EEF (10~Hz) & Discretized 256-bin text state tokens; per-robot norm. & OpenPI DROID \\
GR00T N1.6~\cite{gr00t,gr00tn16} & VLM + diffusion-transformer action head & 3.29B & EEF (10~Hz) & Embodiment-indexed state/action heads + tag & NVIDIA GEAR \\
Cosmos Policy~\cite{cosmospolicy} & WAM post-trained on Cosmos-Predict2 video & 2.0B & EEF (5~Hz) & State, actions, and values in latent video frames & NVIDIA LIBERO \\
OpenWAM~\cite{openwam} & Dual-expert WAM (video + action MoT) & 7.67B & EEF (5~Hz) & State trajectory entering forward video--action MoT & OpenWAM-LIBERO \\
\bottomrule
\end{tabular}
\end{table*}

\emph{Control baselines.} Within each comparison, methods share
the simulator, telemetry delay, held-out arms, perturbation seeds, and torque limits.
\begin{itemize}
\item \emph{Native}: Frozen base model with its default interface and
no online dynamics compensation.
\item \emph{Static URDF}: A fixed robot description supplies the kinematics, joint limits, nominal mass matrix, and gravity feedforward. In the controlled perturbation suite, Native uses this same nominal controller. We retain both labels for alignment with the policy experiments and count their identical trajectories once when comparing distinct controllers.
\item \emph{Native+Effort}: Low-level joint effort appended to the
native interface for direct residual compensation.
\item \emph{Adaptive Momentum}~\cite{haddadin2017}: Classical
generalized-momentum disturbance observer.
\item \emph{Switching-UKF}: Multi-model unscented Kalman filter
switching between body-mass and external-force hypotheses.
\item \emph{Causal-TCN}~\cite{feelingload}: Pure-proprioception causal
temporal convolutional force/load estimator.
\item \emph{RMA}~\cite{rma}: Single-latent history adaptation module.
\item \emph{SplitAdapter}~\cite{splitadapter}: Dual-branch load and
dynamics context encoders with gradient-reversal (GRL) cross-adversarial
regularization and hierarchical FiLM modulation.
\item \emph{MIE}~\cite{mie2026}: Force-history Transformer classifier
trained with modality dropout (occluded-vision deployment) gating
selective system identification and variable-impedance switching.
\item \emph{Multi-Layer LoRA}: Four-layer temporal Transformer
backbone (1.84M parameters, 16-step telemetry window) pretrained on the
seven source arms and frozen, with rank-16 LoRA adapters
($\alpha=32$, 235K trainable parameters across all 27 linear
projections) fine-tuned for 2,500 AdamW steps with cosine decay,
validation early stopping, and one round of on-policy DAgger on 0, 10,
and 50 FR3 target demonstrations.
\end{itemize}
All learned baselines are trained solely on the seven non-held-out
arms using identical training data budgets; PhysSelf is evaluated in both
its analytical (PhysSelf-Physics) and full learned-inference
(PhysSelf-Learned) variants.

\emph{Metrics.} Closed-loop performance is measured by end-effector
\emph{tracking RMSE} (mm, lower is better), \emph{post-removal peak
overshoot} (mm, lower is better), \emph{wrong-body write fraction}
(fraction of external-pull steps misattributed into persistent body
mass; 0.000 is optimal), and \emph{clear time} (delay after disturbance removal until the estimated signal falls below 30\% of its peak). Table~\ref{tab:metrics} maps each
question to its exact metrics.

\begin{table}[t]
\centering
\caption{Evaluation questions, metrics, and tested requirements.}
\label{tab:metrics}
\renewcommand{\arraystretch}{1.1}
\footnotesize
\setlength{\tabcolsep}{3pt}
\begin{tabular}{@{}l p{6.0cm} c@{}}
\toprule
Q & Metrics & Req. \\
\midrule
Q1 & Physical-unit parameter error, 95\% interval coverage, event detection delay, and conformal false-alarm rate, attribution accuracy, variable resolution F1 & R2, R3 \\
Q2 & Tracking RMSE and overshoot gain from effort reading (Native vs.\ Native+Effort vs.\ Adaptive Momentum vs.\ PhysSelf) & R4 \\
Q3 & Tracking RMSE, post-removal overshoot and decay time, false mass updates, and discrimination of matched loads and pulls & R3 \\
Q4 & Eq.~\eqref{eq:loss} loss ablation \& capacity scaling vs.\ MLP/Nonlinear-LS; progressive plant-mismatch calibration \& unified Gated PhysSelf; SO-ARM101 calibration & R1, R2 \\
Q5 & Arm tracking across 6 frozen policies and wheeled-biped V9-C jump success (8 interfaces each), bilateral VLM semantic task success \& Regime~(ii) FiLM/Prefix transfer; LoRA \& scaling & R1, R5 \\
Q6 & Pretraining GPU-hours, per-robot compilation time, per-step PhysSelf latency (ms), base-model forward latency (ms), VRAM (GB) & R5 \\
Q7 & Closed-loop tracking, success/fall rate, wrong-body writes, and contact-switch gating on floating-base Go2, Crazyflie~2, and 16-DOF Allegro & R1, R3 \\
\bottomrule
\end{tabular}
\end{table}

\subsection{Implementation Details}
\label{sec:impl}

PhysSelf's shared inference encoder is an 8-layer, 256-width, 8-head
transformer (6.4M parameters) trained once with AdamW (learning rate
$3\times10^{-4}$, batch size 1024, cosine schedule) over 0.8~GPU-hours.
The full four-term objective in~\eqref{eq:loss} employs
$(\beta_D, \beta_{\mathrm{law}}, \beta_{\mathrm{rel}}) = (0.5, 0.2, 0.2)$
with $\kappa_{\min}=0.5$ to enforce torque-law consistency and typed
relation structure alongside flow matching; Section~\ref{sec:res-mismatch}
systematically ablates each auxiliary term against the flow-only
$(0.5, 0, 0)$ variant. Rigid-body kinematics and dynamics are compiled
via Pinocchio~\cite{pinocchio}, and runtime posteriors execute 16 Euler
steps with 64 samples followed by split conformal
recalibration~\cite{vovk2005}. All six frozen base models in
Table~\ref{tab:res-onboard} are evaluated with closed-loop rendered RGB
observations through PhysSelf's zero-shot runtime pathway (Regime~(i),
Section~\ref{sec:interface}), while Section~\ref{sec:res-bilateral}
evaluates full bilateral input--output conditioning $(B_t, A_B)$ both
zero-shot on a frozen multimodal VLM and under Regime~(ii) learned FiLM
and token-prefix adapters. Table~\ref{tab:hyper} summarizes the main
hyperparameters.

\begin{table}[t]
\centering
\caption{Main hyperparameters of PhysSelf.}
\label{tab:hyper}
\renewcommand{\arraystretch}{1.1}
\footnotesize
\setlength{\tabcolsep}{3pt}
\begin{tabular}{@{}l l c@{}}
\toprule
Part & Hyperparameter & Value \\
\midrule
Encoder & layers / width / heads & 8 / 256 / 8 \\
Instance library & compiled training arms / windows & 24 / 1.25M \\
Pretraining & steps / GPU-hours & 77k / 0.8 \\
Sampling & ODE steps / samples $S$ & 16 / 64 \\
Composition & window / $\lambda$ / windows kept & 2~s / 0.8 / $\le 6$ \\
Loss & $\beta_D$ / $\beta_{\mathrm{law}}$ / $\beta_{\mathrm{rel}}$ ($\kappa_{\min}$) & 0.5 / 0.2 / 0.2 (0.5)$^\dagger$ \\
Events & CUSUM drift / conformal level $\alpha$ & 2 / 0.05 \\
Ownership & dither amplitude / frequency & 0--4$^\circ$ / 3~Hz \\
Residual & observer gain $K_O$ & 6~s$^{-1}$ \\
\bottomrule
\multicolumn{3}{@{}l}{\scriptsize $^\dagger$Full objective weights $(0.5,0.2,0.2)$; flow-only $(0.5,0,0)$ ablated in Sec.~\ref{sec:res-mismatch}.}
\end{tabular}
\end{table}

\section{Prediction and Effort Measurements}
\label{sec:measurements}
\subsection{Parameter and Event Estimates}
\begin{figure}[t]
\centering
\includegraphics[width=\columnwidth]{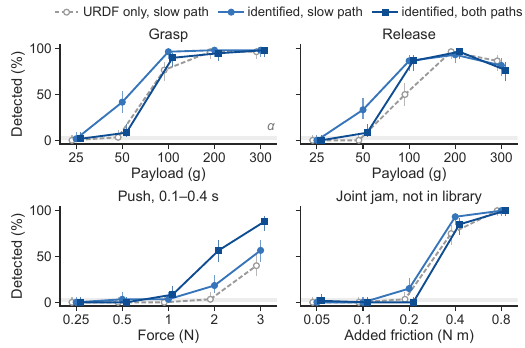}
\caption{Event detection on the simulated SO-ARM101 against change
magnitude (60 episodes per size, $\alpha = 0.05$ band, 95\% Wilson
intervals). Identification raises 50~g grasp detection from 3\% to
42\%, and adding the fast peak path raises 3~N push detection from
57\% to 88\%.}
\label{fig:res-events}
\end{figure}

The description determines how a proposed load would affect each joint. Interaction reveals which load the arm is actually carrying. On the simulated SO-ARM101, 2~s of runtime observations reduce mass error from 97 to 3.4~g and force error from 0.72 to 0.05~N relative to the prior. Across the test set
(4000 test windows, 2000 episodes), PhysSelf also estimates rotor inertia and joint friction within
$0.71\times10^{-3}$~kg$\cdot$m$^2$ and $2.5\times10^{-3}$~N$\cdot$m
(Table~\ref{tab:res-correct}, Fig.~\ref{fig:res-events}). Split
conformal recalibration restores 95\% credible-interval coverage from
0.62--0.83 to 0.94--0.96.

\begin{table}[t]
\centering
\caption{Correctness of the self-model on the simulated SO-ARM101
testbed (4000 test windows, 2000 episodes).}
\label{tab:res-correct}
\footnotesize
\setlength{\tabcolsep}{3pt}
\begin{tabular}{@{}p{4.3cm} p{3.9cm}@{}}
\toprule
Metric & Value \\
\midrule
Parameter error (prior only) & mass 3.4~g (97~g); force 0.05~N (0.72~N);
rotor inertia 0.71 (7.0); friction 2.5 (10.0), $\times10^{-3}$ SI \\
95\% interval coverage & 0.62--0.83 raw; 0.94--0.96 recalibrated \\
Event detection delay & 0.2--0.6~s (grasp, release $\ge$100~g) \\
False alarms vs.\ conformal level & 0.040 at $\alpha = 0.05$ \\
Event-type accuracy & 77\% (residual rules: 63\%) \\
World changes attributed to body & 0.14\% \\
Body changes attributed to world & 0.0\% \\
``Cannot tell'' on ambiguous pulls & 12\% \\
URDF parsing success (corpus) & 100\% (108 of 108) \\
\bottomrule
\end{tabular}
\end{table}

\emph{Events, attribution, and URDF corpus parsing.} Conformal false
alarms remain strictly below $\alpha$ across $\alpha \in \{0.01, 0.05,
0.10\}$ (0.010, 0.040, 0.068 per run). Grasps and releases $\ge$100~g
are detected in 82--98\% of episodes, 3~N pushes reach 88\% with the
fast peak path, and out-of-library 0.4~N$\cdot$m joint jams are
detected in 93\% of episodes (63--71\% properly labeled as unknown
events). Wrong attributions stay below 0.2\% when external forces act
off the grasp point.

\emph{Compiling unseen descriptions.} We parse 108 URDFs~\cite{robotdescriptions}. Of these, 106 provide single-DoF joints for variable resolution. Selecting up to 20 per description gives 1,393 joint--link pairs. The motion, friction, actuator, gravity, and contact laws require ten variable references per pair and one force reference per robot, giving 14,036 requests under this protocol. The 71 training descriptions account for 9,171 requests. We evaluate 4,865 on the other 35 with both standard and unfamiliar names, including same-dimension distractors and injected ownership conflicts (Table~\ref{tab:res-resolution}).
Name-heuristic regex collapses from 96.57\% to 29.58\% F1 under messy
unseen vendor aliases (90.6\% SI dimension violations); dimension-only
matching stalls at 76.4\%--76.7\% F1 (43.8\% missing-prior accuracy)
because distinct physical quantities share identical SI exponents; and
unmasked learned attention drops to 81.65\% F1 (74.9\% missing-prior
accuracy) on unseen aliases. By contrast, PhysSelf's dimension- and
kind-masked attention sustains \textbf{99.88\%} F1 on held-out real
URDFs and \textbf{99.82\%} F1 under messy unseen naming, with
\textbf{0.0\%} dimension violations, 99.0\%--99.3\% missing-prior
instantiation accuracy, and \textbf{100.0\%} ownership-conflict recall.

\begin{table}[t]
\centering
\caption{Physical variable resolution across 35 strictly held-out real URDFs from the 108-robot corpus (4,865 queries, standard vs.\ messy unseen vendor aliases). Best per column in \textbf{bold}.}
\label{tab:res-resolution}
\renewcommand{\arraystretch}{1.08}
\scriptsize
\setlength{\tabcolsep}{1.6pt}
\begin{tabular}{@{}l ccccc@{}}
\toprule
Method & Real F1 & Messy F1 & Dim.\ Viol. & Miss.\ Prior & Own.\ Flag \\
 & (\%) $\uparrow$ & (\%) $\uparrow$ & (Std/Msy) $\downarrow$ & (Std/Msy) $\uparrow$ & Rec.\ (\%) $\uparrow$ \\
\midrule
Name-Heuristic Regex & 96.57 & 29.58 & 1.45 / 90.6 & \textbf{100.0 / 100.0} & 0.0 \\
Dimension-Only ($d_i$) & 76.36 & 76.73 & \textbf{0.0 / 0.0} & 43.8 / 43.8 & 0.0 \\
Unmasked Attention & 99.00 & 81.65 & \textbf{0.0 / 0.0} & 96.5 / 74.9 & \textbf{100.0} \\
\textbf{PhysSelf Masked (Eq.~\ref{eq:attention})} & \textbf{99.88} & \textbf{99.82} & \textbf{0.0 / 0.0} & 99.3 / 99.0 & \textbf{100.0} \\
\bottomrule
\end{tabular}
\end{table}

\subsection{Hardware Calibration}
\label{sec:hardware-calibration}
\emph{URDF-compiled static identification.} Calibrated solely against
the arm's own weight via the URDF-compiled gravity torque regressor,
the load-to-torque gain equals 0.93, 1.11, and 0.39 times the catalog
nominal value at the shoulder, elbow, and wrist, respectively. Passing
the frame-by-frame load differential between loaded and unloaded runs
through PhysSelf's static payload regressor (Section~\ref{sec:deduction})
recovers 3.2~g (95\% bootstrap CI $[0.9, 5.6]$~g) for the 6~g block and
19.8~g (95\% CI $[15.0, 25.5]$~g) for the 47~g wrench. Both intervals exclude zero. The estimates recover about 42--53\% of the applied mass, consistent with static gearbox friction supporting part of the load. These measurements identify the gain that a multi-pose calibration must capture.

\emph{What the measured motion can reveal.} Because hobby desktop servos saturate under 300~g dynamic grasps and exhibit dry-friction hysteresis, hardware validation uses sub-newton loads along slow reference trajectories to isolate effort observability. The 47~g wrench leaves a clear signal at the shoulder. Separating its inertia from the effect of a matched pull requires a different signal, the acceleration-dependent torque in Section~\ref{sec:matched}. On these slow trajectories that term is about $10^{-4}$~N$\cdot$m, well below the 0.05~N$\cdot$m noise floor.

The predictive check flags the uncalibrated windows and defers a change to the body model. After retraining with randomized load gains (0.35--1.25), encoder offsets ($\pm1^\circ$), and elevated gearbox friction, the encoder accepts the hardware windows without gripper channels and defers attribution in 53--72\% of them. These hardware results directly verify both halves of the mechanism: holding a pose under stiff position control shifts load evidence into motor effort, while predictive gating prevents uncalibrated gearbox friction or weak acceleration from corrupting persistent body estimates.

\subsection{Effort Feedback Across Policies}
\label{sec:effort-tests}
\begin{figure*}[t]
\centering
\includegraphics[width=\textwidth]{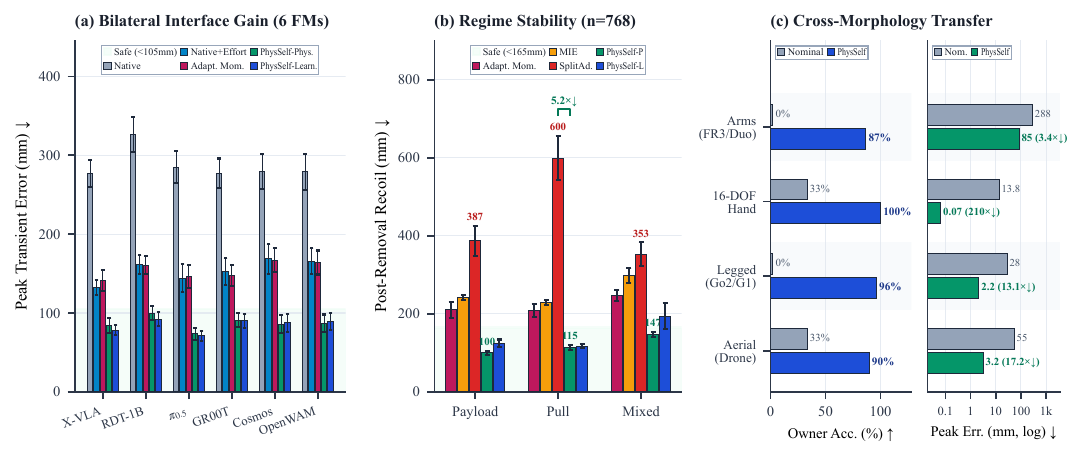}
\caption{Bilateral interface disentanglement and zero-shot cross-morphology
compilation. (a)~Peak transient error across six frozen models: reading
effort cuts peaks $\approx 49\%$, and PhysSelf cuts them a further 44\% to
71--100~mm. (b)~Post-removal recoil across perturbation regimes ($n=768$):
SplitAdapter collapses under external pulls (600~mm, 15\% ownership)
versus PhysSelf's 99--147~mm containment (94\% pull ownership).
(c)~Zero-shot cross-category transfer across arms, 16-DOF Allegro hand,
Go2/G1 legged robots, and Crazyflie~2 quadrotor: ownership accuracy rises
from 0--33\% to 87--100\% with 3.4$\times$--210$\times$ peak reduction.}
\label{fig:res-bilateral-transfer}
\end{figure*}

How much does the interpretation of that signal matter? Direct effort feedback and momentum observers yield 71.17--122.93~mm tracking RMSE and 149.63--295.41~mm post-removal overshoot. PhysSelf-Learned models carried mass and external force separately, reaching \textbf{35.93--55.05~mm} RMSE and 99.99--167.69~mm overshoot. Fig.~\ref{fig:res-bilateral-transfer} further
dissects this bilateral interface gain across all six base models,
perturbation regimes, and cross-morphology compilation: across all six
base models, reading effort lowers peak transient error from 276--327~mm to
133--169~mm and PhysSelf's structured self-model lowers it further to
71--100~mm (Fig.~\ref{fig:res-bilateral-transfer}a); across 768
episodes split by regime (Fig.~\ref{fig:res-bilateral-transfer}b),
SplitAdapter produces larger errors under transient external pulls
(600~mm recoil, 15\% ownership accuracy, 28.5~N$\cdot$m misapplied
torque) while PhysSelf holds 99--147~mm recoil across all regimes (94\%
pull ownership); and the same compiled self-model transfers zero-shot
across four morphology classes, raising
ownership accuracy from 0--33\% to 87--100\% on held-out arms
(3.4$\times$ peak reduction), the 16-DOF Allegro hand (210$\times$),
Go2/G1 legged robots (13.1$\times$), and the Crazyflie~2 quadrotor
(17.2$\times$) (Fig.~\ref{fig:res-bilateral-transfer}c).

\begin{table}[t]
\centering
\caption{Effort-channel ablation across representative arm groups for the six frozen foundation models (mean tracking RMSE / post-removal peak in mm, $\downarrow$).}
\label{tab:res-effort}
\renewcommand{\arraystretch}{1.1}
\scriptsize
\setlength{\tabcolsep}{1pt}
\begin{tabular}{@{}l cccc@{}}
\toprule
Base model (arms) & Native & +Effort & Adapt.~Mom. & PhysSelf-Learn. \\
\midrule
X-VLA (Duo, UR5e) & 221.95 / 263.9 & 86.35 / 229.7 & 90.16 / 198.5 & \textbf{48.54 / 156.9} \\
RDT-1B (FR3, Duo) & 293.00 / 354.2 & 122.93 / 241.1 & 121.29 / 248.2 & \textbf{55.05 / 130.9} \\
$\pi_{0.5}$ (FR3) & 222.51 / 267.9 & 85.72 / 212.1 & 84.14 / 193.5 & \textbf{38.92 / 100.0} \\
GR00T N1.6 (FR3, Duo) & 228.73 / 271.9 & 99.89 / 295.4 & 96.82 / 271.8 & \textbf{48.33 / 167.7} \\
Cosmos (FR3, Duo) & 227.21 / 268.1 & 101.28 / 221.5 & 99.23 / 251.3 & \textbf{45.56 / 117.8} \\
OpenWAM (FR3, Duo) & 227.03 / 267.5 & 100.35 / 217.1 & 98.71 / 216.4 & \textbf{47.01 / 158.2} \\
\bottomrule
\end{tabular}
\end{table}

\section{Perturbations and Contact Transitions}
\label{sec:perturbations}
\subsection{Matched and Unmatched Perturbations}
\begin{figure*}[t]
\centering
\includegraphics[width=\textwidth]{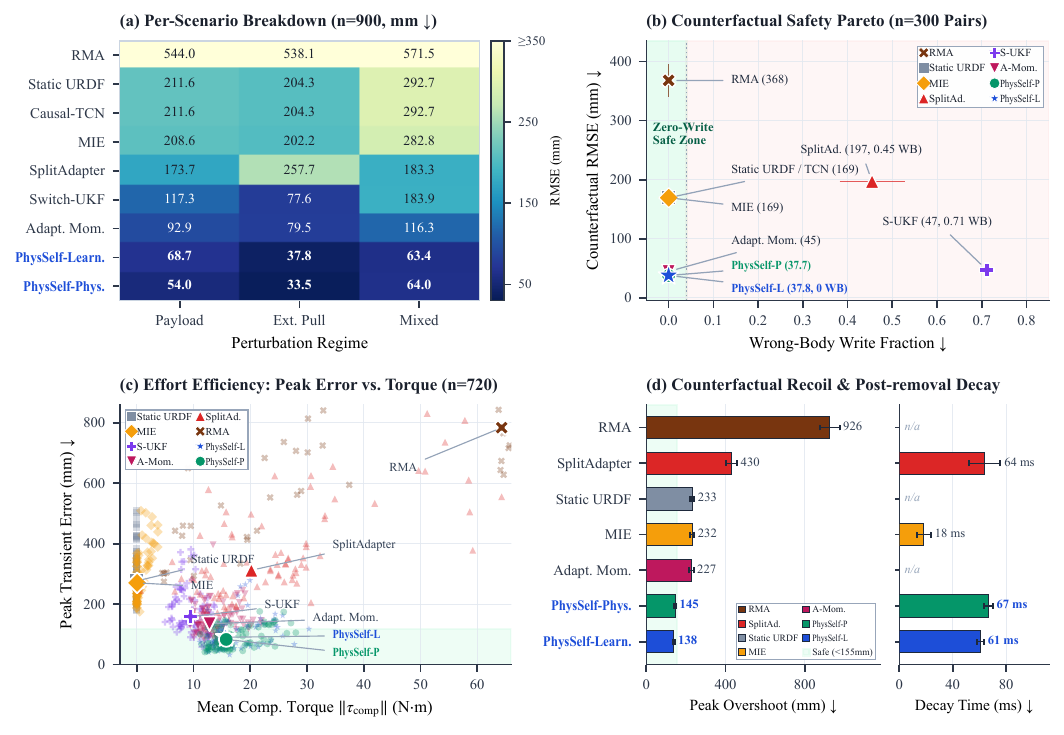}
\caption{Mechanistic ablation on the ten-controller perturbation
benchmark (FR3, FR3-Duo, UR5e). (a)~Per-scenario RMSE heatmap ($n=900$)
across payload, external-pull, and mixed perturbation regimes.
(b)~Matched load and pull ($n=30$ pairs per controller):
PhysSelf combines low tracking error with a low false-write fraction (37.7--37.8~mm with
0.000 wrong-body writes), whereas Switching-UKF (0.69--0.74) and
SplitAdapter (0.08--0.99) commit frequent wrong-body updates.
(c)~Control-effort efficiency ($n=720$ perturbed episodes): peak
transient error versus mean compensation torque
$\|\tau_{\mathrm{comp}}\|$, showing PhysSelf achieves the lowest transient
peaks at targeted compensation while SplitAdapter and RMA expend larger
torque for much higher error. (d)~Counterfactual post-removal recoil overshoot (left) and post-removal decay time (right; 67~ms for PhysSelf-Physics, 61~ms for PhysSelf-Learned; ``n/a'' where a method does not expose a decay signal).}
\label{fig:res-severity}
\end{figure*}

A controller can follow a trajectory under a pull yet predict too much gravity compensation once the pull ends. We therefore examine the same perturbation at three points: tracking during loading, the mass estimate while the pull is present, and recoil after removal. Fig.~\ref{fig:res-severity}(a,b) separates ordinary perturbations from load--pull pairs matched at rest. Both PhysSelf variants preserve the mass estimate on the pull branch. Panels (c,d) relate this behavior to compensation effort and recovery.

\begin{figure*}[t]
\centering
\includegraphics[width=\textwidth]{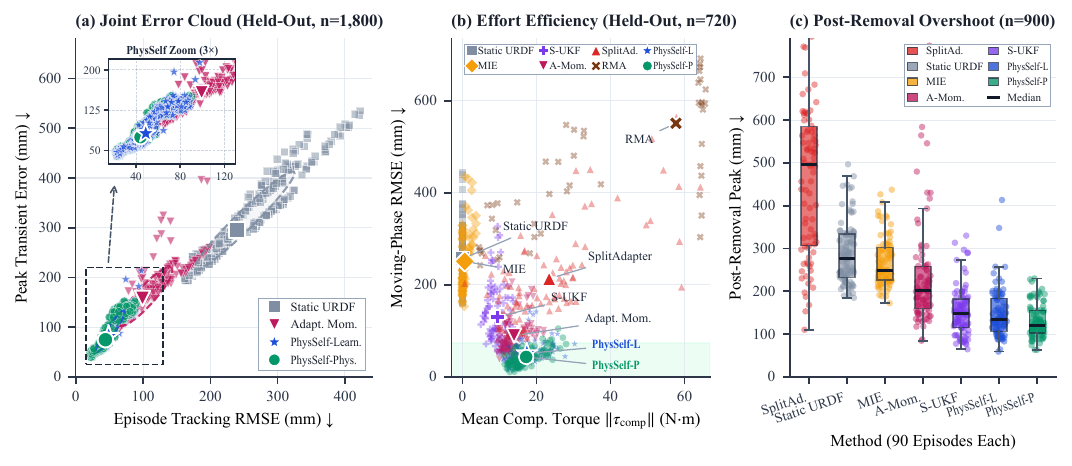}
\caption{Episode-level safety, control-effort efficiency, and variance
distributions beyond mean RMSE. (a)~Dense 1,800-episode joint scatter
of tracking RMSE versus peak transient error on held-out FR3 and
FR3-Duo (with 3$\times$ inset zoom): PhysSelf forms a tight low-mean,
low-peak cluster. (b)~Control-effort efficiency across 720 held-out
episodes: mean compensation torque norm $\|\tau_{\mathrm{comp}}\|$
versus dynamic moving-phase RMSE, showing PhysSelf achieves the lowest
error (43--51~mm) at targeted effort (17.2--17.4~N$\cdot$m) while
SplitAdapter (23.5~N$\cdot$m) and RMA (57.7~N$\cdot$m) expend more
torque for 4$\times$--12$\times$ worse error. (c)~Post-removal
overshoot strip-and-box distributions across 900 held-out episodes.}
\label{fig:res-distributions}
\end{figure*}

Averages can conceal brief excursions. Fig.~\ref{fig:res-distributions} pairs each episode's mean error with its peak and shows the distribution of recoil after removal. PhysSelf achieves 43--51~mm moving-phase RMSE at 17.2--17.4~N$\cdot$m mean compensation effort. This comparison tests whether lower tracking error requires larger corrective torques.

\subsection{Changing Support, Flight, and Surface Contact}
While Section~\ref{sec:res-effort} (Fig.~\ref{fig:res-bilateral-transfer}c)
assesses zero-shot cross-category attribution under simplified standing
and non-contact positioning, we take those same non-arm morphologies
into full dynamic contact transitions and external disturbances:
torque-controlled floating-base locomotion with sequential foot support
transfers (\emph{Unitree Go2}, 450 episodes), underactuated aerial
flight with unmeasured wind gusts (\emph{Crazyflie~2}, 600
trajectories), and multi-finger compliant surface contact
(\emph{16-DOF Allegro Hand}, 90 episodes), as summarized in
Fig.~\ref{fig:res-floating} and Table~\ref{tab:res-floating}.

\begin{table}[t]
\centering
\caption{Closed-loop cross-morphology verification beyond serial arms (Unitree Go2, Crazyflie~2, 16-DOF Allegro Hand). $\downarrow$ error, $\uparrow$ success; WR: wrong-body writes.}
\label{tab:res-floating}
\renewcommand{\arraystretch}{1.1}
\scriptsize
\setlength{\tabcolsep}{1.8pt}
\begin{tabular}{@{}l cccc@{}}
\toprule
Platform & Metric & Nom. & Untyp. & PhysSelf (Ora.) \\
\midrule
Go2 Payl. & Height (mm) & 10.45 & 6.13 & \textbf{6.07} (5.91) \\
Go2 Pull & Height (mm) & 10.35 & 6.19 & \textbf{6.19} (6.20) \\
Go2 Switch & 280~ms writes & --- & 41.6\% & \textbf{1.0\%} (0 WR) \\
\midrule
CF2 Payl. & 3D mm / Succ. & 64.7 / 77\% & 13.5 / 100\% & \textbf{5.65} / 100\% \\
CF2 +Gust & 3D mm / Mass MAE & 64.8 / --- & 13.5 / --- & \textbf{6.25} (28~mg) \\
CF2 Pull+G & 3D mm / Own. & 62.8 / --- & 5.58 / --- & \textbf{5.58} (100\%) \\
\midrule
Allegro & Succ. / RMSE (mm) & 3/30 / 5.15 & 30/30 / \textbf{1.65} & \textbf{30/30} / 1.77 \\
Allegro & Dwell / Peak (mm) & 7.17 / 6.67 & \textbf{2.37 / 0.87} & 2.50 / 0.97 \\
\bottomrule
\end{tabular}
\end{table}

On \emph{Unitree Go2} ($n=450$ episodes, four support lifts
$\mathrm{FL}\to\mathrm{RR}\to\mathrm{FR}\to\mathrm{RL}$ per trial),
attributed PhysSelf completes all 30/30 trials with zero falls, lowers
base-height RMSE by $4.38$~mm under $+1.55$--$2.45$~kg payloads
(10.45 to 6.07~mm, 95\% CI $[-4.78, -4.00]$~mm) and $4.16$~mm under
world pulls (10.35 to 6.19~mm, $[-4.56, -3.78]$~mm), nearly halves peak
pitch/roll tilt ($6.69^\circ/6.48^\circ \to 3.44^\circ/3.04^\circ$),
and flushes transient momentum residuals upon measured foot contact
changes, dropping typed parameter writes inside the 280~ms post-switch
window from 41.60\% (ungated) to 1.00\% (payload) and from 39.89\% to
0.94\% (pull) with zero wrong-body writes. On the underactuated
\emph{Bitcraze Crazyflie~2} quadrotor (27.0~g mass, first-order rotor
lags, unmeasured gusts up to 0.65~m/s; $n=600$ flights), nominal
control fails 23.3\% of loaded flights (64.74~mm RMSE) and untyped
fixed-vector force offsets still incur 13.49--13.50~mm error because
aggressive up-to-31$^\circ$ trajectory tilts misrotate compensation
forces. Attributed PhysSelf separates carried mass from aerodynamic
pulls/gusts, cutting error to \textbf{5.65~mm} (payload) and
\textbf{6.25~mm} (payload+gust). This outperforms untyped compensation
across all 30/30 paired seeds ($-7.85$ and $-7.25$~mm) and matches the
5.65/6.27~mm Oracle with 100\% active ownership accuracy, 10--28~mg
payload accuracy, 100\% pre-motion abstention, and 0\% wrong typed
writes. Finally, on the \emph{16-DOF Allegro Hand} making and releasing
repeated fingertip contact against randomized compliant surfaces
($n=90$), nominal control fails 27/30 trials (5.15~mm RMSE, 7.17~mm
dwell), whereas attributed PhysSelf succeeds in \textbf{30/30} trials, cuts
overall, dwell, and release errors by 2.9$\times$ (1.77, 2.50, and
0.97~mm), and commits zero wrong-body-write episodes; notably, short compliant
contacts trigger 93.1\% conservative contact abstention (+0.13~mm vs.\
untyped), underscoring the value of coupling PhysSelf with dedicated neural
contact solvers~\cite{nerd} for dense multi-finger contact estimation.

\section{Calibration, Capacity, and Mismatch}
\label{sec:calibration}
\begin{figure*}[t]
\centering
\includegraphics[width=\textwidth]{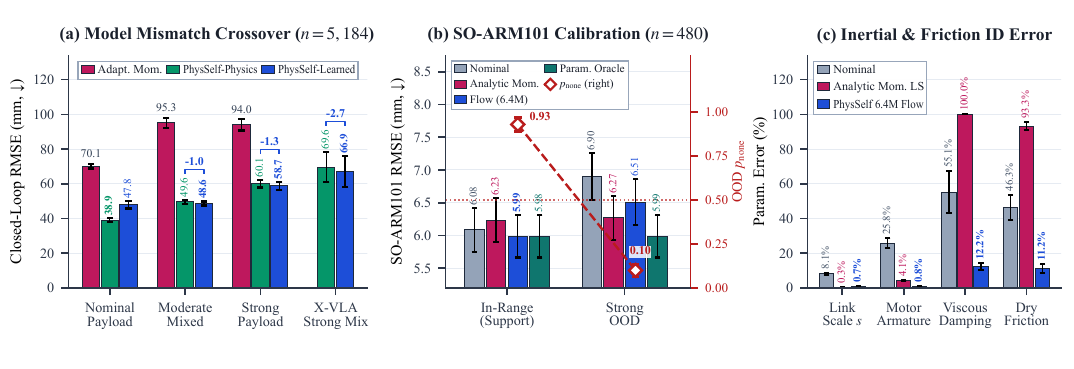}
\caption{Why PhysSelf-Physics leads on exact nominal priors while PhysSelf-Learned
is essential under plant mismatch and nonlinear hardware identification.
(a)~Model-mismatch crossover across held-out FR3, FR3-Duo, and UR5e
($n=5,184$) plus frozen GPU X-VLA ($n=40$): PhysSelf-Physics excels on clean
priors, whereas PhysSelf-Learned wins under moderate/mixed and strong
inertial/friction mismatch (up to $-2.7$~mm on X-VLA).
(b)~12-bit quantized SO-ARM101 servo calibration ($n=480$): in-range
generative flow matches the parameter oracle within 0.003~mm (5.987 vs.\
5.984~mm) while analytic momentum worsens tracking (6.229~mm); under
\emph{Strong OOD} shift, $p_{\mathrm{none}}$ drops from 0.93 to 0.10 to
flag out-of-distribution physics. (c)~Relative parameter error breakdown:
analytic momentum fails on viscous (100.0\%) and dry Coulomb (93.3\%)
friction, whereas the 6.4M flow recovers 0.7\% / 0.8\% / 12.2\% / 11.2\%.}
\label{fig:res-mismatch}
\end{figure*}

\begin{table}[t]
\centering
\caption{PhysSelf-Physics vs.\ PhysSelf-Learned under plant mismatch ($n=7,488$ arm episodes + 80 GPU X-VLA runs) and SO-ARM101 calibration ($n=480$). Best paired PhysSelf entry in \textbf{bold}; 95\% CIs in text.}
\label{tab:res-mismatch}
\renewcommand{\arraystretch}{1.08}
\scriptsize
\setlength{\tabcolsep}{1.6pt}
\begin{tabular}{@{}l ccc@{}}
\toprule
Experiment / Regime & Analytic/Phys. & Learned & $\Delta$ \\
\midrule
\multicolumn{4}{@{}l}{\emph{Held-out arm mismatch (mm RMSE $\downarrow$)}} \\
Nominal, payload (3 arms) & \textbf{38.89} & 47.82 & +8.93 \\
Nominal, mixed (3 arms) & 50.46 & \textbf{48.58} & \textbf{$-$1.88} \\
Moderate, mixed (3 arms) & 49.60 & \textbf{48.62} & \textbf{$-$0.98} \\
Strong, payload (3 arms) & 60.07 & \textbf{58.72} & \textbf{$-$1.35} \\
Strong, payload (FR3/Duo) & 61.63 & \textbf{59.49} & \textbf{$-$2.14} \\
\midrule
\multicolumn{4}{@{}l}{\emph{Frozen GPU X-VLA on FR3 ($n=80$, mm RMSE $\downarrow$)}} \\
Nominal, mixed / pull & \textbf{41.30} / \textbf{24.30} & 41.70 / 24.60 & +0.40 / +0.30 \\
Strong, mixed / pull & 69.60 / 57.58 & \textbf{66.91} / \textbf{56.89} & \textbf{$-$2.69} / \textbf{$-$0.69} \\
\midrule
\multicolumn{4}{@{}l}{\emph{SO-ARM101 calibration ($n=480$, $N=60$, mm RMSE $\downarrow$)}} \\
In-range (Ora.: 5.984) & 6.229 (Nom: 6.084) & \textbf{5.987} & \textbf{$-$0.242} \\
Strong OOD (Ora.: 5.985) & \textbf{6.269} (Nom: 6.898) & 6.510 ($p_{\mathrm{none}}{=}0.10$) & +0.241 \\
\bottomrule
\end{tabular}
\end{table}

\emph{Validation delay with accurate mechanics.}
On FR3 and FR3-Duo ($n=2,304$ diagnostic episodes), disabling neural
proposals while keeping only the arbiter's held-out validation check and
periodic 10~Hz gating (\emph{Verified-Physics}) raises nominal payload
RMSE from 31.48~mm to 39.00~mm (39.33~mm without rate limiting), closely matching
\emph{PhysSelf-Learned} (37.87~mm), which slightly outperforms
Verified-Physics on both nominal payload (37.87 vs.\ 39.00~mm) and
mixed disturbances (40.92 vs.\ 41.86~mm). The timing control isolates how much tracking error the validation schedule introduces when the description is accurate.

\emph{Closed-loop crossover under URDF mismatch and
nonlinear servo identification.}
When true link densities deviate by $\pm 25\%$ (\emph{Moderate}) to
$\pm 60\%$ (\emph{Strong}) and unmodeled Coulomb/viscous joint friction
(up to 5\% of the joint effort limit / rated torque) perturbs the plant (Fig.~\ref{fig:res-mismatch}a),
PhysSelf-Physics's nominal-prior advantage reverses: PhysSelf-Learned lowers
RMSE under nominal mixed ($-1.88$~mm, 95\% CI $[-3.73, -0.03]$~mm),
moderate mixed ($-0.98$~mm, $[-1.86, -0.13]$~mm), and strong FR3/Duo
payload perturbations ($-2.14$~mm, $[-4.11, -0.11]$~mm), and lowers
frozen GPU X-VLA error on FR3 from 69.60 to 66.91~mm under strong
mixed mismatch ($0.000$ wrong-body writes). The necessity of the 6.4M generative model is even sharper on 12-bit
quantized SO-ARM101 servo calibration ($n=480$ episodes,
Fig.~\ref{fig:res-mismatch}b--c):
because gearbox Coulomb and viscous friction are nonlinear under position
servos, regularized linear integral momentum calibration misestimates
viscous (100.0\% error) and dry (93.3\% error) friction and worsens
closed-loop tracking (6.229~mm vs.\ uncalibrated 6.084~mm). The 6.4M
flow matcher recovers all four parameters (0.7\% link scale, 0.8\% armature, 12.2\% viscous, 11.2\% dry) and
achieves \textbf{5.987~mm} RMSE, matching the 5.984~mm parameter oracle
within \textbf{0.003~mm} using only $N=60$ samples (5.993~mm at $N=20$). Equally importantly,
under extreme out-of-distribution (\emph{Strong OOD}) friction/density
shifts outside training support, analytical momentum calibration retains
lower RMSE (6.269 vs.\ 6.510~mm) while the flow model's null score
drops from $p_{\mathrm{none}}=0.928$ to $0.099$, automatically signaling
when to fall back to physics.

\begin{figure*}[t]
\centering
\includegraphics[width=\textwidth]{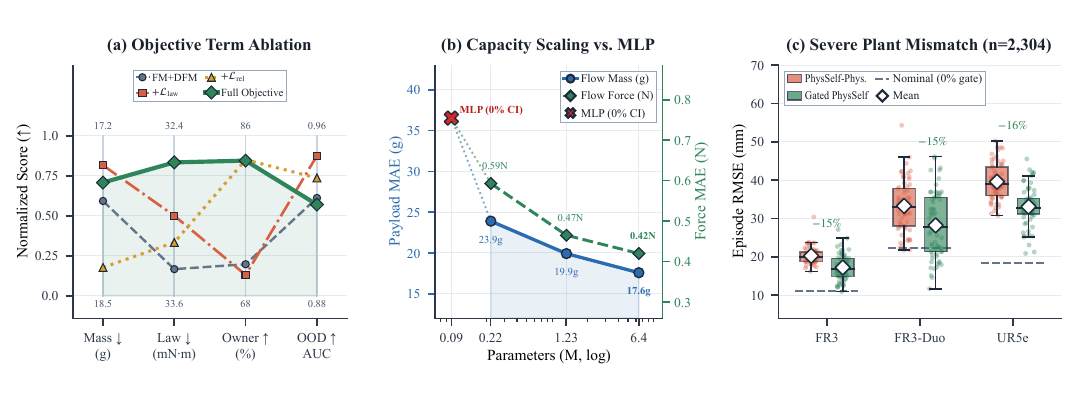}
\caption{Learning physical parameters and testing their consequences. (a)~At fixed capacity, the law and relation terms in~\eqref{eq:loss} have their largest effects on different metrics. (b)~Payload and force errors decline as the flow grows from 0.22M to 6.40M parameters. Raw coverage of nominal 95\% intervals is 83--86\% before recalibration. (c)~Continuous tracking under severe nonlinear mismatch. White diamonds mark arm means. Across all three arms, the stricter gate lowers mean RMSE from 31.06 to 26.18~mm.}
\label{fig:res-eq8-scaling}
\end{figure*}

\emph{Training losses and calibration.} We use 120,000 randomized windows (100,000 training, 10,000 validation and 10,000 test) and a 30-seed single-pass SO-ARM101 calibration test. The latter uses a different observation budget from the $N=60$ batch in Table~\ref{tab:res-mismatch}. The cross-policy benchmark in Table~\ref{tab:res-onboard} uses the base objective $(\beta_D,\beta_{\rm law},\beta_{\rm rel})=(0.5,0,0)$. The upper panel of Table~\ref{tab:res-eq8-scaling} varies the training objective and capacity. The lower panel isolates per-joint calibration in continuous tracking (Fig.~\ref{fig:res-eq8-scaling}).

\begin{table*}[t]
\centering
\caption{Estimator and calibration studies. Top: prediction on held-out windows and single-pass SO-ARM101 calibration (30 seeds). Coverage refers to raw 95\% intervals and is undefined for point estimates. Bottom: 2,304 continuous tracking episodes across the three regimes of Table~\ref{tab:prior-test}. Parentheses give FR3, FR3-Duo, and UR5e RMSE in mm.}
\label{tab:res-eq8-scaling}
\renewcommand{\arraystretch}{1.08}
\scriptsize
\setlength{\tabcolsep}{3.4pt}
\begin{tabular}{@{}l c cccc cccc@{}}
\toprule
\multicolumn{10}{@{}l}{\emph{Objective Ablation, Capacity Scaling, and Classical Nonlinear-LS (120k Windows + 30-Seed SO-ARM101)}} \\
Model / Variant & Params & Payl.\ MAE & Force MAE & Law Res. & Owner Acc. & 95\% CI & SO101 In-Rng & SO101 OOD (Gated) & OOD AUROC \\
 & (M) & (g) $\downarrow$ & (N) $\downarrow$ & (N$\cdot$m) $\downarrow$ & (\%) $\uparrow$ & Cov.\ (\%) & RMSE (mm) $\downarrow$ & RMSE (mm) $\downarrow$ & ($p_{\mathrm{none}}$) $\uparrow$ \\
\midrule
Classical Nonlinear-LS (LM) & --- & --- & --- & --- & --- & --- & 7.007 & \textbf{7.064} & --- \\
Analytic Momentum & --- & --- & --- & --- & --- & --- & 7.011 & 7.069 & --- \\
Det-MLP (point est.) & 0.09 & 36.53 & 0.755 & 0.0419 & 77.50 & --- & 6.748 & 6.904 (7.069) & 0.852 \\
PhysSelf-Flow Tiny (Eq.~\ref{eq:loss}) & 0.22 & 23.90 & 0.593 & 0.0379 & 77.80 & \textbf{85.85} & 6.792 & 7.581 (7.094) & 0.922 \\
PhysSelf-Flow Small (Eq.~\ref{eq:loss}) & 1.23 & 19.92 & 0.465 & 0.0351 & 81.45 & 85.10 & 6.793 & 7.522 (7.152) & 0.882 \\
\midrule
Base FM+DFM ($0, 0$) & 6.40 & 17.73 & 0.425 & 0.0334 & 71.55 & 83.60 & 6.693 & 7.442 (7.117) & 0.929 \\
Base $+\mathcal{L}_{\mathrm{law}}$ ($0.2, 0$) & 6.40 & \textbf{17.44} & 0.427 & 0.0330 & 70.35 & 83.24 & 6.663 & 7.449 (\textbf{7.085}) & \textbf{0.950} \\
Base $+\mathcal{L}_{\mathrm{rel}}$ ($0, 0.2$) & 6.40 & 18.27 & \textbf{0.415} & 0.0332 & \textbf{83.30} & 83.93 & \textbf{6.661} & 7.352 (7.110) & 0.939 \\
\textbf{Base Full Eq.~\eqref{eq:loss} ($0.2, 0.2$)} & 6.40 & 17.58 & 0.420 & \textbf{0.0326} & 83.20 & 82.88 & 6.693 & 7.465 (7.127) & 0.926 \\
\midrule
\multicolumn{10}{@{}l}{\emph{Zero-Shot Cross-Morphology Nonlinear Calibration \& Gated PhysSelf on Held-Out FR3, FR3-Duo, UR5e ($n=2,304$ episodes)}} \\
Regime & \multicolumn{2}{c}{Adapt.\ Momentum} & \multicolumn{2}{c}{PhysSelf-Physics} & \multicolumn{2}{c}{Learned calibration} & \multicolumn{2}{c}{\textbf{Gated calibration}} & Gate Rate \\
\midrule
Nominal (FR3 / Duo / UR5e) & \multicolumn{2}{c}{17.38 (9.1/22.7/20.4)} & \multicolumn{2}{c}{\textbf{17.28} (11.2/22.3/18.3)} & \multicolumn{2}{c}{\textbf{17.28} (11.2/22.3/18.3)} & \multicolumn{2}{c}{\textbf{17.28} (11.2/22.3/18.3)} & \textbf{0.0\%} \\
Strong & \multicolumn{2}{c}{22.84 (17.3/27.5/23.8)} & \multicolumn{2}{c}{\textbf{20.74} (14.5/24.7/23.0)} & \multicolumn{2}{c}{23.60 (18.5/27.0/25.4)} & \multicolumn{2}{c}{22.20 (16.9/25.8/24.0)} & 97.9\% \\
Severe Nonlin.\ ($\pm 65\%$, 6--10\% dry) & \multicolumn{2}{c}{30.53 (21.2/32.2/38.1)} & \multicolumn{2}{c}{31.06 (20.3/33.3/39.6)} & \multicolumn{2}{c}{\textbf{25.70} (17.1/27.9/32.2)} & \multicolumn{2}{c}{\textbf{26.18} (17.2/28.2/33.1)} & \textbf{100.0\%} \\
\bottomrule
\end{tabular}
\end{table*}

\emph{What changes with the training objective?}
At 6.40M parameters, the law term alone gives the lowest payload error (17.44~g) and highest detection AUROC (0.950) among the four loss settings. Relation reconstruction alone gives the highest ownership accuracy (83.30\%). Together they yield the lowest law residual (0.0326~N$\cdot$m). The 0.09M point regressor has higher mass and force errors (36.53~g and 0.755~N) than the 6.40M flow (17.58~g and 0.420~N). This comparison varies capacity as well as estimator family. With the same flow family, increasing capacity from 0.22M to 6.40M improves mass, force, and ownership estimates. In the single-pass SO-ARM101 test, reverting to the analytical estimate when $p_{\rm none}<0.5$ lowers strong-shift error from 7.45--7.47 to 7.09--7.13~mm for the base models.

\emph{How are joint corrections accepted?}
For Table~\ref{tab:prior-test} we train a separate per-joint flow on the seven source arms. From strong to severe mismatch, the maximum link density deviation rises from 60\% to 65\%. Added dry friction rises from 2--5\% to 6--10\% of the joint effort limit, and added viscous torque at 1~rad/s rises from 1--2.5\% to 3--5\% of that limit. For each active joint let $r_0$ and $r_1$ denote the RMS torque residuals before and after a proposed inertia and friction correction, normalized by the joint effort limit over the same 40 samples. Learned accepts when $r_0\geq0.008$ and $r_1<0.95r_0$. Gated requires $r_0\geq0.018$, $r_1\leq0.75r_0$, and predicted mismatch probability at least 0.5. An episode counts as activated if at least one joint accepts. The lower panel of Table~\ref{tab:res-eq8-scaling} breaks the same trials down by arm.

\section{Transfer Across Policies and Robot Families}
\label{sec:transfer}
\subsection{Arm Control and Adaptation}
\begin{figure*}[!tp]
\centering
\includegraphics[width=\textwidth]{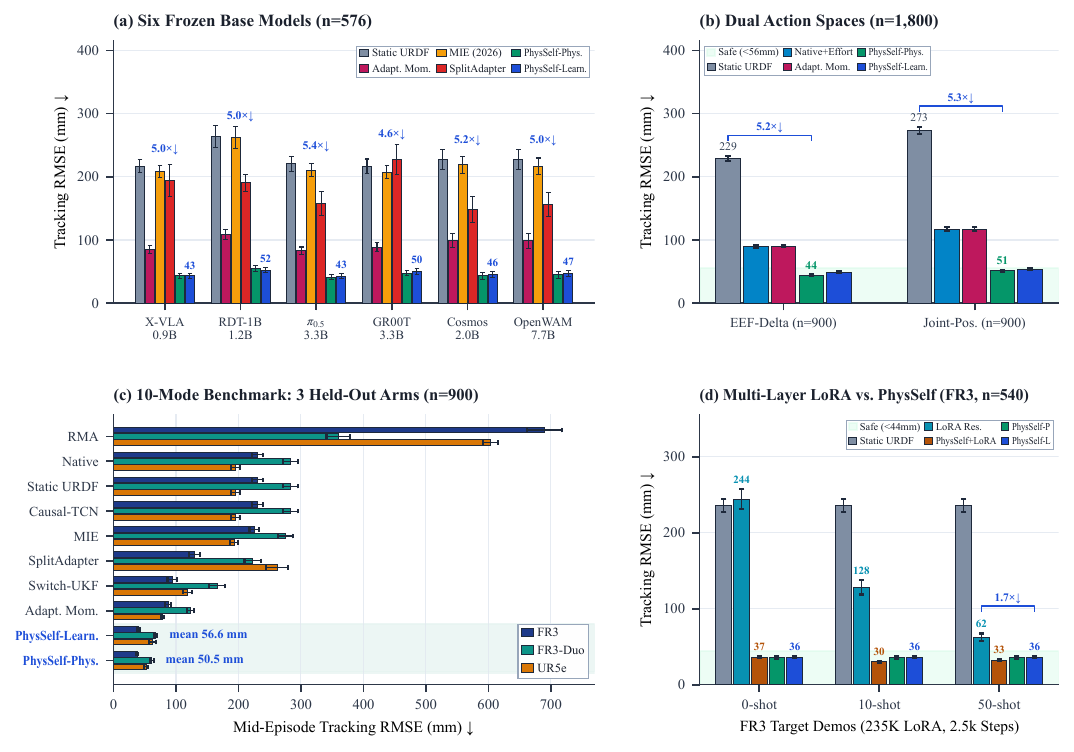}
\caption{Physical self-modeling across policies and action spaces.
(a)~Six frozen policies, pooled over all tested arms per policy (six of eight interfaces, 576 of 768 rollouts, mean $\pm$ 1~SEM). Ratios compare Static URDF with the lower of the two PhysSelf means.
(b)~End-effector and joint commands on FR3 and FR3-Duo (900 rollouts each).
(c)~Ten controllers on three held-out arms (900 rollouts).
(d)~LoRA adaptation on FR3 with 0, 10, or 50 target demonstrations (540 rollouts).}
\label{fig:res-curves}
\end{figure*}

The benefit carries across action spaces. In 1,800 rollouts, error falls from 228.55 to 44.38~mm for end-effector commands and from 273.37 to 51.18~mm for joint commands. On FR3, zero-shot PhysSelf also achieves 36.42--36.46~mm against 62.30~mm for the residual adapter trained on 50 target demonstrations (Fig.~\ref{fig:res-curves}).

The clearest comparison is within a single policy. On X-VLA with FR3, adding effort feedback to the native interface reduces error from 210.29 to 75.08~mm. PhysSelf-Physics brings it to 32.86~mm. The same progression appears on OpenWAM, whose forward pass takes 4.23~s, with errors of 227.03, 100.35, and 45.08~mm. The fast physical model can use feedback between successive policy decisions even when the policy updates slowly. To compare against static graph morphology pretraining under identical closed-loop disturbances, we also evaluated a frozen EmbodiX reimplementation~\cite{embodix} pretrained on 104,506 morphology graphs across 90 paired rollouts (three held-out arms $\times$ two pathways $\times$ three perturbation regimes $\times$ five trials); replacing Static URDF feedback with PhysSelf-Physics reduced RMSE against the shared task trajectory from 256.36 to 64.95~mm.

\emph{What do target demonstrations add?} To measure the contribution of target-arm data, we pretrain a 1.84M-parameter four-layer temporal
Transformer over 16-step telemetry windows across all seven source
arms, freeze the backbone, and fine-tune rank-16 LoRA adapters across
all 27 linear projections (235K trainable parameters, 2,500 AdamW
steps with validation early stopping and on-policy DAgger) on 0, 10,
and 50 target FR3 demonstrations ($n=540$ closed-loop episodes;
Fig.~\ref{fig:res-curves}d). LoRA Residual reduces tracking RMSE from 244.36 to 128.00 to 62.30~mm as the demonstration count grows. At 50 shots, errors reach 47.21~mm for isolated payloads and 43.25~mm for isolated pulls. When the two occur together, error rises to 96.45~mm, compared with 43.16~mm for zero-shot PhysSelf-Learned.

Across the three disturbances, PhysSelf-Physics and PhysSelf-Learned reach 36.46 and 36.42~mm without target demonstrations. Training LoRA on the residual left by PhysSelf further reduces RMSE to \textbf{30.21--32.57~mm} and post-removal overshoot from 97.44 to \textbf{73.28~mm}. Target demonstrations thus improve execution even after the model accounts for the dynamics it can predict.

\emph{Self-model cross-embodiment scaling.} On the 23-arm scaling
family (85$\times$ mass range), PhysSelf's inference core reads every
held-out arm directly from its URDF without per-arm training
(Table~\ref{tab:res-family}). Ownership accuracy rises from 0.86 (2
training arms) to 0.96 (16 training arms) while median mass error drops
from 17\% to 7\%. Nondimensional scaling (Appendix~\ref{sec:values})
proves essential outside the training size range, maintaining 0.95 and
0.83 accuracy on extreme small and large arms versus 0.72 and 0.69 with
raw SI inputs.

\begin{table}[t]
\centering
\caption{Self-model on held-out arms: ownership accuracy / median
relative error of end-body mass vs.\ number of training arms (85$\times$
mass span; 16-arm rows are 3-seed means, SD $\le 0.02$ acc., $\le 6$ pt
error).}
\label{tab:res-family}
\footnotesize
\setlength{\tabcolsep}{3pt}
\begin{tabular}{@{}l ccc@{}}
\toprule
Training arms & In range (5 arms) & Small arm & Large arm \\
\midrule
2 & 0.86 / 17\% & 0.81 / 15\% & 0.75 / 28\% \\
4 & 0.90 / 9\% & 0.91 / 14\% & 0.78 / 15\% \\
8 & 0.93 / 9\% & 0.94 / 11\% & 0.80 / 12\% \\
16 & 0.96 / 7\% & 0.95 / 9\% & 0.83 / 11\% \\
16, raw SI (no nondim.) & 0.95 / 8\% & 0.72 / 30\% & 0.69 / 36\% \\
\bottomrule
\end{tabular}
\end{table}

\emph{Regime~(ii) learned FiLM and Token-Prefix zero-shot transfer.}
To test PhysSelf's internal feature-injection pathways
(Section~\ref{sec:input}) without updating policy backbone weights, we
pretrain a 4-layer Transformer end-effector policy (1.79M parameters)
on nominal trajectories of the seven source arms, freeze all backbone
weights, and train only compact FiLM and Token-Prefix input adapters
($<$20\% of backbone size) on those same source arms to map PhysSelf's
dimensionless belief vector $B_t$ into compliant human yield and
load-paced motion. Evaluated strictly zero-shot across held-out FR3,
FR3-Duo, and UR5e ($n=1,080$ episodes, Fig.~\ref{fig:res-bilateral-vlm}b,
Table~\ref{tab:res-bilateral}), both \emph{Bilateral FiLM} (50.6\%) and
\emph{Bilateral Prefix} (51.1\%) outperform Native (22.2\%),
Output-Only (33.9\%, which yields 0.0\% human safety and pushes back at
17.1~N), and Input-Only adapters (38.3\%--38.9\%, 0.0\% heavy-payload
success), cutting human pushback force to 11.7--12.9~N with zero
wrong-body writes across all three unseen arms. Under the strict dual
criterion ($\le 8.5$~N pushback \emph{and} $\le 25$~mm return),
zero-shot human recovery rises from 0.0\% (Native and Output-Only) to
15.0\%--16.7\% without target-arm admittance tuning, highlighting
embodiment-scaled impedance gains as a direct extension.

\subsection{Wheeled-Biped Jump Protocol}
\label{sec:biped-protocol}
Each of the eight interfaces uses the same 96 trials. During the approach, six frozen models run inference on rendered camera frames in their respective trials. We fit a linear speed readout for each model on three nominal demonstrations with the same 1.30~m/s target. The resulting nominal reference is constant across visual predictions. This holds the approach command fixed across policies so that changes in speed and balance reflect the physical feedback applied by each interface. The controller triggers takeoff. The static interface uses the native control law, and the fixed-gain baseline raises wheel feedback gains by 15\%.

We match the arm benchmark's allocation of trials per interface across X-VLA, RDT-1B, GR00T, $\pi_{0.5}$, Cosmos Policy, and OpenWAM (21, 18, 18, 15, 12, and 12). The trials cover 21 distinct scenario--seed combinations. We also report a balanced success rate by averaging within each combination before assigning equal weight to all 21 means.

Payloads of 0.42--0.60~kg attach to the base. The matched force has the corresponding weight and ends at 1.85~s. Headwinds of 1.15--1.50~N act from 1.40~s until release. The combined condition adds a wind at 75\% strength from 1.80~s. The observer uses simulated velocities and contact wrenches to account for the impulse from wheel contact. PhysSelf-Learned uses the arm-trained checkpoint without biped retraining.

For each run we divide the number of flagged body updates by the number of observer steps, then average over all 96 runs per interface. In unloaded trials the PhysSelf counter flags a self or joint self--world estimate above 0.05~kg. The adaptive baselines flag mass assignments above that threshold from the external-force branch before release. The corresponding fractions are 0.0965 for Adaptive Momentum, 0.0592 for SplitAdapter and 0.0581 for MIE. We separately check the mass retained at the end of each run.

Mean final tilt falls from $37.5^\circ$ for native control to $11.9^\circ$ for each PhysSelf variant. For both variants the final mass estimate differs from the injected load by less than $10^{-6}$~kg across loaded trials in this simulation. The nine unsuccessful runs per variant reached touchdown at 0.527--0.571~m, beyond the 0.41~m far edge. These trials isolate landing balance as the remaining difficulty at that initial condition.

\section{Runtime and Sensitivity}
\label{sec:runtime-tests}
\subsection{What Does Online Updating Cost?}
\label{sec:res-compute}

\begin{figure*}[t]
\centering
\includegraphics[width=.94\textwidth]{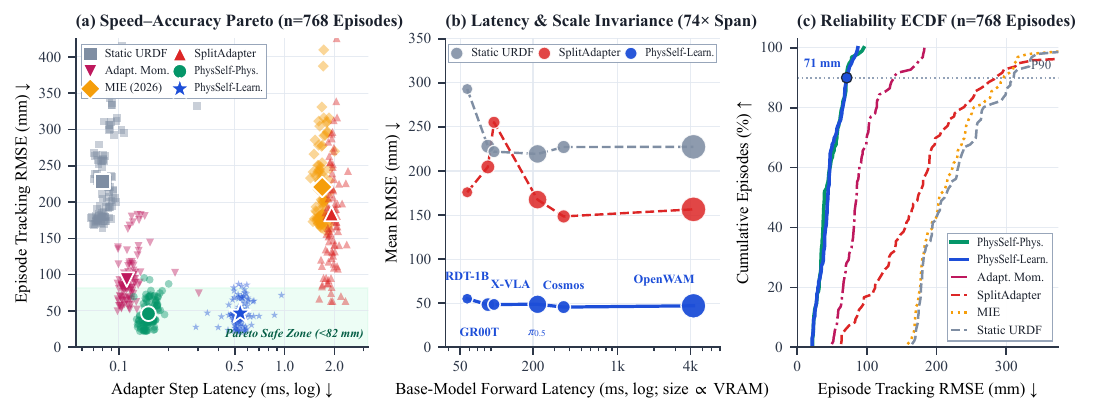}
\caption{Speed, scale invariance, and tail reliability across all 768
closed-loop episodes spanning six frozen base models.
(a)~Log-scale speed--accuracy dense scatter: PhysSelf-Physics (0.15~ms) and
PhysSelf-Learned (0.54~ms) are 3.6$\times$--12.8$\times$ faster and
4$\times$--5$\times$ more accurate than SplitAdapter (1.98~ms) and
MIE (1.71~ms). (b)~Base-model latency and VRAM bubble plot: PhysSelf maintains
flat 45--55~mm RMSE across a 74$\times$ base-model latency span (57~ms
RDT-1B to 4.23~s OpenWAM) and 13$\times$ VRAM span (2.6--34.0~GB).
(c)~Empirical CDF showing PhysSelf's tight P90 reliability (71~mm).}
\label{fig:res-speed}
\end{figure*}

\begin{figure*}[t]
\centering
\includegraphics[width=.94\textwidth]{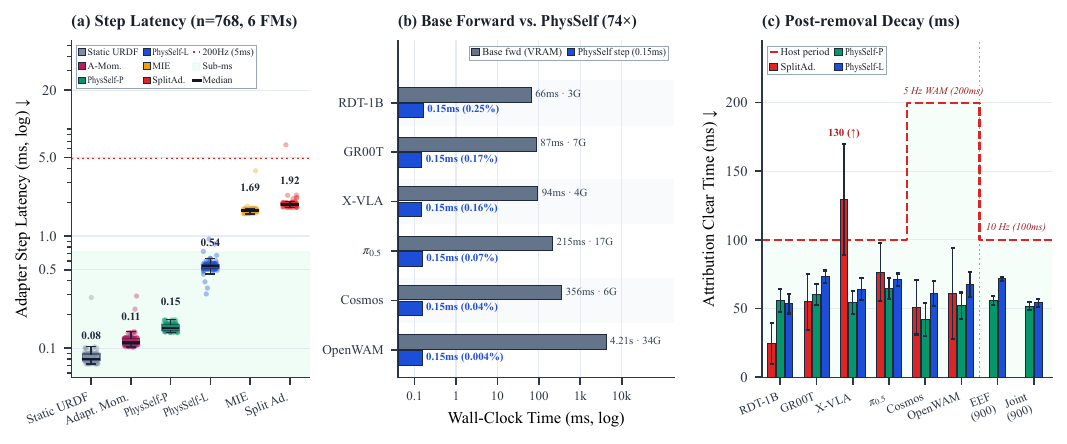}
\caption{Unified time-scale pyramid across six base models and 1,800
dual-pathway episodes (log~ms). (a)~Adapter latency ($n=768$):
PhysSelf-Physics (0.15~ms) and PhysSelf-Learned (0.54~ms) run 3.5$\times$--12.8$\times$
faster than MIE and SplitAdapter, well inside the 5~ms (200~Hz) budget.
(b)~Base-model forward passes (57~ms--4.23~s) and VRAM (2.6--34.0~GB)
vs.\ PhysSelf's 0.004\%--0.32\% overhead share. (c)~Post-removal decay time
($n=1,800$): the estimate decays in 42--73~ms within every policy decision cycle
(100--200~ms), whereas SplitAdapter overruns 10~Hz X-VLA (130~ms).}
\label{fig:res-timescale}
\end{figure*}

PhysSelf is lightweight both offline and at runtime
(Table~\ref{tab:res-compute}, Figs.~\ref{fig:res-speed}--\ref{fig:res-timescale}).
One-time encoder pretraining requires 0.8~GPU-hours, and onboarding any
unseen robot from its URDF takes 4.8~ms with zero target fine-tuning.
During closed-loop execution across all six foundation models, full
posterior sampling runs asynchronously per window (57--80~ms on the
0.5~s SO-ARM101 cycle), so the per-step cost at 200~Hz remains well
within the 5~ms control budget (0.15~ms median step time for PhysSelf-Physics
and 0.54~ms amortized for PhysSelf-Learned, yielding \textbf{0.17--0.21~ms}
mean closed-loop overhead), which is 3.6$\times$--12.8$\times$ faster
than SplitAdapter and MIE and represents only \textbf{0.004\%--0.32\%}
of each base model's forward pass across a 74$\times$ latency span
(57~ms for RDT-1B to 4.23~s for OpenWAM) and a 13$\times$ VRAM span
(2.6--34.0~GB). Across the 768 six-policy episodes and 1,800 dual-pathway runs, PhysSelf preserves flat
45--55~mm accuracy with tight P90 reliability (71~mm vs.\ $>$290~mm for
Static URDF and SplitAdapter). The estimated disturbance decays within 42--73~ms of removal, inside a single 100--200~ms policy cycle.

\begin{table}[t]
\centering
\caption{Compute of PhysSelf (offline compilation, component latency, and six-base-model closed-loop overhead on one workstation GPU).}
\label{tab:res-compute}
\scriptsize
\setlength{\tabcolsep}{2.5pt}
\begin{tabular}{@{}p{3.9cm} c c@{}}
\toprule
Item & Cost & Relative Share \\
\midrule
\multicolumn{3}{@{}l}{\emph{One-time and per-robot onboarding}} \\
Self-model encoder pretraining & 0.8~GPU-h & one-time \\
URDF compilation \& deduction & 4.8~ms & zero-shot \\
\midrule
\multicolumn{3}{@{}l}{\emph{Component execution (SO-ARM101 testbed)}} \\
Port-balance residual (per cycle) & 0.021~ms & 0.06\% of 33~ms \\
Peak test \& CUSUM (per cycle) & $<$0.001~ms & $<$0.01\% \\
Window enc.+samp. / 4-win.\ comp. & 57 / 80~ms & 11\% / 16\% of 0.5~s \\
Event identification (per alarm) & 115~ms & event-driven \\
\midrule
\multicolumn{3}{@{}l}{\emph{Closed-loop step overhead across six base models}} \\
PhysSelf closed-loop step (6 models) & 0.17--0.21~ms & 0.0044\%--0.32\% \\
Base-model forward (RDT $\to$ OpenWAM) & 57.3--4229~ms & 2.63--33.99~GB \\
\bottomrule
\end{tabular}
\end{table}

\subsection{Ablations}
\label{sec:ablations}

Table~\ref{tab:ablations-sm} varies one part of the estimator at a time. The largest cross-size accuracy change follows removal of nondimensionalization. Removing relation-aware attention lowers accuracy by 1.3 percentage points and increases mass error by 0.7~g. A point estimate supplies no interval, so we mark coverage as unavailable. Online identification raises the fraction of successful 100~g grasps from 80\% to 97\%. For drifting friction, discounting older evidence reduces error from 15.5 to 9.1~mN$\cdot$m. Table~\ref{tab:res-effort} separately measures the contribution of effort to closed-loop tracking.

\begin{table}[t]
\centering
\caption{Component ablations on the self-model testbed (residual $\sigma$ over five arm joints).}
\label{tab:ablations-sm}
\renewcommand{\arraystretch}{1.1}
\scriptsize
\setlength{\tabcolsep}{2.0pt}
\begin{tabular}{@{}l p{2.75cm} c c@{}}
\toprule
Ablation & Metric & Full & Ablated \\
\midrule
No nondim. & Accuracy, small / large arm & 0.95 / 0.83 & 0.72 / 0.69 \\
Point reg. & Mass error / interval coverage & 5.3~g / 0.82 & 7.2~g / --- \\
No physics & Residual $\sigma$ (N$\cdot$m) & 0.043--0.065 & 0.051--0.073 \\
No graph & Accuracy / mass error & 97.8\% / 5.3~g & 96.5\% / 6.0~g \\
No online ID & Residual $\sigma$ / 100~g grasps & 0.026--0.040 / 97\% & 0.043--0.065 / 80\% \\
No forgetting & Friction error ($10^{-3}$~N$\cdot$m) & 9.1 & 15.5 \\
\bottomrule
\end{tabular}
\end{table}

\subsection{Auxiliary Mechanisms and Sensitivity}
\label{sec:auxiliary}
\label{sec:sensitivity}

\emph{Excitation dither and predictive OOD guard.} Adding a small
4$^\circ$, 3~Hz excitation dither lowers static-window abstentions
from 10\% to 1\% without physics-core inputs (and from 5\% to 2\% with them), while raising ownership accuracy from
95\% to 98\% without physics-core inputs.
Meanwhile, the predictive out-of-distribution check flags only 0.7\%
of in-distribution simulated windows while cleanly flagging 100\% of
uncalibrated hardware windows (Appendix~\ref{sec:hardware-calibration};
summarized in Section~\ref{sec:real}) to prevent
unsafe parameter writes (Table~\ref{tab:auxiliary}).

\begin{table}[t]
\centering
\caption{Verified effect of auxiliary mechanisms (dither excitation and
predictive OOD guard).}
\label{tab:auxiliary}
\renewcommand{\arraystretch}{1.1}
\footnotesize
\setlength{\tabcolsep}{3pt}
\begin{tabular}{@{}p{4.6cm} cc@{}}
\toprule
Mechanism and metric & Without & With \\
\midrule
Dither (4$^\circ$, 3~Hz): static ``cannot tell'' w/o / w/ phys.\ (\%) & 10 / 5 & 1 / 2 \\
Dither: ownership accuracy w/o physics inputs (\%) & 95 & 98 \\
Predictive guard: sim / uncalibrated hardware flagged (\%) & --- & 0.7 / 100 \\
\bottomrule
\end{tabular}
\end{table}

\emph{Runtime sensitivity.} Ownership accuracy and mass error remain
stable across sample counts $S \in \{16, 64, 256\}$ and ODE steps
$K \in \{4, 8, 16, 32\}$, while raw interval coverage rises steadily
with $K$ (Table~\ref{tab:sensitivity}). Longer 2~s windows raise
accuracy from 97.9\% (0.67~s) to 99.4\%. The last two rows isolate the effect of history in~\eqref{eq:compose}. Each simulated sequence contains 16 distinct motions with the same ownership class. For parameter estimation we supply that class and compare the posterior median from the last $N$ windows with the final ground truth. In the first test $s_{\mathrm{link}}$ scales link masses and inertias together. In the second, dry friction increases linearly to three times its initial value. We report mean absolute errors across sequences.

\begin{table}[t]
\centering
\caption{Sensitivity to sampling, window duration, and evidence history.}
\label{tab:sensitivity}
\footnotesize
\setlength{\tabcolsep}{3pt}
\begin{tabular}{@{}p{3.0cm} p{5.2cm}@{}}
\toprule
Setting and values & Result \\
\midrule
ODE steps $K$: 4, 8, 16, 32 & raw coverage 0.55, 0.69, 0.75, 0.83 \\
Samples $S$: 16, 64, 256 & raw coverage 0.68, 0.77, 0.78 \\
Window: 0.67, 1, 1.5, 2~s & accuracy 97.9, 98.6, 99.1, 99.4\% \\
Windows $N$ at $\lambda = 1$: 1, 2, 4, 8, 16 & error of $s_{\mathrm{link}}$ 0.011, 0.008, 0.007, 0.011, 0.060 \\
$\lambda$ for 16 drifting windows: 1, 0.8, 0.6 & friction error 15.5, 9.1, 12.4 ($10^{-3}$~N$\cdot$m) \\
\bottomrule
\end{tabular}
\end{table}

\subsection{How Force Direction Affects Detection}
\label{sec:failures}

The same force can produce different evidence at the joints. A lateral 3~N push is detected in 0.13~s, while a 2--3~N push aligned with the link axis projects weakly onto the joints and falls below the detection threshold. The projected torque therefore helps predict which changes a robot can sense in a given pose.

\bibliographystyle{IEEEtran}
\bibliography{IEEEabrv,refs}

\begin{thebibliography}{10}
\providecommand{\url}[1]{#1}
\csname url@samestyle\endcsname
\providecommand{\newblock}{\relax}
\providecommand{\bibinfo}[2]{#2}
\providecommand{\BIBentrySTDinterwordspacing}{\spaceskip=0pt\relax}
\providecommand{\BIBentryALTinterwordstretchfactor}{4}
\providecommand{\BIBentryALTinterwordspacing}{\spaceskip=\fontdimen2\font plus
\BIBentryALTinterwordstretchfactor\fontdimen3\font minus
  \fontdimen4\font\relax}
\providecommand{\BIBforeignlanguage}[2]{{%
\expandafter\ifx\csname l@#1\endcsname\relax
\typeout{** WARNING: IEEEtran.bst: No hyphenation pattern has been}%
\typeout{** loaded for the language `#1'. Using the pattern for}%
\typeout{** the default language instead.}%
\else
\language=\csname l@#1\endcsname
\fi
#2}}
\providecommand{\BIBdecl}{\relax}
\BIBdecl

\bibitem{pi05}
K.~Black \emph{et~al.}, ``$\pi_{0.5}$: A vision-language-action model with
  open-world generalization,'' in \emph{Proc. Conf. Robot Learn. (CoRL)}, 2025,
  pp. 17--40.

\bibitem{gr00t}
{NVIDIA} \emph{et~al.}, ``{GR00T N1}: An open foundation model for generalist
  humanoid robots,'' arXiv:2503.14734, 2025.

\bibitem{gr00tn16}
{NVIDIA GEAR Team}, ``{GR00T N1.6}: An improved open foundation model for
  generalist humanoid robots,''
  \url{https://research.nvidia.com/labs/gear/gr00t-n1_6/}, Dec. 2025.

\bibitem{xvla}
J.~Zheng \emph{et~al.}, ``{X-VLA}: Soft-prompted transformer as scalable
  cross-embodiment vision-language-action model,'' in \emph{Proc. Int. Conf.
  Learn. Represent. (ICLR)}, 2026.

\bibitem{rdt1b}
S.~Liu \emph{et~al.}, ``{RDT-1B}: A diffusion foundation model for bimanual
  manipulation,'' in \emph{Proc.\ Int.\ Conf.\ Learn.\ Represent.\ (ICLR)},
  2025.

\bibitem{cosmospolicy}
M.~J. Kim \emph{et~al.}, ``{Cosmos Policy}: Fine-tuning video models for
  visuomotor control and planning,'' arXiv:2601.16163, 2026.

\bibitem{openwam}
H.~Yu \emph{et~al.}, ``{OpenWAM}: An open framework for composable world-action
  models,'' arXiv:2610.07922, 2026.

\bibitem{liberorig}
A.~Y. Cui \emph{et~al.}, ``{LIBERO-RIG}: A hardware-setup robustness benchmark
  for vision-language-action models,'' arXiv:2610.18843, 2026.

\bibitem{robostress}
S.~Lee \emph{et~al.}, ``Taming {VLAs} under robot execution errors:
  Self-compensation and stress testing,'' arXiv:2609.37334, 2026.

\bibitem{stoytchev2011}
A.~Stoytchev, ``Self-detection in robots: A method based on detecting temporal
  contingencies,'' \emph{Robotica}, vol.~29, no.~1, pp. 1--21, 2011.

\bibitem{prescott2026}
L.~Manneschi, A.~Jimenez-Rodriguez, D.~Camilleri, and T.~J. Prescott,
  ``Scaffolded acquisition of a robot self--world distinction in a layered
  architecture model of the developing self,'' \emph{Philos. Trans. R. Soc. B},
  vol. 381, no. 1962, p. 20250153, 2026.

\bibitem{bongard2006}
J.~Bongard, V.~Zykov, and H.~Lipson, ``Resilient machines through continuous
  self-modeling,'' \emph{Science}, vol. 314, no. 5802, pp. 1118--1121, 2006.

\bibitem{kwiatkowski2019}
R.~Kwiatkowski and H.~Lipson, ``Task-agnostic self-modeling machines,''
  \emph{Sci. Robot.}, vol.~4, no.~26, p. eaau9354, 2019.

\bibitem{chen2022}
B.~Chen, R.~Kwiatkowski, C.~Vondrick, and H.~Lipson, ``Fully body visual
  self-modeling of robot morphologies,'' \emph{Sci. Robot.}, vol.~7, no.~68, p.
  eabn1944, 2022.

\bibitem{hu2025}
Y.~Hu, J.~Lin, and H.~Lipson, ``Teaching robots to build simulations of
  themselves,'' \emph{Nat. Mach. Intell.}, vol.~7, no.~3, pp. 484--494, 2025.

\bibitem{dussard2026ontology}
B.~Dussard, A.~Clodic, and G.~Sarthou, ``Taxonomy-agnostic neurosymbolic
  grounding of robot kinematics,'' arXiv:2611.13850v1, 2026.

\bibitem{chen2026analytic}
X.~Chen and N.~Tan, ``Analytic robot self-model: Learning screw-axis kinematics
  for rendering and model-based control,'' arXiv:2610.15558v2, 2026.

\bibitem{metamorph}
A.~Gupta, L.~Fan, S.~Ganguli, and L.~Fei-Fei, ``{MetaMorph}: Learning universal
  controllers with transformers,'' in \emph{Proc. Int. Conf. Learn. Represent.
  (ICLR)}, 2022.

\bibitem{bot}
C.~Sferrazza, D.-M. Huang, F.~Liu, J.~Lee, and P.~Abbeel, ``Body transformer:
  Leveraging robot embodiment for policy learning,'' in \emph{Proc. Conf. Robot
  Learn. (CoRL)}, 2024.

\bibitem{urma}
N.~Bohlinger \emph{et~al.}, ``One policy to run them all: An end-to-end
  learning approach to multi-embodiment locomotion,'' in \emph{Proc. Conf.
  Robot Learn. (CoRL)}, 2024.

\bibitem{getzero}
A.~Patel and S.~Song, ``{GET-Zero}: Graph embodiment transformer for zero-shot
  embodiment generalization,'' in \emph{Proc. IEEE Int. Conf. Robot. Autom.
  (ICRA)}, 2025, pp. 14\,262--14\,269.

\bibitem{polymorph}
H.~Oh \emph{et~al.}, ``{PolyMorph}: Learning locomotion policy for
  cross-embodiment adaptation,'' \emph{IEEE Robot. Autom. Lett.}, vol.~11,
  no.~12, pp. 14\,740--14\,747, Dec. 2026.

\bibitem{embodix}
Y.~Wang \emph{et~al.}, ``{EmbodiX}: Robot morphology bridges task intent and
  robot-native action for embodied intelligence,'' 2026.

\bibitem{crosswam}
Q.~Li \emph{et~al.}, ``{CrossWAM}: Imagine, execute, refine for zero-shot
  cross-embodiment manipulation,'' 2026.

\bibitem{skelwam}
P.~Niu, Y.~Xie, R.~Peng, H.~Zhao, and K.~Liu, ``{SkelWAM}: A skeleton-guided
  world-action model for zero-shot cross-embodiment manipulation,'' 2026.

\bibitem{rma}
A.~Kumar, Z.~Fu, D.~Pathak, and J.~Malik, ``{RMA}: Rapid motor adaptation for
  legged robots,'' in \emph{Proc. Robot.: Sci. Syst. (RSS)}, 2021.

\bibitem{xadapt}
D.~Zhang, A.~Loquercio, J.~Tang, T.-H. Wang, J.~Malik, and M.~W. Mueller, ``A
  learning-based quadcopter controller with extreme adaptation,'' \emph{IEEE
  Trans. Robot.}, vol.~41, pp. 3948--3964, 2025.

\bibitem{splitadapter}
J.~Kang, H.~Cho, S.~Kang, and D.~Koo, ``{SplitAdapter}: Load-aware humanoid
  loco-manipulation via factorized adaptation,'' arXiv:2606.03297, 2026.

\bibitem{mie2026}
M.~Jaszczuk, P.~Perdikaris, and N.~Figueroa, ``Multimodal interaction
  estimation for contact-aware adaptive impedance control,'' arXiv:2610.24235,
  2026.

\bibitem{fwbcvla}
Y.~Zhang \emph{et~al.}, ``{FWBC-VLA}: Force-aware whole-body compensation for
  contact-rich loco-manipulation,'' 2026.

\bibitem{feelingload}
S.~A. Mehta, M.~Mishra, P.~KrisshnaKumar, S.~Scherer, and K.~Niinuma, ``Feeling
  through the load: Compliant quadruped locomotion under payload
  interactions,'' 2026.

\bibitem{featherstone2008}
R.~Featherstone, \emph{Rigid Body Dynamics Algorithms}.\hskip 1em plus 0.5em
  minus 0.4em\relax Boston, MA, USA: Springer, 2008.

\bibitem{pinocchio}
J.~Carpentier \emph{et~al.}, ``The {Pinocchio} {C++} library: A fast and
  flexible implementation of rigid body dynamics algorithms and their
  analytical derivatives,'' in \emph{Proc. IEEE/SICE Int. Symp. Syst. Integr.
  (SII)}, 2019, pp. 614--619.

\bibitem{vanderschaft2014}
A.~van~der Schaft and D.~Jeltsema, ``Port-{Hamiltonian} systems theory: An
  introductory overview,'' \emph{Found. Trends Syst. Control}, vol.~1, no.
  2--3, pp. 173--378, 2014.

\bibitem{mujoco}
E.~Todorov, T.~Erez, and Y.~Tassa, ``{MuJoCo}: A physics engine for model-based
  control,'' in \emph{Proc. IEEE/RSJ Int. Conf. Intell. Robots Syst. (IROS)},
  2012, pp. 5026--5033.

\bibitem{robotdescriptions}
S.~Caron \emph{et~al.}, ``{robot\_descriptions.py}: Robot descriptions in
  {Python},''
  \url{https://github.com/robot-descriptions/robot_descriptions.py}, 2026,
  version 3.3.0.

\bibitem{gympybulletdrones}
J.~Panerati, H.~Zheng, S.~Zhou, J.~Xu, A.~Prorok, and A.~P. Schoellig,
  ``Learning to fly---a gym environment with {PyBullet} physics for
  reinforcement learning of multi-agent quadcopter control,'' in \emph{Proc.
  IEEE/RSJ Int. Conf. Intell. Robots Syst. (IROS)}, 2021.

\bibitem{dexgraspzero}
Y.~Wu \emph{et~al.}, ``{DexGrasp-Zero}: A morphology-aligned policy for
  zero-shot cross-embodiment dexterous grasping,'' in \emph{Proc. Robot.: Sci.
  Syst. (RSS)}, 2026.

\bibitem{robomorpher}
W.~Lin \emph{et~al.}, ``{RoboMorpher}: Scaling robot morphology representations
  for cross-embodiment action prediction,'' arXiv:2611.24816, 2026.

\bibitem{esl}
B.~Ai \emph{et~al.}, ``Towards embodiment scaling laws in robot locomotion,''
  in \emph{Proc. Conf. Robot Learn. (CoRL)}, 2025, pp. 3483--3515.

\bibitem{locoformer}
M.~Liu, D.~Pathak, and A.~Agarwal, ``{LocoFormer}: Generalist locomotion via
  long-context adaptation,'' in \emph{Proc. Conf. Robot Learn. (CoRL)}, 2025,
  pp. 532--546.

\bibitem{hpt}
L.~Wang, X.~Chen, J.~Zhao, and K.~He, ``Scaling proprioceptive-visual learning
  with heterogeneous pre-trained transformers,'' in \emph{Proc. Adv. Neural
  Inf. Process. Syst. (NeurIPS)}, 2024.

\bibitem{crossformer}
R.~Doshi, H.~Walke, O.~Mees, S.~Dasari, and S.~Levine, ``Scaling cross-embodied
  learning: One policy for manipulation, navigation, locomotion and aviation,''
  in \emph{Proc. Conf. Robot Learn. (CoRL)}, 2024.

\bibitem{morphwm}
M.~H. Danesh \emph{et~al.}, ``Morphology-conditioned world model for
  cross-embodiment quadrupedal locomotion,'' in \emph{Proc. Conf. Robot Learn.
  (CoRL)}, 2026, arXiv:2604.08780.

\bibitem{sadynamics}
A.~Murillo-Gonz{\'a}lez and L.~Liu, ``Situationally-aware dynamics learning,''
  \emph{Int. J. Robot. Res.}, 2026, online first, doi:
  10.1177/02783649261431863.

\bibitem{t2z}
C.~Zhou \emph{et~al.}, ``{T2-z}: Test-time optimization of environment latents
  for robotic world models,'' arXiv:2610.22364, 2026.

\bibitem{polymorphwbc}
H.~Li \emph{et~al.}, ``{PolyMorphWBC}: Whole-body control from end-effector
  trajectories for quadrupedal mobile manipulation across arm morphologies with
  extended reach,'' 2026.

\bibitem{gautier1990}
M.~Gautier and W.~Khalil, ``Direct calculation of minimum set of inertial
  parameters of serial robots,'' \emph{IEEE Trans. Robot. Autom.}, vol.~6,
  no.~3, pp. 368--373, 1990.

\bibitem{wensing2018}
P.~M. Wensing, S.~Kim, and J.-J.~E. Slotine, ``Linear matrix inequalities for
  physically consistent inertial parameter identification: A statistical
  perspective on the mass distribution,'' \emph{IEEE Robot. Autom. Lett.},
  vol.~3, no.~1, pp. 60--67, 2018.

\bibitem{rucker2022}
C.~Rucker and P.~M. Wensing, ``Smooth parameterization of rigid-body inertia,''
  \emph{IEEE Robot. Autom. Lett.}, vol.~7, no.~2, pp. 2771--2778, 2022.

\bibitem{swevers1997}
J.~Swevers, C.~Ganseman, D.~B. T{\"u}kel, J.~De~Schutter, and H.~Van~Brussel,
  ``Optimal robot excitation and identification,'' \emph{IEEE Trans. Robot.
  Autom.}, vol.~13, no.~5, pp. 730--740, 1997.

\bibitem{haddadin2017}
S.~Haddadin, A.~De~Luca, and A.~Albu-Sch{\"a}ffer, ``Robot collisions: A survey
  on detection, isolation, and identification,'' \emph{IEEE Trans. Robot.},
  vol.~33, no.~6, pp. 1292--1312, 2017.

\bibitem{sanchezgonzalez2018graph}
A.~Sanchez-Gonzalez \emph{et~al.}, ``Graph networks as learnable physics
  engines for inference and control,'' in \emph{Proc. 35th Int. Conf. Machine
  Learning (ICML)}, ser. Proceedings of Machine Learning Research, vol.~80,
  2018, pp. 4470--4479.

\bibitem{wang2025spel}
F.~Wang, L.~Chen, and J.~Ding, ``Symplectic physics-embedded learning via {Lie}
  groups {Hamiltonian} formulation for serial manipulator dynamics
  prediction,'' \emph{Scientific Reports}, vol.~15, 2025, art. no. 33179.

\bibitem{nerd}
J.~Xu, E.~Heiden, I.~Akinola, D.~Fox, M.~Macklin, and Y.~Narang, ``Neural robot
  dynamics,'' in \emph{Proc. Conf. Robot Learn. (CoRL)}, 2025, pp. 3915--3935.

\bibitem{lutter2019}
M.~Lutter, C.~Ritter, and J.~Peters, ``Deep {Lagrangian} networks: Using
  physics as model prior for deep learning,'' in \emph{Proc. Int. Conf. Learn.
  Represent. (ICLR)}, 2019.

\bibitem{desai2021}
S.~A. Desai, M.~Mattheakis, D.~Sondak, P.~Protopapas, and S.~J. Roberts,
  ``Port-{Hamiltonian} neural networks for learning explicit time-dependent
  dynamical systems,'' \emph{Phys. Rev. E}, vol. 104, no.~3, p. 034312, 2021.

\bibitem{neary2023}
C.~Neary and U.~Topcu, ``Compositional learning of dynamical system models
  using port-{Hamiltonian} neural networks,'' in \emph{Proc. Learn. Dyn.
  Control Conf. (L4DC)}, 2023.

\bibitem{sebastian2025}
E.~Sebasti{\'a}n, T.~Duong, N.~Atanasov, E.~Montijano, and C.~Sag{\"u}{\'e}s,
  ``Physics-informed multiagent reinforcement learning for distributed
  multirobot problems,'' \emph{IEEE Trans. Robot.}, vol.~41, pp. 4499--4517,
  2025.

\bibitem{iriki1996}
A.~Iriki, M.~Tanaka, and Y.~Iwamura, ``Coding of modified body schema during
  tool use by macaque postcentral neurones,'' \emph{NeuroReport}, vol.~7,
  no.~14, pp. 2325--2330, 1996.

\bibitem{nabeshima2006}
C.~Nabeshima, Y.~Kuniyoshi, and M.~Lungarella, ``Adaptive body schema for
  robotic tool-use,'' \emph{Adv. Robot.}, vol.~20, no.~10, pp. 1105--1126,
  2006.

\bibitem{menagerie}
K.~Zakka, Y.~Tassa, and {MuJoCo Menagerie Contributors}, ``{MuJoCo Menagerie}:
  A collection of high-quality simulation models for {MuJoCo},''
  \url{https://github.com/google-deepmind/mujoco_menagerie}, 2022.

\bibitem{khatib1987}
O.~Khatib, ``A unified approach for motion and force control of robot
  manipulators: The operational space formulation,'' \emph{IEEE J. Robot.
  Autom.}, vol.~3, no.~1, pp. 43--53, 1987.

\bibitem{qudt}
``{QUDT}: Quantities, units, dimensions and types,'' \url{https://qudt.org},
  2024.

\bibitem{buckingham1914}
E.~Buckingham, ``On physically similar systems; illustrations of the use of
  dimensional equations,'' \emph{Phys. Rev.}, vol.~4, no.~4, pp. 345--376,
  1914.

\bibitem{lipman2023}
Y.~Lipman, R.~T.~Q. Chen, H.~Ben-Hamu, M.~Nickel, and M.~Le, ``Flow matching
  for generative modeling,'' in \emph{Proc. Int. Conf. Learn. Represent.
  (ICLR)}, 2023.

\bibitem{wildberger2023}
J.~Wildberger, M.~Dax, S.~Buchholz, S.~R. Green, J.~H. Macke, and
  B.~Sch{\"o}lkopf, ``Flow matching for scalable simulation-based inference,''
  in \emph{Proc. Adv. Neural Inf. Process. Syst. (NeurIPS)}, 2023.

\bibitem{gat2024}
I.~Gat \emph{et~al.}, ``Discrete flow matching,'' in \emph{Proc. Adv. Neural
  Inf. Process. Syst. (NeurIPS)}, 2024.

\bibitem{geffner2023}
T.~Geffner, G.~Papamakarios, and A.~Mnih, ``Compositional score modeling for
  simulation-based inference,'' in \emph{Proc. Int. Conf. Mach. Learn. (ICML)},
  2023.

\bibitem{vovk2005}
V.~Vovk, A.~Gammerman, and G.~Shafer, \emph{Algorithmic Learning in a Random
  World}.\hskip 1em plus 0.5em minus 0.4em\relax New York, NY, USA: Springer,
  2005.

\bibitem{wan2000}
E.~A. Wan and R.~van~der Merwe, ``The unscented {Kalman} filter for nonlinear
  estimation,'' in \emph{Proc. IEEE Adaptive Syst. Signal Process., Commun.,
  Control Symp. (AS-SPCC)}, 2000, pp. 153--158.

\bibitem{goebel2009}
R.~Goebel, R.~G. Sanfelice, and A.~R. Teel, ``Hybrid dynamical systems,''
  \emph{IEEE Control Syst. Mag.}, vol.~29, no.~2, pp. 28--93, 2009.

\bibitem{page1954}
E.~S. Page, ``Continuous inspection schemes,'' \emph{Biometrika}, vol.~41, no.
  1/2, pp. 100--115, 1954.

\bibitem{perez2018}
E.~Perez, F.~Strub, H.~de~Vries, V.~Dumoulin, and A.~Courville, ``{FiLM}:
  Visual reasoning with a general conditioning layer,'' in \emph{Proc. AAAI
  Conf. Artif. Intell.}, 2018.

\bibitem{asid}
M.~Memmel, A.~Wagenmaker, C.~Zhu, P.~Yin, D.~Fox, and A.~Gupta, ``{ASID}:
  Active exploration for system identification in robotic manipulation,'' in
  \emph{Proc. Int. Conf. Learn. Represent. (ICLR)}, 2024.

\bibitem{spiactive}
N.~Sobanbabu, G.~He, T.~He, Y.~Yang, and G.~Shi, ``Sampling-based system
  identification with active exploration for legged {Sim2Real} learning,'' in
  \emph{Proc. Conf. Robot Learn. (CoRL)}, 2025, pp. 578--598.

\bibitem{zhou2019}
Y.~Zhou, C.~Barnes, J.~Lu, J.~Yang, and H.~Li, ``On the continuity of rotation
  representations in neural networks,'' in \emph{Proc. IEEE/CVF Conf. Comput.
  Vis. Pattern Recognit. (CVPR)}, 2019, pp. 5745--5753.

\bibitem{lample2020}
G.~Lample and F.~Charton, ``Deep learning for symbolic mathematics,'' in
  \emph{Proc. Int. Conf. Learn. Represent. (ICLR)}, 2020.

\bibitem{tancik2020}
M.~Tancik \emph{et~al.}, ``Fourier features let networks learn high frequency
  functions in low dimensional domains,'' in \emph{Proc. Adv. Neural Inf.
  Process. Syst. (NeurIPS)}, 2020.

\bibitem{ying2021}
C.~Ying \emph{et~al.}, ``Do transformers really perform badly for graph
  representation?'' in \emph{Proc. Adv. Neural Inf. Process. Syst. (NeurIPS)},
  2021.

\bibitem{campbell2024}
A.~Campbell, J.~Yim, R.~Barzilay, T.~Rainforth, and T.~Jaakkola, ``Generative
  flows on discrete state-spaces: Enabling multimodal flows with applications
  to protein co-design,'' in \emph{Proc. Int. Conf. Mach. Learn. (ICML)}, 2024.

\bibitem{liu2023}
X.~Liu, C.~Gong, and Q.~Liu, ``Flow straight and fast: Learning to generate and
  transfer data with rectified flow,'' in \emph{Proc. Int. Conf. Learn.
  Represent. (ICLR)}, 2023.

\bibitem{simformer}
M.~Gloeckler, M.~Deistler, C.~Weilbach, F.~Wood, and J.~H. Macke, ``All-in-one
  simulation-based inference,'' in \emph{Proc. Int. Conf. Mach. Learn. (ICML)},
  2024.

\bibitem{faildetect}
C.~Xu \emph{et~al.}, ``Can we detect failures without failure data?
  {Uncertainty}-aware runtime failure detection for imitation learning
  policies,'' in \emph{Proc. Robot.: Sci. Syst. (RSS)}, 2025.

\bibitem{gumbsch2024}
C.~Gumbsch, N.~Sajid, G.~Martius, and M.~V. Butz, ``Learning hierarchical world
  models with adaptive temporal abstractions from discrete latent dynamics,''
  in \emph{Proc. Int. Conf. Learn. Represent. (ICLR)}, 2024.

\bibitem{poli2021}
M.~Poli \emph{et~al.}, ``Neural hybrid automata: Learning dynamics with
  multiple modes and stochastic transitions,'' in \emph{Proc. Adv. Neural Inf.
  Process. Syst. (NeurIPS)}, 2021.

\bibitem{dhal}
H.~Liu, S.~Teng, B.~Liu, W.~Zhang, and M.~Ghaffari, ``Discrete-time hybrid
  automata learning: Legged locomotion meets skateboarding,'' in \emph{Proc.
  Robot.: Sci. Syst. (RSS)}, 2025.

\end{thebibliography}

\end{document}